\documentclass[10pt]{article}
\usepackage[a4paper,margin=23mm]{geometry}
\usepackage[T1]{fontenc}
\usepackage{lmodern,microtype,amsmath,graphicx,booktabs,xcolor}
\usepackage[super,sort&compress]{natbib}
\usepackage[colorlinks=true,allcolors=blue]{hyperref}
\usepackage[font=small,labelfont=bf]{caption}
\usepackage{subcaption,tabularx,array,amssymb,import}
\usepackage{fancyhdr}
\definecolor{antoniareviewpink}{HTML}{BE216C}

\title{\vspace{-1.5em}General-purpose language models predict variant effects across molecular systems}
\author{\parbox{0.97\textwidth}{\centering
\small Yanjie Huang$^{1,\dagger}$, Mengyan Chen$^{1,\dagger}$, Yunpeng Xia$^{2,\dagger}$, Antonia Panescu$^{7,\dagger}$,\\
Yueyang Tang$^{3}$, Junxi Wang$^{1}$, Yi Zhu$^{9}$, Xi Chen$^{10}$,\\
Xuefeng Liu$^{5}$, Li Erran Li$^{6}$, Shuangjia Zheng$^{1,4,*}$ and Rex Ying$^{8,*}$\\[0.7em]
\footnotesize
$^{1}$Global Institute of Future Technology, Shanghai Jiao Tong University, Shanghai, China\\
$^{2}$School of Automation and Intelligent Sensing, Shanghai Jiao Tong University, Shanghai, China\\
$^{3}$Global College, Shanghai Jiao Tong University, Shanghai, China\\
$^{4}$School of Artificial Intelligence, Shanghai Jiao Tong University, Shanghai, China\\
$^{5}$College of Medicine, Stanford University, Stanford, CA 94305, USA\\
$^{6}$Amazon AWS, Palo Alto, USA\\
$^{7}$Computational Biology and Biomedical Informatics Program, Yale University, New Haven, CT, USA\\
$^{8}$Department of Computer Science, Yale University, New Haven, CT, USA\\
$^{9}$Biophysics Graduate Group, University of California, Berkeley, Berkeley, CA 94720, USA\\
$^{10}$Department of Chemistry, Stanford University, Stanford, CA 94305, USA\\[0.5em]
$^{\dagger}$These authors contributed equally.\\
$^{*}$Correspondence: \href{mailto:shuangjia.zheng@sjtu.edu.cn}{shuangjia.zheng@sjtu.edu.cn}; \href{mailto:rex.ying@yale.edu}{rex.ying@yale.edu}\\
}}
\date{}
\begin{document}
\maketitle
\thispagestyle{fancy}
\vspace{-1.5em}
\begin{abstract}
General-purpose language models are emerging as promising tools for predicting mutational effects. Here, we benchmarked their performance across diverse molecular systems under zero-shot and few-shot settings, as well as multi-round feedback-guided candidate selection. These models matched or outperformed specialized biological models, and further analyses indicate that general biological knowledge and reasoning underpin this performance.
\end{abstract}

Predicting how mutations alter molecular function is central to understanding genetic variation and engineering biomolecules. Specialized predictors use evolutionary, structural and sequence information, including representations learned by biomolecular foundation models.\cite{evmutation,prosst2024} Recent studies have evaluated large language models (LLMs) on expert-level life-science tasks\cite{liu2026lifescibench} and benchmarked compound-property prediction from experimental evidence.\cite{li2026medchembench} General-purpose LLMs can also rank protein variants\cite{pgllm} and support protein design through natural language.\cite{lee2026natural,uehara2026gpt6proteinbiology} How the relative performance of general-purpose and specialized models varies across molecular systems and prediction tasks remains unclear.

We assembled MutaBench to compare general-purpose LLMs with specialized predictors across proteins, RNA, small molecules and biomolecular complexes under zero-shot, few-shot and multi-round settings. We then examined leakage and reasoning to investigate how biological knowledge and supplied evidence contribute to prediction. We also asked how accurately general-purpose LLMs could predict the three-dimensional structures of biomolecules and their complexes from sequence alone.
\par
We developed MutaBench, a benchmark for evaluating predictions of mutational effects and small-molecule ADMET properties (Fig.~\ref{fig:zero}a). MutaBench draws protein and RNA variant-effect data from ProteinGym and RNAGym,\cite{proteingym,rnagym} molecular interaction data from AbAgym, BindingGYM, Nabe and Platinum,\cite{abagym2025,bindinggym2024,nabe2021,platinum2015} and small-molecule ADMET endpoints from Therapeutics Data Commons.\cite{tdc} For each task, we paired candidates with their molecular representations and assay context, adding evolutionary and structural evidence where available. We used this environment to compare general-purpose LLMs with specialist predictors in a zero-shot setting, withholding reference examples from the target assay. We evaluated candidate scores against experimental ground truth using Spearman correlation for ranking tasks and AUROC for ADMET classification.\par
Recent LLMs surpassed specialist predictors on RNA assays and narrowed the gap on protein assays (Fig.~\ref{fig:zero}b). The best zero-shot LLM outperformed the strongest evaluated baseline in seven of eight categories, covering RNA variant effects, both ADMET tasks and all four interaction tasks (Fig.~\ref{fig:zero}c and Extended Data Fig.~1b--h). A specialist led only on protein variant effects (Extended Data Fig.~1a).\par
We next asked whether this strong zero-shot performance arose from memorization of training data or from reasoning grounded in biological knowledge. We first tested generalization on unpublished phase-separation data from a private test set of 500 peptides. The best LLM outperformed the other zero-shot predictors and scored below supervised PhaseFlow (Extended Data Fig.~1i). To assess memorization more directly, we audited benchmark reasoning traces for explicit recall of experimental scores. Among the zero-shot traces we audited, only one configuration showed explicit score recall. Its recall rate was 4.82\%, and all recalled scores differed from the corresponding experimental values (Supplementary Table~17).\par
We then annotated reasoning traces to examine how LLMs used biological knowledge and supplied molecular evidence to make predictions (Fig.~\ref{fig:zero}d and Extended Data Figs.~2 and 5). To test whether these traces could inform prediction, we progressively revealed them to a second model ranking the same candidates, with explicit numerical answer cues masked. In the selected cases, gains in pairwise ranking accuracy coincided with steps that introduced biological knowledge or integrated multiple sources of molecular evidence (Fig.~\ref{fig:zero}e and Extended Data Figs.~3, 4a and 6). We also probed the internal representations of a frozen LLM across 25 protein assays while varying the conditioning reasoning trace. Replacing the model's own traces with those from other models substantially shifted and improved the correlation between deeper-layer predictions and experimental fitness, indicating that predictive performance is directly shaped by chain-of-thought reasoning (Supplementary Fig.~4).\par
Finally, we tested how reasoning effort and input evidence affected prediction accuracy. Higher reasoning effort generally improved predictions on protein, RNA and protein--protein assays (Fig.~\ref{fig:zero}f and Extended Data Fig. 7). In matched input ablations, structural evidence improved protein predictions, and evolutionary evidence improved RNA predictions in general (Fig.~\ref{fig:zero}g).
\par
\begin{figure}[p]
\centering
\includegraphics[width=\textwidth,height=0.72\textheight,keepaspectratio]{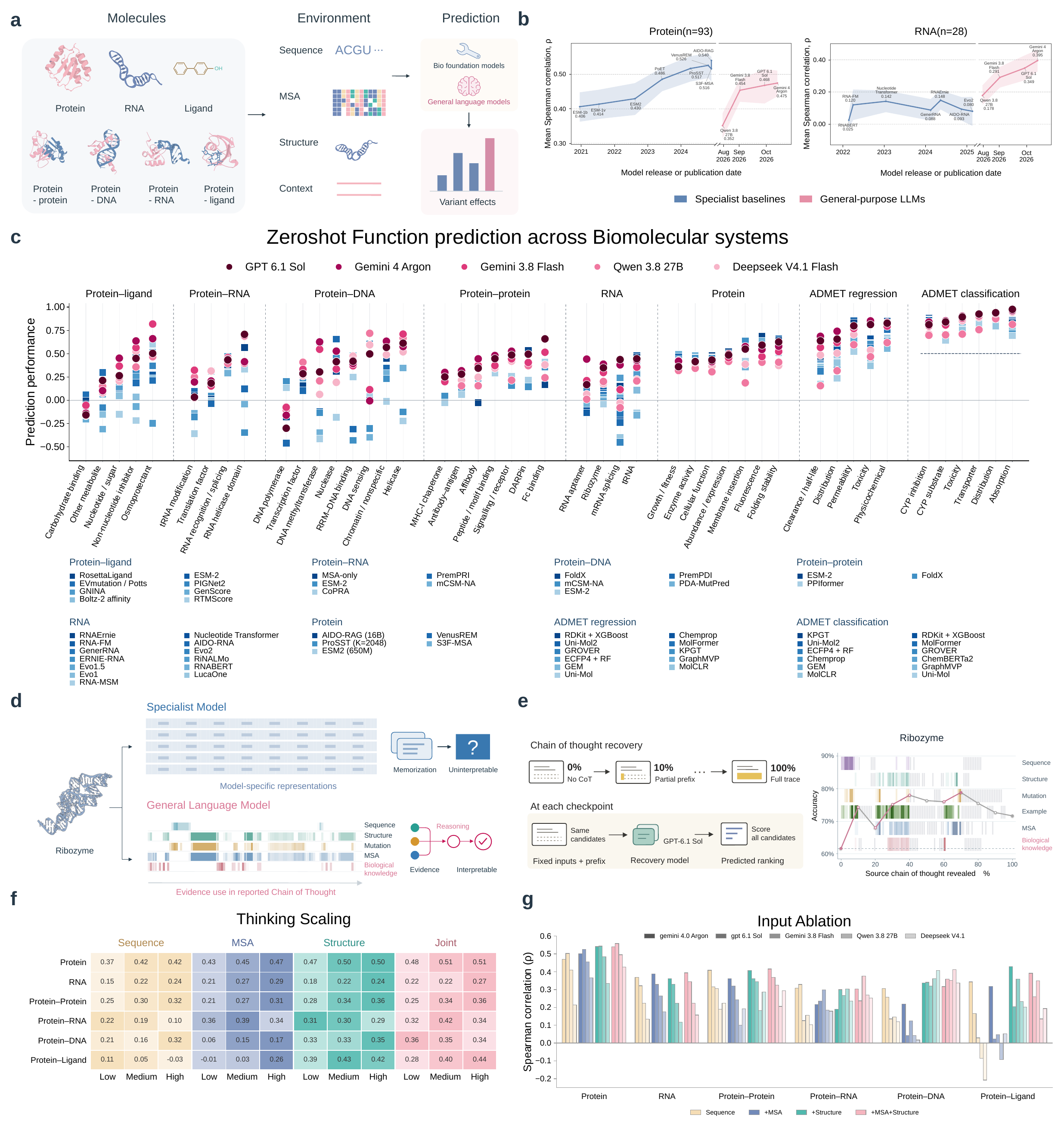}
\input{file/caption_fig1_20261016.tex}
\end{figure}



\begin{figure}[p]
    \centering
    \includegraphics[width=\textwidth,height=0.70\textheight,keepaspectratio]{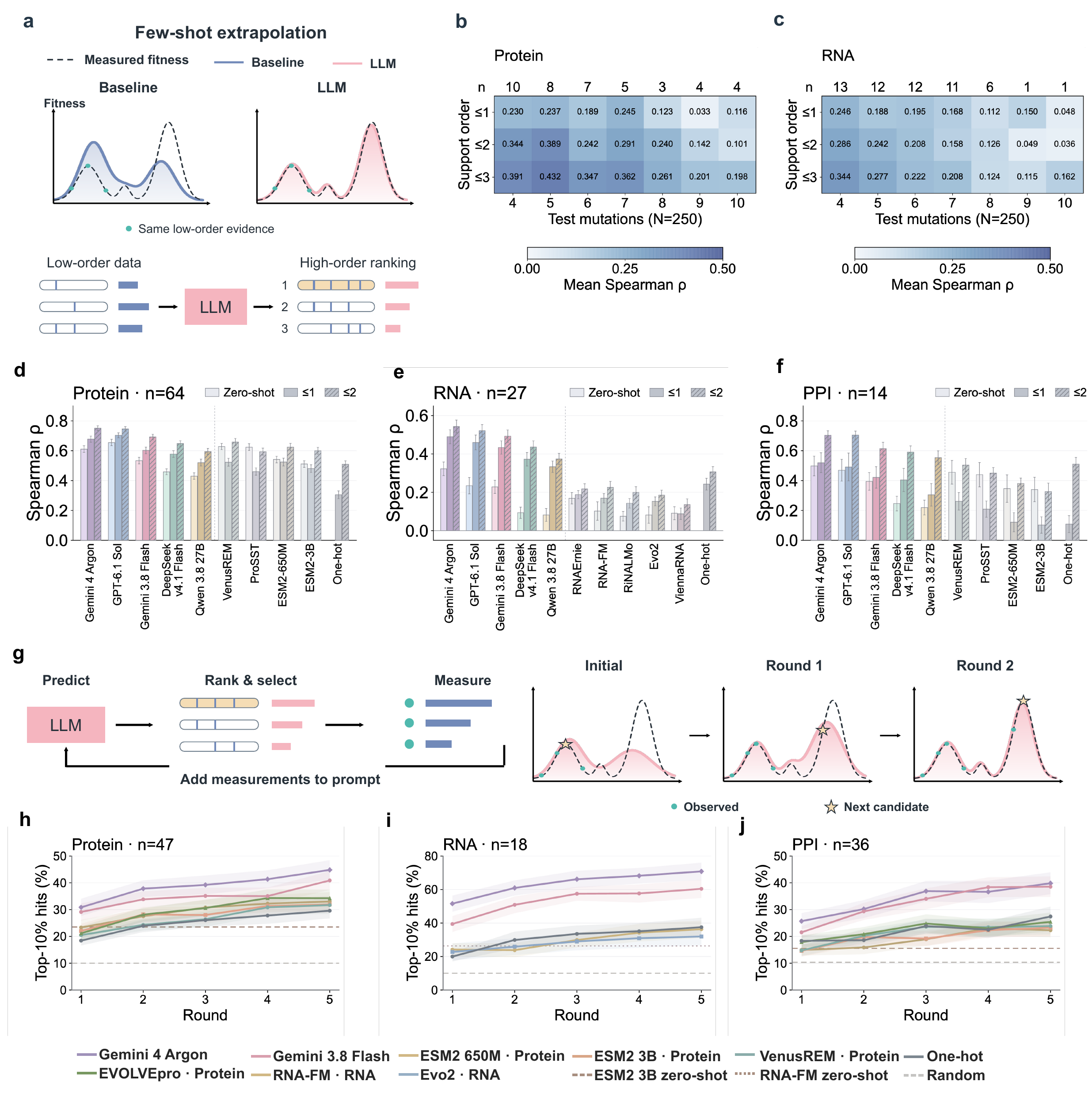}
    \caption{\textbf{Few-shot adaptation, higher-order extrapolation and iterative candidate selection.}
    \textbf{a,} Schematic illustration of few-shot extrapolation from low-order labelled variants to higher-order variant ranking.
    \textbf{b,c,} Strict extrapolation to protein and RNA queries containing 4--10 mutations, respectively, using supports with a maximum mutation order of 1, 2 or 3. Cells show mean Spearman correlation; numbers above columns indicate eligible assay counts.
    \textbf{d--f,} Zero-shot and few-shot comparisons for protein ($n=64$), RNA ($n=27$) and protein--protein ($n=14$) assays, respectively, using 250 matched queries per assay. Support $\leq 1$ and $\leq 2$ denote the maximum mutation order of supplied support variants, not the number of examples. Few-shot representation baselines use frozen representations with random forests; the one-hot zero-shot column is the recorded random control.
    \textbf{g,} Schematic illustration of iterative candidate selection with experimental feedback.
    \textbf{h--j,} Per-round top-decile hit rates for protein ($n=47$), RNA ($n=18$) and protein--protein ($n=36$) cohorts over five rounds of iterative selection from measured candidate libraries. Bands show s.e.m. across matched assays.
    }
    \label{fig:adapt}
\end{figure}

To test higher-order extrapolation, we asked Gemini 3.8 Flash to rank variants carrying more mutations than any supplied variant. Adding double- and triple-mutant data to the single-mutant examples broadly improved higher-order variant rankings (4--10 mutations) in both protein and RNA assays (Fig.~\ref{fig:adapt}a--c). For example, on four-mutation queries across ten protein assays, the mean Spearman correlation rose from 0.230 to 0.391 for the same 250 queries per assay as we increased both the number of examples and the mutation orders they covered. With the same support examples and query variants, leading LLMs outperformed random forests using frozen molecular representations or one-hot encoding on protein, RNA and protein--protein assays (Fig.~\ref{fig:adapt}d--f).\par
Using MutaBench as an interactive environment, we tested whether LLMs could use successive rounds of feedback to select better candidates, as envisioned in lab-in-the-loop studies.\cite{cutts2026aptamers} In each round, the model ranked a fresh candidate pool and received the assay outcomes for its selections from the environment before ranking the next pool (Fig.~\ref{fig:adapt}g). The fraction of selections in each pool's experimental top decile increased over five rounds across protein, RNA and protein--protein assays (Fig.~\ref{fig:adapt}h--j). In the protein cohort, Gemini 4 Argon's mean hit rate rose from 30.9\% to 44.8\%. By the fifth round, both Gemini models achieved higher mean hit rates than the evaluated baselines in all three cohorts. These results suggest that general-purpose LLMs can use experimental feedback from earlier rounds to prioritize high-performing variants in subsequent candidate pools.
\par

To assess whether general-purpose LLMs could predict three-dimensional structures from sequence alone, we evaluated predictions against experimental structures for 10 RNA chains, 20 protein chains and 7 protein--protein complexes. The RNA structures were first released in 2025 or 2026 and were screened for sequence similarity to earlier PDB entries and the Stanford RNA 3D Folding v2.1 training set. Across the three panels, specialist predictors were more accurate than LLMs at predicting RNA and protein folds and protein--protein complex assembly (Extended Data Figs.~8--10).
\par

Our MutaBench evaluations show that general-purpose LLMs match or outperform specialized biological predictors across diverse variant-effect and molecular-property tasks. Analyses of chain-of-thought traces indicate that this capability stems from reasoning that integrates general biological knowledge with supplied molecular evidence, rather than direct memorization. Beyond zero-shot prediction, these models incorporate experimental data in context to extrapolate to higher-order mutations and improve candidate selection over successive rounds without parameter updates. Overall, these findings highlight the strong potential of general-purpose LLMs for prospective, lab-in-the-loop molecular discovery and engineering.
\clearpage
\section*{Online Methods}
\begingroup
\setlength{\parskip}{6pt plus 1pt minus 1pt}

\subsection*{Benchmark datasets and evaluation cohorts}

The main zero-shot benchmark comprised 206 assays or endpoints across eight tasks. We obtained protein and RNA variant effects from ProteinGym v1.3\cite{proteingym} and RNAGym, respectively.\cite{rnagym} We checked substitutions against their reference sequences, excluded non-finite values and resolved duplicate full sequences. For each assay, we sampled 250 eligible variants without replacement, using NumPy RandomState(42). Assays with fewer than 250 variants were excluded from the fixed-size zero-shot comparison.\par
We obtained interaction data from AbAgym and BindingGYM\cite{abagym2025,bindinggym2024} for protein--protein binding, NAbE\cite{nabe2021} for protein--RNA and protein--DNA binding, and Platinum\cite{platinum2015} for protein--ligand binding. We checked substitutions against the reference structures, retained valid entries and removed exact duplicate records. We kept separate records if the same variant had different experimental values or was tested under different conditions. We used SHA-256 hash ordering with seed 42 to select 250 variants per protein--protein assay and 10 per protein--RNA, protein--DNA or protein--ligand assay. The smaller query sets accommodated tasks with fewer measured variants per assay. Supplementary Data~1 documents the curation. Supplementary Tables~1--2 and Supplementary Data~2 identify the comparison cohorts. LLMs declined to score some queries for biosafety reasons. Matched comparisons required complete predictions on the same fixed queries.\par
For few-shot prediction, we aimed to sample 32 single mutants and 32 double mutants per assay (seed 42). We retained assays with fewer than 32 eligible single mutants if they could still supply 32 double mutants and 250 held-out queries. This gave 32 single-mutant examples per protein assay, 14--32 per RNA assay and 24--32 per protein--protein assay. The first condition used the single-mutant examples alone, and the second added the 32 double-mutant examples. For each assay, we used the same 250 queries across methods and both support conditions. The matched comparison included 64 protein, 27 RNA and 14 protein--protein assays.\par
For higher-order extrapolation, we started with single-mutant examples and added double and then triple mutants in successive support conditions. For each eligible assay and test mutation order from 4 to 10, we used the same 250 queries of that exact order across all support conditions. The analysis included 10 distinct protein assays and 13 distinct RNA assays across the tested orders.\par
For multi-round selection, we used seed 42 to select 32 initial variants and five disjoint pools of 1,000 candidates from each experimental library. All methods shared the initial observations and candidate pools. In each round, each method selected 32 candidates and received measurements only for its own selections. The matched comparison included 47 protein, 18 RNA and 36 protein--protein assays. Supplementary Data~2 lists the assays included in each analysis.\par
For ADMET classification and regression, we used the official Therapeutics Data Commons ADMET test sets and retained row identities when SMILES strings were repeated.\cite{tdc} For zero-shot peptide phase separation, we used a private PhaseFlow test cohort of 500 peptides (Extended Data Fig.~1i). We scored phase-separation propensity as the negative mean of 16 measurements taken under different conditions.\par

\subsection*{Model inputs, scoring and evaluation metrics}
The system message defined the prediction task and scoring rules. The structured user message supplied the assay context, candidate inputs and any available evidence specified by the input condition. Zero-shot prompts withheld experimental outcomes from the target assay (Supplementary Tables~3--5). For variant-effect prediction, inputs included reference molecules and candidate substitutions, with mutation-site summaries from multiple sequence alignments and wild-type structures where available. ADMET inputs included the endpoint definition and each molecule's SMILES. The 3D condition added six shape descriptors computed from RDKit conformers (Supplementary Tables~6 and~7 and Supplementary Figs.~1 and~2).\par
We used chunked ranking with up to 25 candidates per request (CR25). The model scored candidates on a shared scale from \(-1\) to \(1\), and we pooled scores by candidate identifier across batches within each assay to rank the full query set. For ADMET, we used three scoring passes over the same query set (CR3) and averaged the scores for each candidate before evaluation.\par
We used AUROC for ADMET classification and Spearman's rank correlation for continuous outcomes. We computed metrics separately for each assay or endpoint and averaged them with equal weight within each matched cohort. For resource comparisons, we summed client-recorded request durations and provider-reported token counts across successful requests that contributed to the reported predictions. Token totals included reasoning tokens where reported (Supplementary Tables~13--15).\par

\subsubsection*{Evolutionary and structural evidence}
MSA inputs are textual mutation-site summaries of natural homolog alignments, including mutant-to-wild-type log-frequency ratios, effective non-gap depth, gap fractions and evidence-availability flags. Protein structure summaries use mapped wild-type coordinates, confidence, solvent accessibility and nonlocal C$\alpha$ contacts; the recorded single-chain contact cutoff is 8\,\AA. RNA summaries use C4$'$ geometry, with C1$'$ or P fallbacks, contacts, nearest-neighbour distances and available confidence. Complex descriptors retain chain and partner identity; recorded protein--RNA contact fields distinguish base, ribose and phosphate contacts within 5\,\AA. These inputs are derived descriptors rather than mutant-structure predictions.\par
Sequence-only, sequence plus MSA, sequence plus structure, and joint-input configurations are evaluated on their complete matched intersections. Missing evidence is explicitly recorded; an evidence-labelled condition can contain an unavailable modality and must be distinguished from an intervention adding the same information to every assay.  Alignment processing and feature definitions are given in Supplementary Tables~6--7. For single-chain proteins, the recorded profile removed the query and duplicate sequences, applied a deterministic cap of 2,048 aligned sequences and used identity-based sequence weights; mutation-site frequencies used a pseudocount of $1/20$. RNA used the four-nucleotide alphabet with T/U normalization. Effective depth and gap-fraction checks determined whether site-level evidence was available. Complex profiles were versioned separately: the protein--RNA v3 profile used a lexical 2,048-sequence cap and retained low-depth sites with quality flags, whereas earlier profiles used different sequence selection and depth gates. Missing or failed fields were represented by null values and explicit status fields, rather than numerical zeros. Structure packets were constructed from the declared WT chains and partners after sequence-to-coordinate mapping. Structure identifiers, mapping records, evidence-profile versions and original request references distinguish these inputs and any reused predictions in the retained evaluation provenance.\par

\subsubsection*{Computational cost and runtime}
Resource use was reconstructed from retained request receipts for zero-shot prediction, static few-shot prediction and iterative selection (Supplementary Tables~13--15). The respective accounting scopes contained 15,450, 10,513 and 40,400 contributing requests. Each original successful request contributing to an evaluated prediction was counted once; inherited copies, failed attempts and unused successful attempts were excluded. The static few-shot accounting covered the two cumulative support conditions and excluded strict higher-order evaluation and matched zero-shot controls. Iterative-selection accounting covered prediction in rounds 1--5, excluding initialization and preprocessing. Its paired protein--protein cohort contained 36 assays after exclusion of one assay with an archived Argon block identified as a unit-test fixture; this accounting cohort is distinct from the 37-assay feedback inventory (Supplementary Table~8).\par
Runtime was the sum of client-recorded durations of contributing API requests, including network and service waiting. It was not elapsed campaign time, accelerator compute time or a controlled model-speed benchmark; requests could be concurrent. Token accounting used provider-reported totals, including reasoning where reported, and retained those totals when component sums disagreed. Supplementary Tables~13--15 report computational resource use as request time and tokens, without conversion to monetary charges. Closed-provider inference hardware was not exposed in the receipts, and evidence generation and local preprocessing were outside this accounting scope.\par
\subsubsection*{Statistical analysis}
Evaluation metrics follow the main-figure task definitions: ADMET classification uses AUROC, and continuous variant-effect, binding and regression predictions use signed Spearman correlation. Score direction is aligned within each assay. Assay-level correlations or endpoint metrics are calculated before equally weighted averaging; individual records are not pooled across assays. Spearman ties use average ranks. Retrospective selection uses the fraction selected within the current pool's experimental top decile, with tied threshold values retained.\par
Comparisons, including input and reasoning-effort analyses, use their stated complete matched cohorts; unavailable outputs and ineligible exact-order strata are not filled with zero. Descriptive error bars and bands denote the assay-level standard error, using the sample standard deviation divided by the square root of the number of assays. The single recorded feedback initialization does not provide seed-to-seed uncertainty. Case-level trace proportions describe normalized annotated steps, and recovery accuracy uses the fixed case-level candidate pairs. Evaluation membership, assay-level statistics and figure mappings are indexed in Supplementary Data~2. Reasoning categories and explicit-score recall counts are reported in Supplementary Tables~16--17. For the paired effort differences in Extended Data Fig.~7, 95\% percentile intervals were obtained from 10,000 assay-resampling bootstrap replicates with seed 42. Paired effort values were resampled together within each complete comparison, preserving the assay pairing. These descriptive intervals were not adjusted for multiple comparisons. Other error bars and feedback bands use the assay-level standard errors described above.\par

\subsection*{Zero-shot benchmarking and input ablations}
For protein and RNA variant effects, we recalculated baseline performance using published ProteinGym and RNAGym predictions for the same test variants evaluated by the LLMs. We used task-specific specialist predictors for molecular interactions. For ADMET, we fitted supervised baselines on the official training and validation data and evaluated them on the corresponding test sets (Supplementary Table~12).\par
For variant-effect prediction, we retrospectively selected the input configuration with the highest mean Spearman correlation across the assays in the selection cohort for each LLM and molecular system. We used the selected configuration for all assays in the corresponding benchmark panel. Matched comparisons required complete predictions on identical queries (Supplementary Table~1 and Supplementary Data~2). Two CoPRA groups used different query variants and were compared at the assay level. The separate four-assay mCSM-lig comparison used wild-type affinity as an input, and these assays may overlap with its training data.\par
For input ablation, we compared sequence alone, sequence with MSA evidence, sequence with structural evidence, and sequence with both. We held queries fixed within each assay and included only assays with complete predictions under all four configurations (Fig.~\ref{fig:zero}g). We also compared three reasoning-effort levels for Gemini 3.8 Flash within each input configuration (Fig.~\ref{fig:zero}f and Supplementary Table~11).\par

\subsection*{Few-shot prediction and multi-round selection}

\textbf{Few-shot prediction.} Within each assay, all methods received the same support variants and were evaluated on the same 250 held-out queries (Fig.~2d--f). Mutation order was defined as the number of substituted positions relative to the assay reference, counted across chains for protein--protein assays. Queries were drawn from the remaining library after excluding all support variants and could span multiple mutation orders. We supplied the support values in the LLM prompts without parameter updates (Supplementary Table~9), and fitted random-forest baselines on the same data using one-hot encodings or frozen representations (300 trees, seed 42).\par

\textbf{Higher-order extrapolation.} In the strict extrapolation tests (Fig.~2b,c), support sets accumulated single-, double- and triple-mutant strata, with each stratum contributing 32 variants for protein assays and an assay-specific constant count of 14--32 variants for RNA assays. For Fig.~2b--f, Gemini 3.8 Flash used high reasoning effort, temperature 0 and generation seed 42, scoring 25 queries per request (CR25).\par

For the few-shot effort comparison (Extended Data Fig.~7), we held the support and query sets fixed within each assay and analysed sequence-only and joint inputs separately. We used a paired bootstrap across assays to obtain 95\% confidence intervals for changes in Spearman correlation relative to medium reasoning effort.\par

\textbf{Retrospective multi-round selection.} Starting from the shared initializations and disjoint candidate pools described above, we updated each predictor after every round using only the outcomes of its own selected candidates. For the LLM, we appended newly revealed measurements to the prompt for the next round and scored batches of 25 candidates on a common scale from \(-1\) to \(1\) anchored to the values available at the start of that round (Supplementary Table~10). For baselines using molecular representations or one-hot encoding, we refitted the random-forest readout on each baseline's accumulated data (100 trees, seed 42).\par

We evaluated each round by the fraction of selections in the current pool's experimental top decile, including all candidates tied at the threshold, and resolved predicted-score ties using a random order fixed at seed 42. We report mean hit rates and s.e.m. across matched assays for one initialization (Fig.~2h--j). For each assay, we estimated the random reference by sampling 32 candidates from each pool 1,000 times and averaging their hit rates.\par

\subsection*{Reasoning trace analyses}

\textbf{Explicit answer recall.} To assess whether models directly recalled experimental values from external studies during reasoning, we counted each distinct explicit variant--score pair once per chain-of-thought (CoT) trace, excluding supplied examples. We classified a pair as confirmed recall if its score could be traced to an external experimental record for the same biological object and exact mutation identity, and calculated recall rates using all eligible explicit pairs as the denominator (Supplementary Table~17).\par
\textbf{Trace annotation.} We examined Qwen 3.8 27B CoT traces across protein, RNA and protein--protein tasks by randomly sampling ten traces per task for zero-shot prediction and ten per task under each few-shot condition (32 and 64 shots), yielding 30 zero-shot and 60 few-shot traces. We used GPT-6.1 Sol (medium effort) to segment each trace into steps at operation boundaries defined in our annotation framework (Supplementary Table~16) and to annotate the biological evidence invoked in each step. After verifying that the segmented steps reconstructed the original text, we summarized operation and evidence frequencies at 1\% intervals of normalized trace progress (Extended Data Figs.~2 and 5).\par
\textbf{Prefix recovery.} To evaluate how progressively revealed reasoning affects prediction, we supplied GPT-6.1 Sol with cumulative CoT prefixes in increments of roughly 10\% of the trace, adjusting boundaries to preserve complete text segments while holding the candidate variants and other inputs fixed within each case. Following the recovery protocol, we masked direct numerical answer cues and retained qualitative cues. At each checkpoint, we computed pairwise ranking accuracy against experimental ground truth, excluding experimentally tied pairs and assigning half credit to predicted ties. We selected the eight displayed cases retrospectively to illustrate recovery gains and evidence use (Fig.~\ref{fig:zero}e and Extended Data Figs.~3, 4 and 6). These analyses evaluate how the revealed text conditions the recovery model.\par
\textbf{Layer-wise probing of CoT transfer.} For each variant in 25 ProteinGym assays (250 variants per assay), we supplied the assay context and a zero-shot CoT trace from Qwen, DeepSeek or Kimi to a frozen Qwen 3.8 27B model. We masked numerical expressions in the traces while retaining recognized biological and candidate identifiers. We extracted the hidden state at the final prompt token, immediately before the score value, every eight blocks, from block 8 to block 64. We used Jacobian lens (J-lens) maps calibrated on eight neutral paragraphs to map earlier representations into the block-64 space.\cite{jspace} We fitted ridge readouts on block-64 representations obtained with Qwen traces to predict historical Qwen scores. For the first five assays, we fitted the readout with one assay held out at a time. For the other 20 assays, we used the readout fitted on all five. We applied each readout unchanged across all eight blocks and all three CoT sources. Experimental fitness was used only for evaluation. We calculated signed Spearman correlation within each assay across its 250 variants and averaged across the 25 assays (Supplementary Fig.~4).\par
\begingroup 
\subsection*{Sequence-to-structure prediction}
We assembled experimental reference panels of 10 RNA chains, 20 protein chains and 7 protein--protein complexes (Extended Data Figs.~8--10 and Supplementary Tables~18--23). For RNA chains first released in 2025 or 2026, we screened against PDB RNA sequences released before 1 January 2025 or 1 January 2026, respectively, and against the Stanford RNA 3D Folding v2.1 training set. We excluded chains with a match at both $\geq$80\% sequence identity and $\geq$80\% query coverage, then clustered the remaining chains within each cohort to select representatives. Protein references matched each input sequence exactly, either as a full chain or as a contiguous fragment, and had an unambiguous experimental C$\alpha$ coordinate for every input residue. Complex references were verified PDB biological assemblies with contacting partners and complete sequence-to-coordinate mappings for all input chains.\par
With tools and web access disabled, LLMs returned one C1$'$ coordinate per RNA nucleotide or one C$\alpha$ coordinate per protein residue. We evaluated LLMs and specialist predictors against the same experimental structures using reference-normalized TM-score and lDDT to quantify global and local backbone agreement, respectively. For complexes, we jointly aligned the chains with USalign and calculated interchain contact precision, recall and F1 using an 8~\AA{} C$\alpha$ distance cutoff. We summarized agreement across evaluable targets and reported prediction coverage separately (Supplementary Tables~19, 21 and~23 and Supplementary Fig.~3).\par
In a separate analysis of 23 CASP17 RNA targets, we evaluated agreement with AlphaFold~3 references generated from sequence with MSA and template searches disabled (Supplementary Table~19).\par
\endgroup
\endgroup

\section*{Data availability}
Dataset coverage and composition are summarized in Supplementary Tables~1--2 and 8, with final panel-specific membership indexed in Supplementary Data~2. Supplementary Data~1 provides complex-data curation records; Supplementary Data~2 provides evaluation membership, predictions and results; Supplementary Data~3 provides reasoning-analysis records and figure-underlying values. Processed benchmark inputs, evaluator labels and frozen source tables are available on Hugging Face at \url{https://huggingface.co/datasets/yanjiehuang/MutaBench} under controlled access as described in the repository documentation, with additional file inventories and access conditions provided in Supplementary Information.\par
\section*{Code availability}
The MutaBench benchmark interface, evaluation protocols and source-table verification scripts are available on GitHub at \url{https://github.com/kevinhyj/MutaBench}.\par

\section*{Acknowledgements}
We thank Rui Wang for contributing ideas and results for some of the chain-of-thought analyses, and Anyue Cheng for analysing and visualizing some of the results. We thank Yejin Choi for her feedback and encouragement, and our colleagues at Kimi and collaborators at N1 for their feedback.
\section*{Author contributions}
R.Y. and S.Z. conceived the project. Y.H. supervised the project. Y.H., M.C., Y.Z. and X.C. collected the benchmark data. Y.H. and Y.X. built the initial benchmarking pipeline, and M.C., Y.T., L.E.L. and X.L. contributed to its development. J.W. built the project website.  Y.X., M.C., J.W. and Y.H. analysed the chain-of-thought outputs. M.C., Y.X. and Y.H. prepared the figures. A.P., M.C. and Y.H. benchmarked LLMs for structure prediction. Y.H. wrote the first draft of the manuscript. All authors contributed to writing the final manuscript.
\section*{Competing interests}
The authors declare no competing interests.


\clearpage
\section*{Extended Data Fig. 1. Benchmark comparisons across molecular systems}
\begingroup
\renewcommand{\theHfigure}{extended.\arabic{figure}}
\setcounter{figure}{0}
\refstepcounter{figure}
\label{fig:extended-baseline-comparison}
\begin{center}
\includegraphics[width=\textwidth,trim=0bp 0bp 0bp 56bp,clip]{figures/extended_data/extended_data1_ppt_20261202.pdf}\llap{\makebox[\textwidth][l]{\hspace{0.016\textwidth}\raisebox{0.719\textwidth}[0pt][0pt]{\rmfamily\fontsize{5}{6}\selectfont\textbf{a}}}}
\end{center}
\captionof*{figure}{\textbf{a,b,} Protein and RNA variant-effect prediction (93 and 28 assays, respectively). \textbf{c,d,} ADMET classification and regression (13 and 9 endpoints, respectively). \textbf{e--h,} Prediction of mutational effects on protein--protein, protein--DNA, protein--RNA and protein--ligand binding (29, 15, 9 and 10 assays, respectively). In \textbf{a--h}, grey points show individual assays or endpoints, and bars show means across each matched cohort. For variant-effect prediction, each LLM is shown using one input configuration per molecular system, selected retrospectively (Methods). \textbf{i,} Supervised PhaseFlow and zero-shot predictors evaluated on the same private test set of 500 peptides. Performance is measured by AUROC in \textbf{c} and signed Spearman correlation in all other panels.}
\endgroup

\clearpage
\savegeometry{extendedbeforetraces}
\newgeometry{margin=10mm,footskip=6mm}
\begingroup
\setlength{\parskip}{0pt}
\section*{Extended Data Fig. 2. Information use and reasoning behavior in zero-shot tasks}
\setcounter{figure}{1}
\renewcommand{\theHfigure}{extended.\arabic{figure}}
\refstepcounter{figure}
\label{fig:zeroshot-reasoning-traces}
\noindent\begin{minipage}{\textwidth}\centering
\includegraphics[width=\textwidth,height=.90\textheight,keepaspectratio]{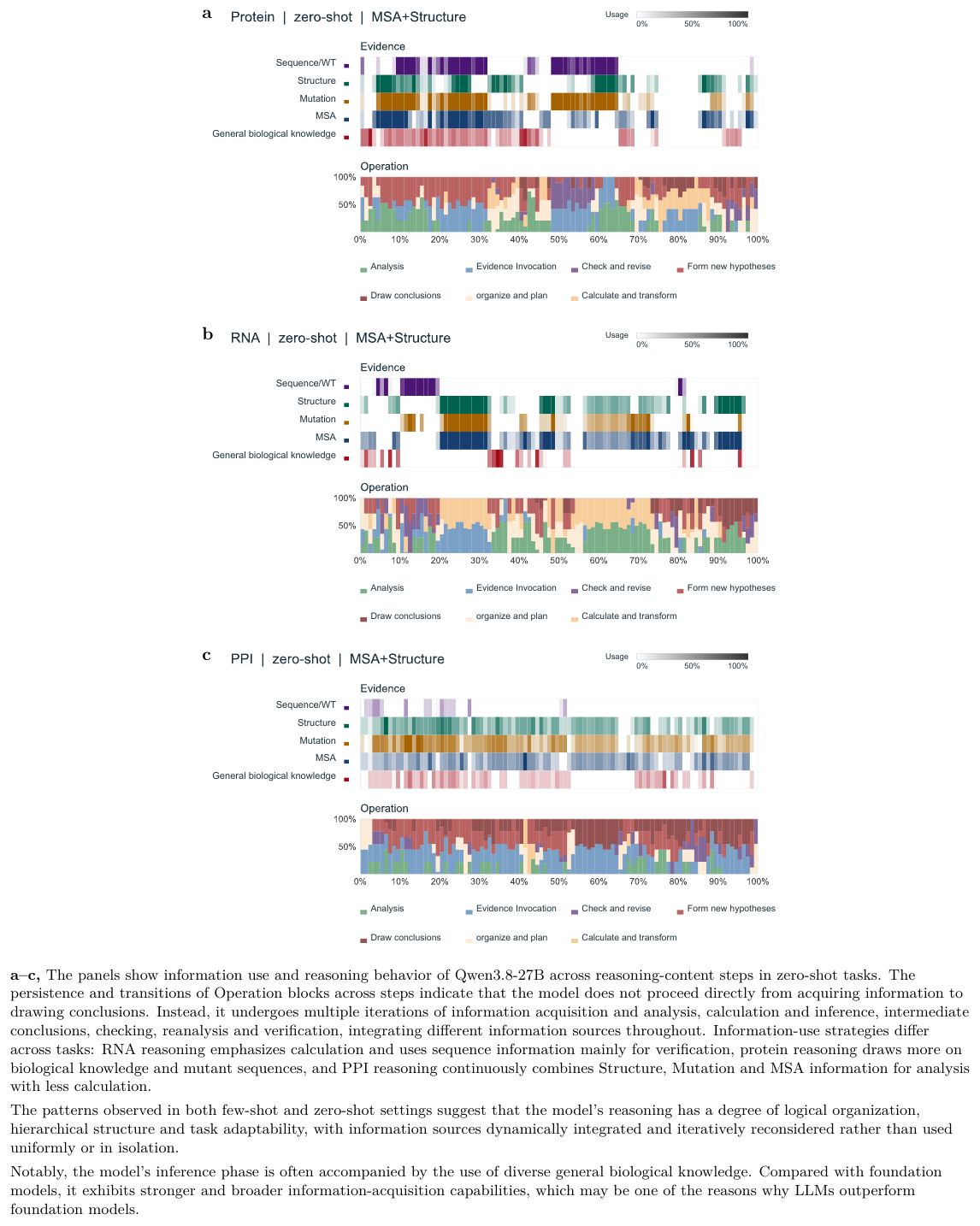}
\end{minipage}

\clearpage
\endgroup
\loadgeometry{extendedbeforetraces}
\section*{Extended Data Fig. 3. CoT recovery and evidence interpretation in zero-shot prediction}
\setcounter{figure}{2}
\renewcommand{\theHfigure}{extended.\arabic{figure}}
\refstepcounter{figure}\label{fig:cot-recovery-zeroshot}
\begin{center}
\includegraphics[page=1,width=\textwidth,trim=0bp 730.446326bp 0bp 0.000000bp,clip]{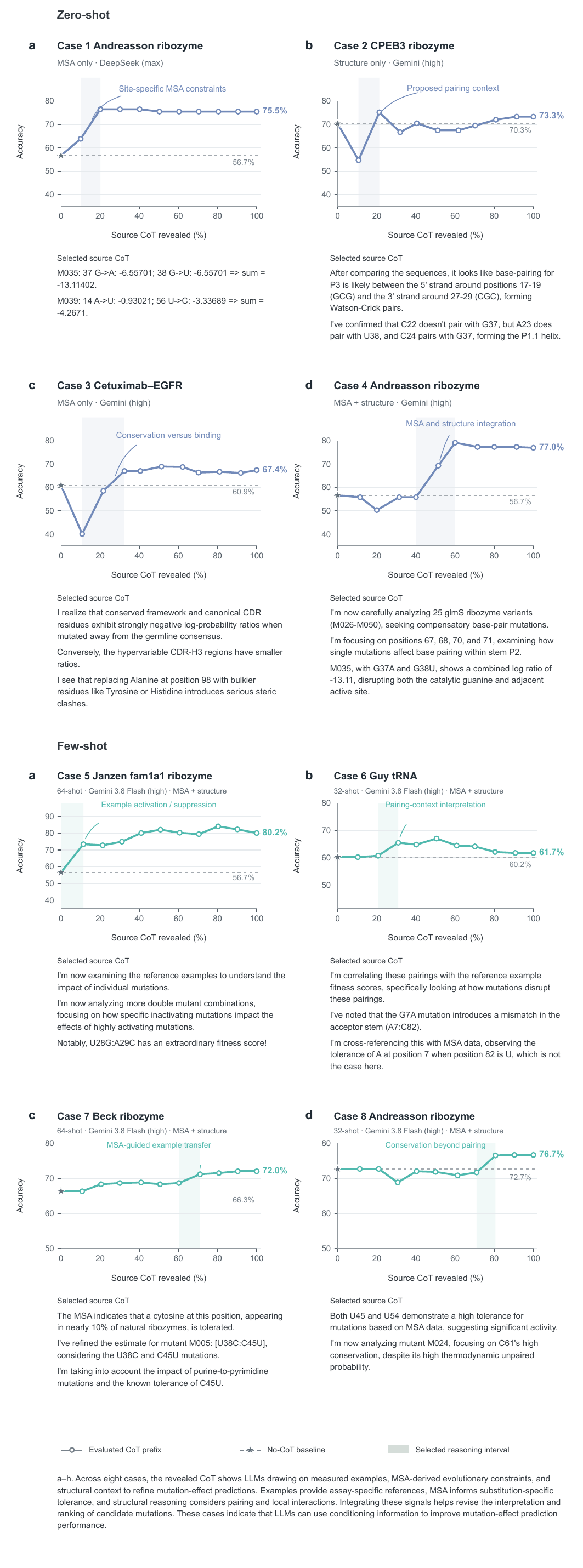}
\end{center}
\captionof*{figure}{\textbf{(a)} Site-specific MSA constraints help refine the interpretation and ranking of combined substitutions in the Andreasson ribozyme. \textbf{(b)} Proposed base-pairing relationships guide substitution interpretation and candidate ranking in the CPEB3 ribozyme. \textbf{(c)} Distinguishing framework conservation from CDR-H3 variability refines conservation-based interpretation in Cetuximab--EGFR binding prediction. \textbf{(d)} MSA constraints and proposed structural interactions jointly refine predicted multi-mutant effects in the Andreasson ribozyme. Together, these cases show prediction gains accompanying evolutionary and structural information use.
}
\clearpage
\section*{Extended Data Fig. 4. CoT recovery and evidence interpretation in few-shot prediction}
\setcounter{figure}{3}
\refstepcounter{figure}\label{fig:cot-recovery-fewshot}
\begin{minipage}{\textwidth}
\begin{center}
\includegraphics[page=1,width=\textwidth,trim=0bp 90.000000bp 0bp 648.673022bp,clip]{figures/extended_data/cot-recovery.pdf}
\end{center}
\captionof*{figure}{\textbf{(a)} Example-derived activation and suppression patterns inform how additional substitutions modify highly activating mutations in the Janzen fam1a1 ribozyme. \textbf{(b)} Reference measurements, inferred pairing context, and MSA variation inform the predicted effect of G7A in Guy tRNA. \textbf{(c)} Natural C38 occurrence and measured C45U tolerance jointly refine the U38C:C45U prediction in the Beck ribozyme. \textbf{(d)} Contrasting U45/U54 variability with C61 conservation informs site-specific substitution tolerance in the Andreasson ribozyme. Together, these cases show prediction gains accompanying the interpretation of measured examples and molecular context, supporting their integration into mutation-effect predictions.
}
\end{minipage}
\clearpage
\newgeometry{margin=14mm,footskip=6mm}
\begingroup
\setlength{\parskip}{0pt}
\section*{Extended Data Fig. 5. Information use and reasoning behavior in few-shot tasks}
\setcounter{figure}{4}
\renewcommand{\theHfigure}{extended.\arabic{figure}}
\refstepcounter{figure}
\label{fig:reasoning-traces}
\label{fig:fewshot-reasoning-traces}
\noindent\begin{minipage}{\textwidth}\centering
\includegraphics[width=\textwidth,height=.62\textheight,keepaspectratio]{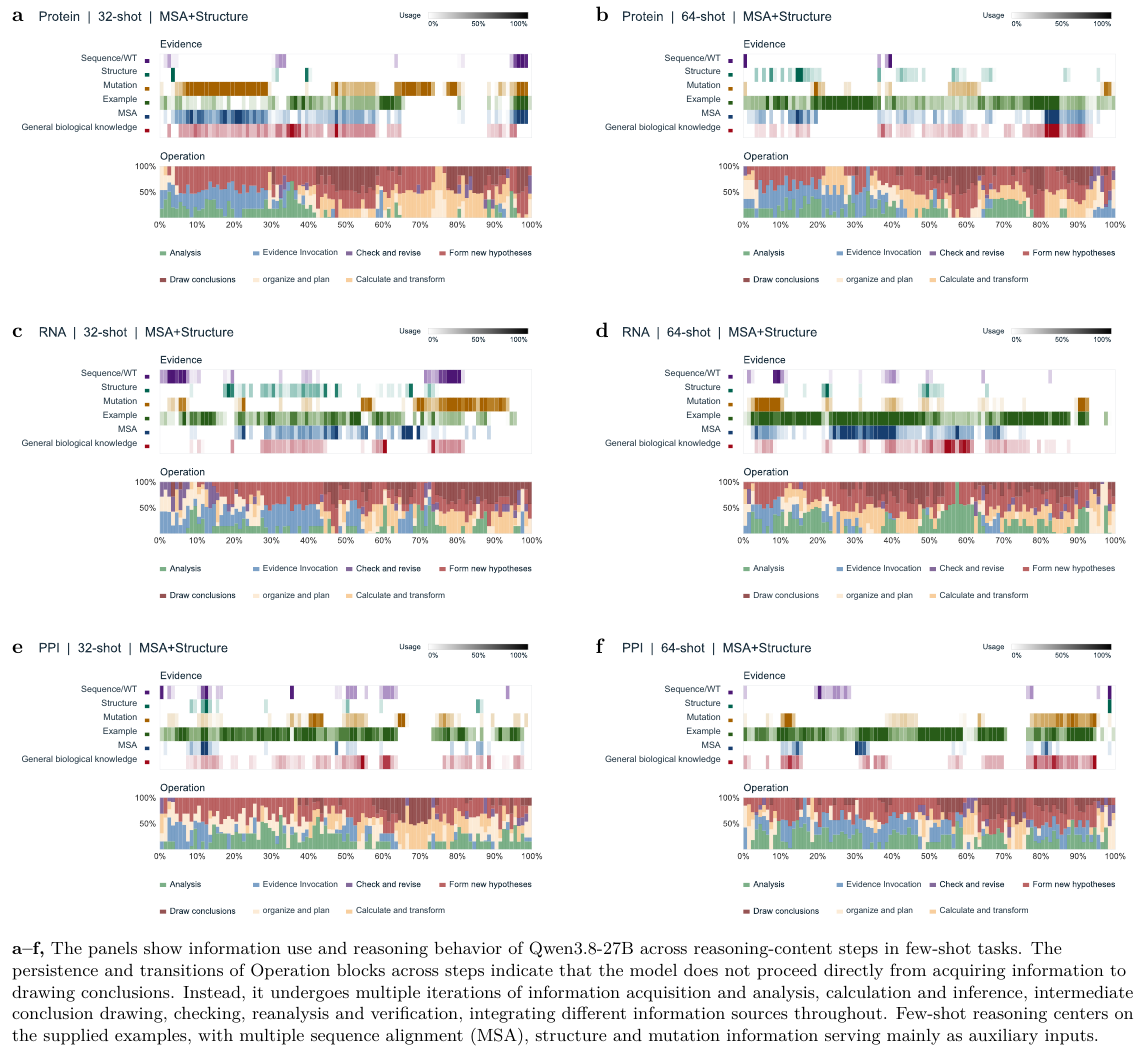}
\end{minipage}

\par\medskip
\section*{Extended Data Fig. 6. Evidence use during CoT recovery}
\setcounter{figure}{5}
\refstepcounter{figure}\label{fig:fewshot-cot-evidence-gains}
\noindent\includegraphics[width=\textwidth,trim=25bp 610bp 25bp 25bp,clip]{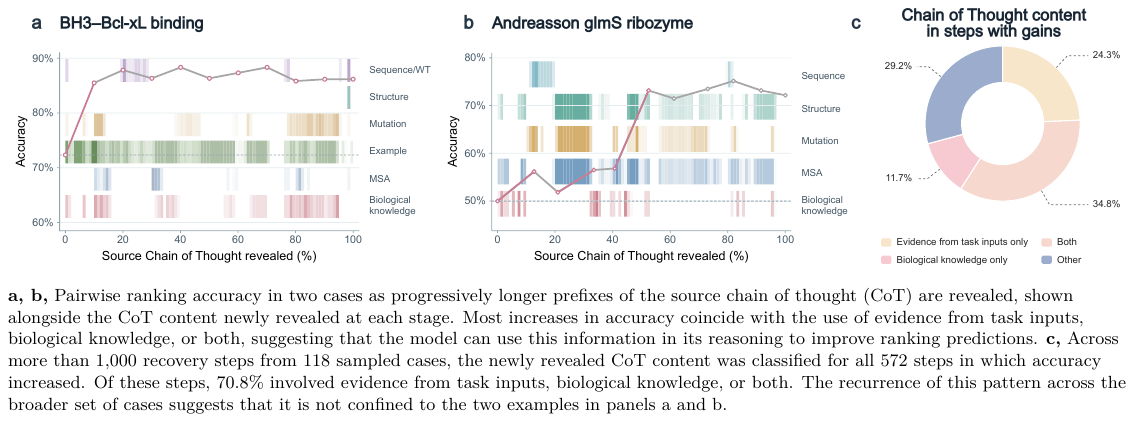}\par
\clearpage
\endgroup
\restoregeometry
\clearpage
\section*{Extended Data Fig. 7. Thinking effort in few-shot prediction}
\begin{minipage}{\textwidth}
\begin{center}
\includegraphics[width=\textwidth,height=0.68\textheight,keepaspectratio]{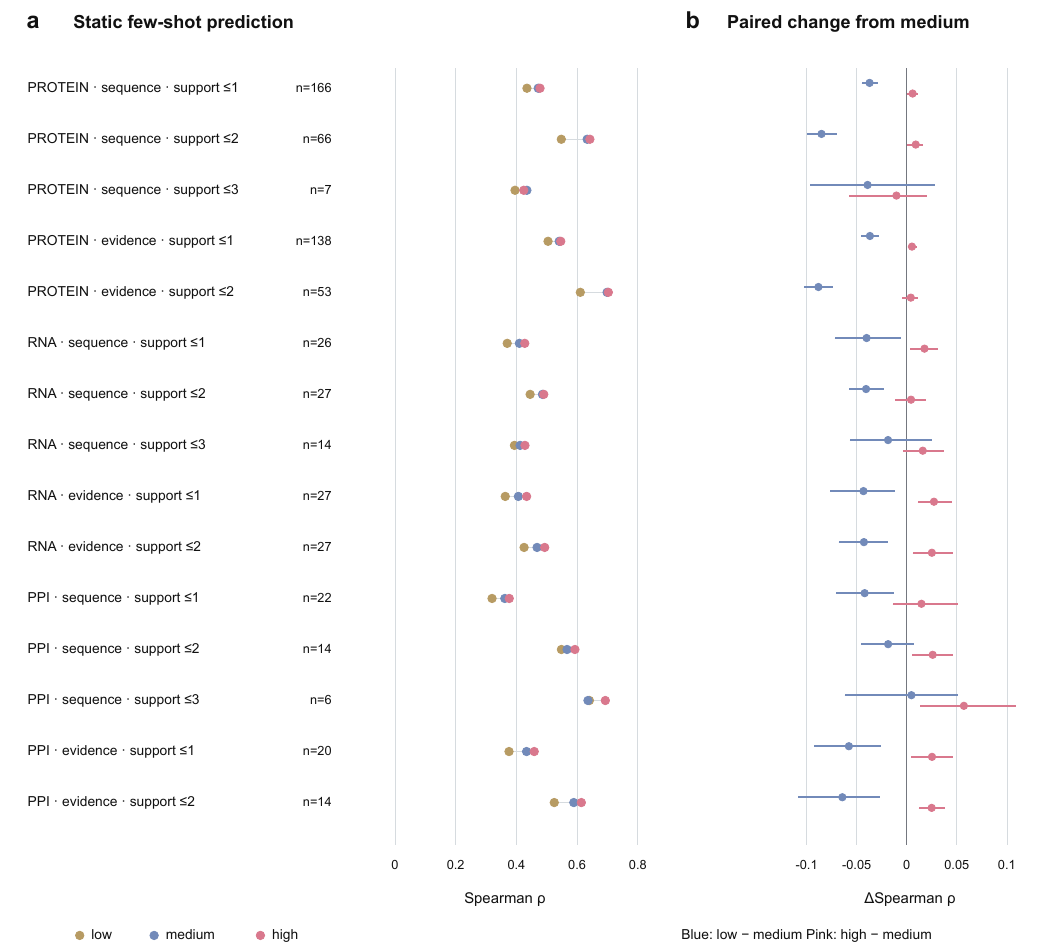}
\end{center}
\captionof*{figure}{\textbf{a}, Low-, medium- and high-effort signed Spearman means for 15 complete paired assay--condition comparisons. The three levels use each row's common assay subset; $n$ is shown per row. Support levels denote cumulative low-order supports and are not equal label budgets. \textbf{b}, Paired changes relative to medium effort; bars are 95\% intervals from 10,000 assay-resampling bootstrap replicates (seed 42). They are descriptive intervals without multiple-comparison correction. This is static support-conditioned prediction, not multi-round feedback or a repeated-call study. Medium-effort outputs were largely collected on 29--30 September, whereas low/high outputs were collected on 6 October; evidence-conditioned protein--protein outputs also span 7--11 October. API/model-provider drift is not controlled, so effort is not an isolated causal intervention. Missing high-effort results are excluded from paired sets rather than filled with zero. Evaluation membership and underlying results are indexed in Supplementary Data~2.}
\end{minipage}
\clearpage
\begingroup 
\section*{Extended Data Fig. 8. RNA backbone prediction from sequence}
\par
\setcounter{figure}{6}
\renewcommand{\theHfigure}{extended.\arabic{figure}}
\refstepcounter{figure}\label{fig:rnafold}
\includegraphics[width=\linewidth]{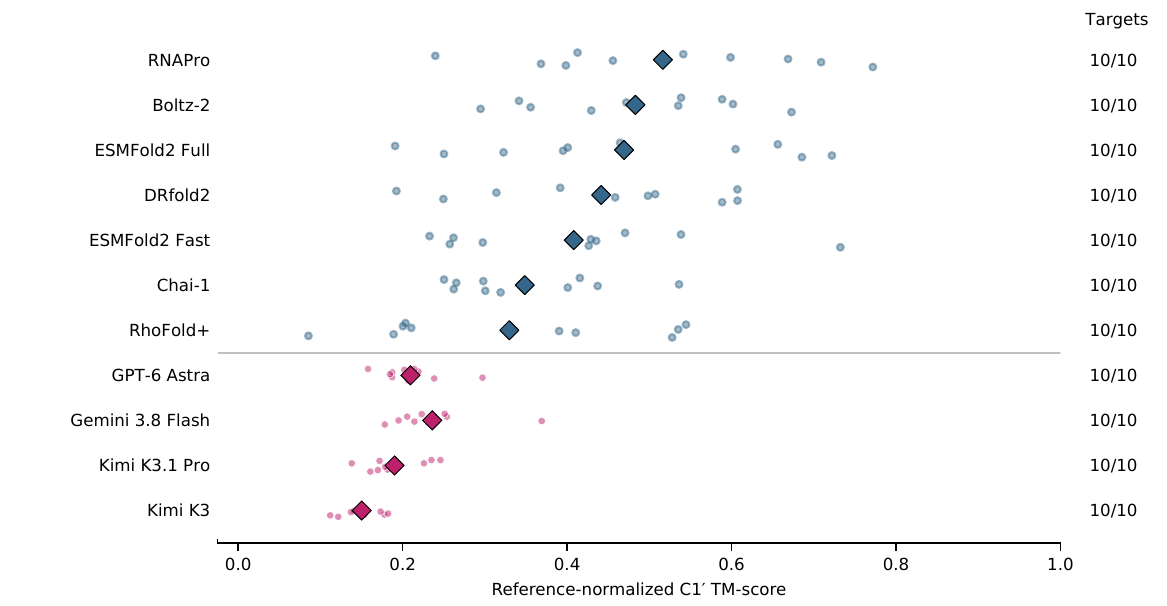}\par
{\small Points show C1$'$ TM-scores for individual experimental RNA targets and diamonds show the ten-target mean. LLM target scores average the available scoreable structures within each target; diamonds weight the ten targets equally. One valid structure is sufficient for target inclusion. Blue denotes specialists and pink denotes LLMs. Targets gives the number of RNA targets with at least one scoreable structure divided by the ten-target panel size. Claude Opus 5 is omitted because none of its returned outputs was scoreable under the strict specification; Supplementary Table~19 retains its output-validity results and full metrics.}\par

\endgroup

\clearpage
\begingroup 
\section*{Extended Data Fig. 9. Protein backbone prediction from sequence}
\setcounter{figure}{7}
\renewcommand{\theHfigure}{extended.\arabic{figure}}
\refstepcounter{figure}\label{fig:proteinfold}
\includegraphics[width=\linewidth]{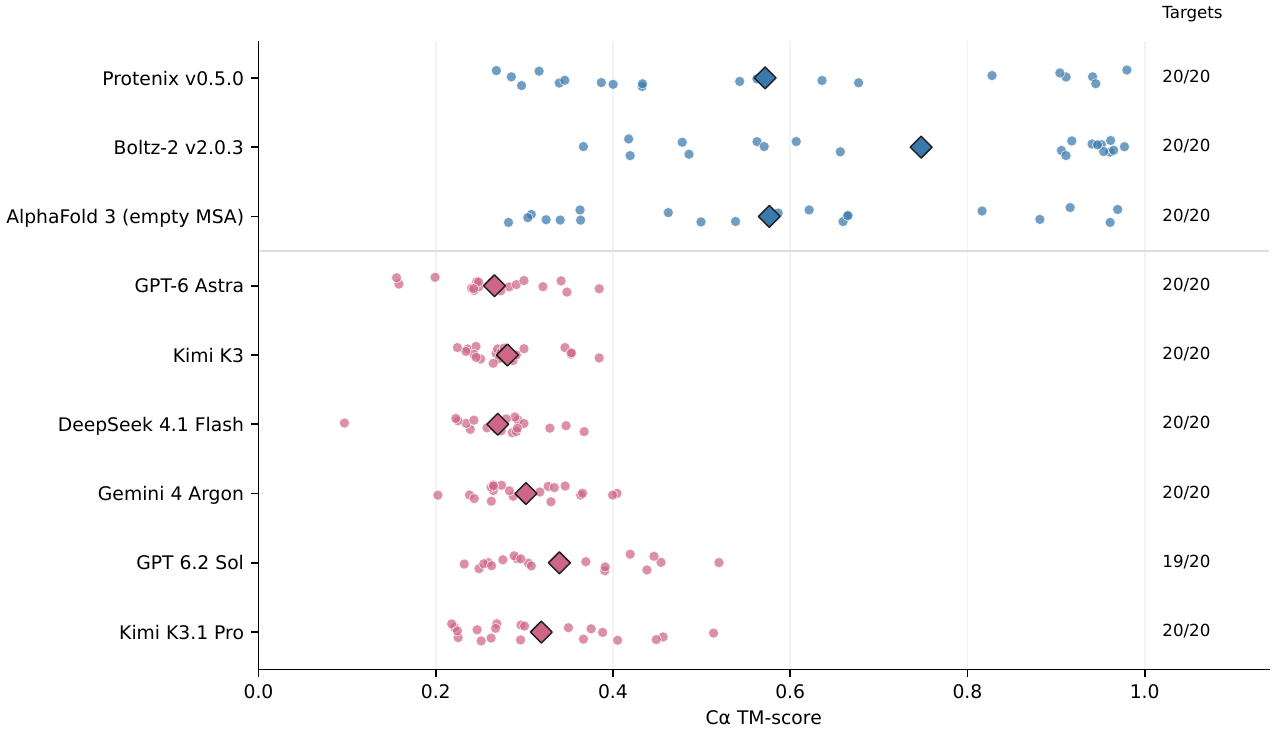}\par
{\small Points show C$\alpha$ TM-scores for 20 experimental protein targets; diamonds show the across-target mean. Blue denotes specialist models and pink denotes LLMs. Targets gives the number of targets with at least one complete structure divided by the panel size. Points are target medians across complete attempts; diamonds average the available targets. GPT 6.2 Sol refused one target, so its mean covers 19 of 20 targets. Supplementary Table~21 gives the full metrics.}\par
\endgroup
\clearpage
\begingroup
\section*{Extended Data Fig. 10. Protein--protein complex prediction from sequence}
\setcounter{figure}{8}
\renewcommand{\theHfigure}{extended.\arabic{figure}}
\refstepcounter{figure}\label{fig:ppifold}
\includegraphics[width=\linewidth]{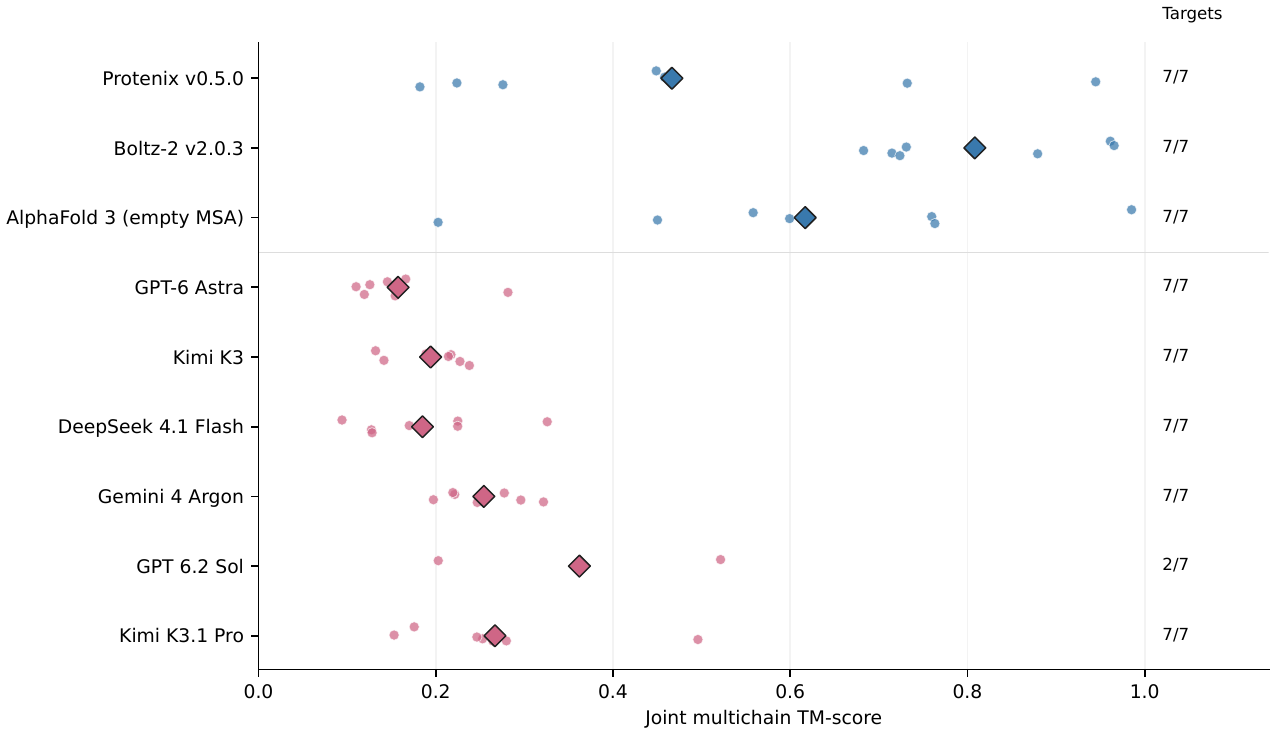}\par
{\small Points show joint multichain TM-scores for seven experimental protein--protein complexes; diamonds show the across-target mean. Blue denotes specialist models and pink denotes LLMs. Targets gives the number of targets with at least one complete structure divided by the panel size. Points are target medians across complete attempts; diamonds average the available targets. GPT 6.2 Sol refused five targets, so its mean covers two of seven complexes. Supplementary Table~23 gives backbone and interchain-contact metrics.}\par
\endgroup

\end{document}


{\Large\bfseries Supplementary Information\par}\vspace{6mm}
\par\Needspace{12\baselineskip}{\large\bfseries Supplementary Tables\par}\medskip
\noindent\textbf{Supplementary Table 1. Dataset coverage in zero-shot evaluation}\quad 
Assay or endpoint counts and test sizes across eight zero-shot tasks. Shared denotes the common cohort of the LLMs and complete comparators plotted in Extended Data Fig.~1; LLM-common denotes the intersection across the five LLM families. Incomplete DDAffinity and ChemBERTa2 results are excluded from the PPI29 and ADMET-regression9 panels, respectively. $N$ is the number of test candidates per assay.\par
\begingroup\small\setlength{\tabcolsep}{3pt}\renewcommand{\arraystretch}{1.15}
\begin{longtable}{@{}>{\raggedright\arraybackslash}p{29mm}>{\raggedright\arraybackslash}p{35mm}rr>{\raggedright\arraybackslash}p{30mm}@{}}
\toprule Task & Source & Shared & LLM-common & Test $N$/assay\\\midrule
Protein & ProteinGym & 93 & 93 & 250\\
RNA & RNAGym & 28 & 28 & 250\\
Ligand regression & TDC ADMET & 9 & 9 & 135--1,997\\
Ligand classification & TDC ADMET & 13 & 13 & 96--2,626\\
Protein--protein & AbAgym + BindingGym & 29 & 29 & 250\\
Protein--RNA & NAbE & 9 & 9 & 10\\
Protein--DNA & NAbE & 15 & 15 & 10\\
Protein--ligand & Platinum & 10 & 10 & 10\\\bottomrule
\end{longtable}\endgroup

\clearpage
\par\Needspace{12\baselineskip}\noindent\textbf{Supplementary Table 2. Coverage and concentration of the zero-shot evaluation cohorts}\quad 
Composition of the strict five-LLM common cohorts: 206 benchmark records across eight systems and 46 functional categories. Category counts refer to benchmark records or ADMET endpoints.\par
\begingroup\small\setlength{\tabcolsep}{4pt}\renewcommand{\arraystretch}{1.18}
\begin{longtable}{@{}>{\raggedright\arraybackslash}p{27mm}r>{\raggedright\arraybackslash}p{114mm}@{}}
\toprule Task & Assays & Coverage and concentration\\\midrule
\endfirsthead
\toprule Task & Assays & Coverage and concentration (continued)\\\midrule
\endhead
\bottomrule\endfoot
Protein & 93 & Folding stability (28); growth, fitness or functional complementation (35); enzyme activity (11); cellular function, signalling or drug response (12); abundance or expression (4); fluorescence (2); membrane insertion (1).\\
RNA & 28 & Ribozymes (22); tRNA (3); protein-binding RNA aptamers (2); mRNA splicing (1).\\
Ligand regression & 9 & Clearance or half-life (3); distribution (2); physicochemical properties (2); absorption/permeability (1); toxicity (1).\\
Ligand classification & 13 & CYP substrates (3); CYP inhibition (3); toxicity (3); absorption (2); distribution (1); transporter interactions (1).\\
Protein--protein & 29 & Antibody--antigen (10); signalling proteins or receptors with protein partners (6); peptide or short-motif recognition (5); Affibody binders (4); Fc binding (2); DARPin binders (1); MHC-I--chaperone interaction (1).\\
Protein--RNA & 9 & RNA recognition or splicing regulation (5); tRNA modification enzymes (2); translation elongation factor (1); RNA-helicase recognition domain (1).\\
Protein--DNA & 15 & Nucleases (3); chromatin or nonspecific DNA binding (3); DNA polymerases (2); transcription factors or repressors (2); helicases (2); DNA methyltransferase (1); DNA sensing (1); DNA-binding measurement of an RNA-recognition domain (1).\\
Protein--ligand & 10 & Nucleotide or nucleotide-sugar binding (4); non-nucleotide inhibitor binding (2); carbohydrate/oligosaccharide binding (2); osmoprotectant binding (1); other metabolite binding (1).\\
\end{longtable}\endgroup
{\footnotesize Functional groups describe measured phenotypes or interaction partners. All five LLM families have complete predictions on the same 206 strict benchmark records. The former CD19 and KRAS--RALGDS PPI gaps are complete (250/250 each). CD19--FMC63 is classified as antibody--antigen and KRAS--RALGDS as signalling-protein interaction, preserving the 46-category taxonomy. The carbohydrate assays use corrected complete ligand identities: cyclic beta-cyclodextrin (2V8L) and linear maltoheptaose (2V8M).}\par
\paragraph{Peptide phase separation.} In the private 1,000-sequence motif library, zero-shot LLM predictions ranked phase-separation propensity more accurately than baselines based on peptide length or aromatic composition. Extended Data Fig.~1i reports the separate 500-sequence evaluation. The libraries were evaluated separately, and Supplementary Data~2 identifies their respective assay records.\par
\clearpage
\ifdefined\EVAgentShowInputFigures\else
\clearpage
\noindent\textbf{Supplementary Table 3. Shared system instructions in zero-shot prediction requests}\quad Each request comprises a natural-language system message and a structured user message. The two messages have separate roles: the system message defines how to score, and the user message supplies the assay, molecules, candidates and permitted evidence. The entries below summarize the shared contract; the original wording and serialization are retained with the eight recorded examples.\par
\begingroup\small\setlength{\tabcolsep}{4pt}\renewcommand{\arraystretch}{1.14}
\begin{longtable}{@{}>{\raggedright\arraybackslash}p{36mm}>{\raggedright\arraybackslash}p{115mm}@{}}
\toprule System instruction & Rule supplied to the model\\\midrule
Prediction task & Predict the stated assay outcome for each candidate using the supplied task context, reference representation and optional evidence. Zero-shot requests provide no measured target-assay candidate outcomes or support examples.\\
Score meaning & Follow the task's score direction and output contract. Variant and binding requests use reference-relative effects; ADMET requests use endpoint-specific scores. The recorded examples use dimensionless scores in $[-1,1]$.\\
Independent scoring & Score candidates independently. Keep the same scale across batches of the same assay or endpoint and avoid within-batch normalization of scores or ranks.\\
Missing evidence & Treat unavailable evidence and null numerical values as unknown. Retain the supplied availability and quality indicators; do not invent missing measurements or evidence.\\
Coordinates and units & Follow the declared sequence/PDB mappings, chain and partner identities, field definitions and units.\\
Response format & Return the JSON required by the output contract, with exactly one finite predicted score for every supplied candidate identifier and no additional explanatory text.\\\bottomrule
\end{longtable}\endgroup
\medskip
\clearpage\noindent\textbf{Supplementary Table 4. Shared user-message fields in zero-shot prediction requests}\par
\begingroup\small\setlength{\tabcolsep}{4pt}\renewcommand{\arraystretch}{1.12}
\begin{longtable}{@{}>{\raggedright\arraybackslash}p{29mm}>{\raggedright\arraybackslash}p{53mm}>{\raggedright\arraybackslash}p{65mm}@{}}
\toprule Component & Recorded JSON location & Meaning\\\midrule
Schema and task & \path{schema_version}; \path{task.dataset_id}, \path{task.assay_id}, \path{task.modality} & Input-schema version, benchmark, assay or endpoint, and molecular system.\\
Molecular context & \path{task.assay_context} & Molecular names, identifiers, organism and available assay metadata.\\
Readout and direction & \path{task.readout_definition}; \path{task.score_target} & Experimental readout, method, available conditions/units, score direction and reference meaning.\\
Reference & \path{reference} & WT sequence, declared complex and partners, or independent-molecule designation.\\
Candidate identity & \path{candidates[].variant_id} & Stable identifier returned with each score; ADMET identifiers refer to molecules.\\
Candidate description & \path{candidates[].sequence}, \path{candidates[].sites[]}, \path{candidates[].smiles} & Substituted sequences and explicit mutation sites, or complete molecular SMILES.\\
Site mapping & \path{chain_id}, \path{sequence_index_1based}, \path{pdb_residue_number}, \path{insertion_code}, \path{wt}, \path{mutant}, \path{identity_status} & Site identity links candidates to evidence. Sequence indices and PDB residue numbers use separate coordinate systems.\\
Optional evidence & \path{evidence.msa}; \path{evidence.structure} & Site-linked features or molecular shape descriptors, with definitions, profile identifiers and availability/status fields. Detailed design is given in Tables~7--8.\\
Output contract & \path{output_contract} & Required JSON keys, expected identifiers, score range, units and finite-value requirements. The recorded examples return \path{variants[]} entries with \path{variant_id} and \path{predicted_score}.\\\bottomrule
\end{longtable}\endgroup
{\footnotesize Shared refers to information roles, not identical key names in every historical schema. In the recorded variant examples, zero is a predicted neutral reference-relative effect. In ADMET, higher scores indicate a larger regression readout or greater label-1 propensity; zero is neither a WT reference nor a classification threshold. ADMET scores are dimensionless and uncalibrated. Full messages and provenance accompany Supplementary Figs.~1--2.}\par
\clearpage
\noindent\textbf{Supplementary Table 5. System-specific fields and optional evidence in zero-shot requests}\quad The eight tasks share the contract in Tables~4--5 and differ in molecular representation, readout and permitted evidence. Subsequent pages define the MSA and structural fields, their computation and their missing-value rules.\par
\begingroup\small\setlength{\tabcolsep}{4pt}\renewcommand{\arraystretch}{1.12}
\begin{longtable}{@{}>{\raggedright\arraybackslash}p{28mm}>{\raggedright\arraybackslash}p{57mm}>{\raggedright\arraybackslash}p{62mm}@{}}
\toprule Task & Reference and task-specific fields & Optional evidence forwarded\\\midrule
Protein variant effects & Full WT/candidate amino-acid sequences; 1-based substitutions and chain identity; available UniProt, organism, selection assay and readout metadata. & Protein-site MSA statistics; WT confidence, isolated-chain SASA, nonlocal C$\alpha$ contacts and nearest neighbors.\\
RNA variant effects & Full nucleotide sequences and substitutions; \path{RNA_TYPE}, \path{RNA_TYPE_GRANULAR}, \path{ASSAY_DESCRIPTION} and available source metadata. & Reviewed natural-homolog MSA or an unavailable indicator; WT nucleotide-anchor geometry and verified confidence.\\
ADMET classification & Independent molecules: \path{reference.kind=independent_molecules}, candidate IDs and complete \path{smiles}; endpoint and positive/negative label meanings. & Six RDKit shape descriptors. Higher score means greater propensity for label~1; MSA is inapplicable.\\
ADMET regression & Independent molecules and full SMILES; named numerical endpoint, available units and conditions. & The same six shape descriptors. Higher score means a larger endpoint readout; MSA is inapplicable.\\
Protein--protein & \path{reference.chains}, \path{partners}, \path{reference_complex_id}; explicit partner groups and chain/site mappings. & Mutated protein-site MSA; WT distance to the specified partner, partner-residue contacts and residue SASA/burial.\\
Protein--RNA & Mutated protein chain, declared assay RNA partner, complex identity and sequence/PDB mappings. & Protein-site MSA; \path{direct_rna_contact} and optional \path{rna_contact_moieties}.\\
Protein--DNA & Mutated protein chain, specified DNA partner chains/sequences and coordinate mappings. & Quality-gated protein-site frequencies/counts; WT partner distances, partner-residue contacts and SASA/burial. The recorded adapter omits the MSA log-ratio field.\\
Protein--ligand & Mutated protein sites, reference complex and annotated \path{pdb_ligand_id}; declared ligand copies. & Protein-site MSA; WT distance to the annotated ligand, ligand-heavy-atom contacts and residue SASA change on ligand removal.\\\bottomrule
\end{longtable}\endgroup
{\footnotesize MSA evidence for complexes describes the mutated protein, not an alignment of the RNA, DNA or ligand partner. Structural evidence describes the supplied WT/reference coordinates; mutant structures and mutation-induced interaction energies are not supplied.}\par
\clearpage
\noindent\textbf{Supplementary Table 6. MSA field definitions and computation}\quad MSA features summarize evolutionary preferences at each mutation site. The LLM receives these precomputed statistics together with the assay context. Site-level features are stored under \path{evidence.msa.variants[].sites[].features} and linked to candidates by variant and site identifiers.\par
\begingroup\small\setlength{\tabcolsep}{4pt}\renewcommand{\arraystretch}{1.12}
\begin{tabular}{@{}>{\raggedright\arraybackslash}p{49mm}>{\raggedright\arraybackslash}p{75mm}>{\raggedright\arraybackslash}p{23mm}@{}}
\toprule Field or field family & Meaning and interpretation & Unit\\\midrule
\multicolumn{3}{@{}l}{\textbf{Evolutionary preference}}\\[2pt]
\path{p_wt}, \path{p_mutant} & Smoothed, sequence-weighted frequencies of the WT and mutant symbols at the same alignment column. Exposed by complex profiles. & Dimensionless\\
\path{site_log_frequency_ratio}; complex \path{log_probability_ratio} & $\ln[p_i(a_{\rm mut})/p_i(a_{\rm WT})]$: positive means the mutant is more frequent; negative means it is less frequent. & Natural log\\\midrule
\multicolumn{3}{@{}l}{\textbf{Amount and completeness of evidence}}\\[2pt]
\path{non_gap_effective_depth}; complex \path{weighted_valid_count} & Site-level sum of weights for homologs with a canonical symbol, before pseudocounts. Larger values indicate more effective observations. & Weighted count\\
\path{global_neff}; \path{homolog_count} & Chain-level effective count (sum of weights) and raw retained-sequence count, respectively, where exposed in chain records. & Weighted/raw counts\\
\path{gap_fraction}; \path{weighted_gap_fraction}; \path{weighted_unknown_fraction} & Fractions of missing or unknown alignment information. Protein gap fraction includes noncanonical symbols; RNA and complex profiles count literal gaps separately. & Fraction\\\midrule
\multicolumn{3}{@{}l}{\textbf{Quality and provenance}}\\[2pt]
\path{support}, \path{status}, \path{missing_reason} or \path{reason} & Availability, quality and reasons for missing values. Here, support denotes MSA evidence quality. Unavailable values remain null. & Categorical\\
\path{profile_id}, \path{definition}; optional \path{homolog_column} & Identify the filtering/weighting rules, coordinate mapping and field definitions used for that request. & Metadata\\\bottomrule
\end{tabular}\endgroup\par\medskip
{\small\textbf{Calculation.} Similar homologs are downweighted: $w_h=1/\max(n_h,1)$, where $n_h$ counts neighbors meeting 80\% shared-valid identity and 50\% valid-overlap criteria. Define $N_{\rm eff}=\sum_h w_h$, $c_i(a)=\sum_h w_h\mathbf{1}(x_{hi}=a)$ and $d_i=\sum_{a\in\mathcal A}c_i(a)$. Smoothed frequencies and mutation preferences are
\[
p_i(a)=\frac{c_i(a)+1/|\mathcal A|}{d_i+1},\qquad
\ell_i=\ln\frac{p_i(a_{\rm mut})}{p_i(a_{\rm WT})}.
\]
The alphabet $\mathcal A$ contains 20 amino acids or four RNA bases (A/C/G/U). Smoothing assigns nonzero frequency to unobserved symbols. These statistics describe evolutionary composition; their interpretation as assay effects depends on the task context.}\par\smallskip
{\footnotesize\textbf{Selection and mapping.} Protein processing removes the first query, deduplicates and lexicographically sorts aligned strings, and retains at most 2,048; WT-identical homologs may remain. RNA removes the designated query from a reviewed natural-homolog alignment, converts T to U and invalidates profiles with selected ambiguous homologs. Complex profiles exclude projected WT-identical and ambiguous homologs. Single-chain overlap denominators use the full selected WT region/length; legacy complexes use retained-column length.}\par\smallskip
{\footnotesize\textbf{Quality and profile differences.} For single chains, support is low when unrounded $d_i<20$ or gap fraction $>0.5$; protein gap fraction is $1-d_i/N_{\rm eff}$. Complex unknown fractions are reported separately. Legacy complex gates require $N_{\rm eff}\geq20$; protein--RNA \path{protein_rna_msa_lexical2048_v3} retains low-depth values with a quality flag and uses lexical selection (v2 used seed-42 hash ordering). Protein--DNA omits the log-ratio field and nulls frequency/count values at non-OK sites. Single-chain log ratios, depths and gap fractions are rounded to five, three and four decimals. Each request records its actual profile.}\par\smallskip
{\footnotesize\textbf{Worked example.} For cgreGFP Y199C, the log-frequency ratio is $-3.52448$: C is less frequent than Y at site 199. Effective depth is $134.428$ and gap fraction is $0.0347$ (3.47\%), meeting the recorded available/adequate criteria. These values accompany the assay context in the real request illustrated in Supplementary Figure~1a.}\par
\clearpage
\noindent\textbf{Supplementary Table 7. Structural input fields across molecular systems}\quad Fields describe WT-site geometry or isolated-molecule shape. Site features occur under \path{evidence.structure.variants[].sites[].features}; ADMET descriptors occur under \path{evidence.structure.molecules[].shape} and are linked by \path{variant_id}.\par
\begingroup\footnotesize\setlength{\tabcolsep}{3pt}\renewcommand{\arraystretch}{1.08}
\begin{longtable}{@{}>{\raggedright\arraybackslash}p{22mm}>{\raggedright\arraybackslash}p{49mm}>{\raggedright\arraybackslash}p{73mm}>{\raggedright\arraybackslash}p{13mm}@{}}
\toprule System & Field & Definition & Unit\\\midrule
Protein / RNA & \path{plddt} & WT-site prediction confidence from verified prediction files and coordinate mapping; experimental B-factors are not treated as pLDDT. & 0--100\\
Protein & \path{sasa_a2} & Absolute WT-residue solvent-accessible surface area (SASA) in the isolated chain. & \AA$^2$\\
Protein & \path{nonlocal_ca_contacts_8a} & Count same-chain C$\alpha$ neighbors within 8\,\AA, excluding sequence separations $|i-j|\leq2$. & Residues\\
Protein & \path{nearest_nonlocal} & Up to three nearest eligible residues, with WT identity, 1-based position and \path{distance_a}; no distance cutoff. & \AA\\
RNA & \path{anchor_atom} & Observed C4$'$ anchor, falling back to C1$'$ and then P. & Atom ID\\
RNA & \path{nonlocal_neighbors_8a}; \path{nearest_nonlocal_positions} & Count anchors within 8\,\AA, excluding $|i-j|\leq3$; also report up to three nearest eligible positions and \path{distance_a}, without a cutoff. & Count; \AA\\\midrule
PPI / PDNA / PLig & \path{min_partner_heavy_distance_A} & Minimum distance from any observed WT-site heavy atom to a heavy atom of the declared partner. & \AA\\
PPI / PDNA / PLig & \path{partner_contact_count_5A} & Distinct partner residues within 5\,\AA\ (PPI/PDNA), or distinct annotated ligand heavy atoms within 5\,\AA\ (PLig); not atom-pair counts. & Residues / atoms\\
PPI / PDNA / PLig & \path{sasa_bound_A2}; \path{delta_sasa_partner_A2} & WT-residue SASA in the bound reference; partner burial is SASA with the specified partner removed minus bound SASA. PLig removes only annotated ligand copies and retains all protein chains. & \AA$^2$\\
Complexes & \path{partner_chain_ids}; \path{site_status}, \path{partner_status}, \path{sasa_status}, \path{source} & Declared partner chains and separate site, partner, SASA and coordinate-provenance records. Missing SASA need not invalidate available contacts/distances. & Metadata\\
PRNA & \path{direct_rna_contact}; \path{rna_contact_moieties} & Contact-only packet: true if any WT-residue heavy atom (including backbone) lies within 5\,\AA\ of RNA; optional contacted classes are base, ribose and phosphate. False requires available noncontact geometry. & Boolean / classes\\\midrule
ADMET & \path{NPR1}; \path{NPR2} & Smallest/largest and middle/largest principal moments of inertia, respectively. & Ratio\\
ADMET & \path{RadiusOfGyration} & Mass-weighted radius of gyration; molecular spatial extent. & \AA\\
ADMET & \path{Asphericity}; \path{SpherocityIndex} & Mass-weighted gyration asphericity and unweighted gyration spherocity, respectively. & Unitless\\
ADMET & \path{PBF} & Mean distance from the molecular plane of best fit. & \AA\\
ADMET & \path{conformers}; \path{optimization}; \path{status} & Contributing conformer count, optimization method and descriptor availability. & Metadata\\\bottomrule
\end{longtable}
\textbf{Computation and mapping.} Protein uses a unique whole-chain WT sequence match and the first structural model; pLDDT uses C$\alpha$ confidence from verified AlphaFold files. RNA confidence requires verified original prediction files with matching atom identity. Contacts and nearest neighbors use observed coordinates. Complexes use the first model, finite heavy atoms and coherent residue conformers. PPI/PDNA use declared opposite partner groups; PLig uses annotated ligand copies. SASA uses a 1.4\,\AA\ probe and 100 points per atom. The single-chain legacy profile uses observed atoms without a heavy-atom completeness gate; complex SASA checks required WT heavy atoms. PRNA distances, counts and SASA may be retained for audit but are not forwarded in its contact-only packet.\par
\textbf{ADMET conformers.} The recorded producer generates up to three ETKDGv3 conformers with seed~1, attempts MMFF94 or UFF optimization and reports the componentwise median of returned conformers, rounded to four decimals; optimization return status does not filter conformers. These describe isolated shape, not a bound pose.\par
\textbf{Availability and examples.} \path{not_requested} denotes a disabled input arm, \path{unavailable} absent requested evidence and \path{partial} incomplete coverage where used. Null is unknown; an observed zero is valid. Unreviewed PRNA geometry is unavailable, not false. Recorded examples include cgreGFP site~199 (pLDDT 98.56, SASA 97.10\,\AA$^2$, five C$\alpha$ contacts), a direct RNA-base contact in 4BS2, and two contacting ligand atoms at 3.9747\,\AA\ in 1A4H. Original requests retain exact profile identifiers and all values (Supplementary Figs.~1--2).\par
\endgroup
\fi
\ifdefined\EVAgentShowInputFigures
\begingroup\setlength{\parindent}{0pt}\setlength{\parskip}{0pt}
\noindent\begin{minipage}{\linewidth}
\begin{minipage}[t]{0.48\textwidth}\raggedright\fontsize{7.5}{8.7}\selectfont\textbf{System message (a,\allowbreak{}b)}\par\smallskip Predict variant effects on the assay specified in the task context and readout definition. Use only the supplied reference,\allowbreak{} candidates and optional evidence; no measured outcomes are supplied. Higher scores follow task.score\_target.higher\_score\_means. Use independent dimensionless scores in [-1,\allowbreak{}1]:\allowbreak{} negative means lower,\allowbreak{} zero neutral,\allowbreak{} and positive higher relative to the reference in that direction. Keep one scale across batches; do not normalize within a batch. Missing evidence is unknown,\allowbreak{} not zero. Follow the supplied coordinate mappings,\allowbreak{} feature definitions and units. Return only the JSON specified by output\_contract,\allowbreak{} with one finite predicted\_score per variant\_id.\par\end{minipage}\hfill
\begin{minipage}[t]{0.48\textwidth}\raggedright\fontsize{7.5}{8.7}\selectfont\textbf{System message (c,\allowbreak{}d)}\par\smallskip Predict the specified ADMET endpoint for each supplied molecule using its full SMILES,\allowbreak{} task context and optional structure evidence. No measured outcomes are supplied. Return independent scores in [-1,\allowbreak{}1]. For regression,\allowbreak{} higher means a larger endpoint readout; for classification,\allowbreak{} higher means greater propensity for the defined label 1. Follow the supplied units and encoding. Scores are dimensionless,\allowbreak{} not physical values or calibrated probabilities; zero has no special reference or decision threshold. Keep one scale across batches and rounds of the same endpoint; do not normalize within a batch or compare different endpoints. Missing structure is unknown,\allowbreak{} not zero. Follow the supplied feature definitions. Return only the JSON specified by output\_contract,\allowbreak{} with one finite predicted\_score per variant\_id.\par\end{minipage}
\par\medskip\hrule\medskip
\begin{minipage}[t]{0.48\textwidth}\raggedright\fontsize{7.5}{8.6}\selectfont
\textbf{a,\allowbreak{} Protein variant-effect prediction}\par\smallskip
\textbf{User message (excerpt)}\par
{\ttfamily\fontsize{7}{7.5}\selectfont\raggedright\hyphenpenalty=10000
{\hangindent=0em\hangafter=1\noindent\hspace*{0em}\{\par}
{\hangindent=0.5em\hangafter=1\noindent\hspace*{0.5em}"task":\allowbreak{} \{"assay\_id":\allowbreak{} "D7PM05\_CLYGR\_Somermeyer\_2022",\allowbreak{}\par}
{\hangindent=1em\hangafter=1\noindent\hspace*{1em}"assay\_context":\allowbreak{} \{"molecule\_name":\allowbreak{} "Green fluorescent protein cgreGFP",\allowbreak{}\par}
{\hangindent=1.5em\hangafter=1\noindent\hspace*{1.5em}"selection\_assay":\allowbreak{} "Fluorescence",\allowbreak{} "selection\_type":\allowbreak{} "FACS"\},\allowbreak{}\par}
{\hangindent=1em\hangafter=1\noindent\hspace*{1em}"readout\_definition":\allowbreak{} \{"assay\_description":\allowbreak{} "Fluorescence"\},\allowbreak{}\par}
{\hangindent=1em\hangafter=1\noindent\hspace*{1em}"score\_target":\allowbreak{} \{"higher\_score\_means":\allowbreak{} "Larger values of the original readout \textbackslash{}"replicates\_mean\_brightness\textbackslash{}" correspond to the higher ProteinGym benchmark direction."\}\},\allowbreak{}\par}
{\hangindent=0.5em\hangafter=1\noindent\hspace*{0.5em}"reference":\allowbreak{} \{"kind":\allowbreak{} "single\_sequence",\allowbreak{} "molecule\_type":\allowbreak{} "protein"\},\allowbreak{}\par}
{\hangindent=0.5em\hangafter=1\noindent\hspace*{0.5em}"candidates":\allowbreak{} [\{"variant\_id":\allowbreak{} "M001",\allowbreak{} "sites":\allowbreak{} [\par}
{\hangindent=1em\hangafter=1\noindent\hspace*{1em}\{"sequence\_index\_1based":\allowbreak{} 199,\allowbreak{} "wt":\allowbreak{} "Y",\allowbreak{} "mutant":\allowbreak{} "C"\},\allowbreak{}\par}
{\hangindent=1em\hangafter=1\noindent\hspace*{1em}\{"sequence\_index\_1based":\allowbreak{} 213,\allowbreak{} "wt":\allowbreak{} "D",\allowbreak{} "mutant":\allowbreak{} "E"\}]\}],\allowbreak{}\par}
{\hangindent=0.5em\hangafter=1\noindent\hspace*{0.5em}"evidence":\allowbreak{} \{\par}
{\hangindent=1em\hangafter=1\noindent\hspace*{1em}"msa":\allowbreak{} \{"variants":\allowbreak{} [\{"variant\_id":\allowbreak{} "M001",\allowbreak{} "sites":\allowbreak{} [\par}
{\hangindent=1.5em\hangafter=1\noindent\hspace*{1.5em}\{"sequence\_index\_1based":\allowbreak{} 199,\allowbreak{} "features":\allowbreak{} \{\par}
{\hangindent=2em\hangafter=1\noindent\hspace*{2em}"site\_log\_frequency\_ratio":\allowbreak{} -3.52448,\allowbreak{}\par}
{\hangindent=2em\hangafter=1\noindent\hspace*{2em}"non\_gap\_effective\_depth":\allowbreak{} 134.428,\allowbreak{}\par}
{\hangindent=2em\hangafter=1\noindent\hspace*{2em}"gap\_fraction":\allowbreak{} 0.0347\}\}]\}]\},\allowbreak{}\par}
{\hangindent=1em\hangafter=1\noindent\hspace*{1em}"structure":\allowbreak{} \{"variants":\allowbreak{} [\{"variant\_id":\allowbreak{} "M001",\allowbreak{} "sites":\allowbreak{} [\par}
{\hangindent=1.5em\hangafter=1\noindent\hspace*{1.5em}\{"sequence\_index\_1based":\allowbreak{} 199,\allowbreak{} "features":\allowbreak{} \{\par}
{\hangindent=2em\hangafter=1\noindent\hspace*{2em}"plddt":\allowbreak{} 98.56,\allowbreak{} "sasa\_a2":\allowbreak{} 97.1,\allowbreak{}\par}
{\hangindent=2em\hangafter=1\noindent\hspace*{2em}"nonlocal\_ca\_contacts\_8a":\allowbreak{} 5\}\}]\}]\}\},\allowbreak{}\par}
{\hangindent=0.5em\hangafter=1\noindent\hspace*{0.5em}"output\_contract":\allowbreak{} \{"format":\allowbreak{} "json",\allowbreak{} "root\_key":\allowbreak{} "variants"\}\par}
{\hangindent=0em\hangafter=1\noindent\hspace*{0em}\}\par}
}
\smallskip\textbf{Assistant response (excerpt)}\par
{\ttfamily\fontsize{7}{7.5}\selectfont\raggedright\hyphenpenalty=10000
{\hangindent=0em\hangafter=1\noindent\hspace*{0em}\{"variants":\allowbreak{}[\{"variant\_id":\allowbreak{}"M001",\allowbreak{}"predicted\_score":\allowbreak{}-0.22\}]\}\par}
}
\end{minipage}\hfill
\begin{minipage}[t]{0.48\textwidth}\raggedright\fontsize{7.5}{8.6}\selectfont
\textbf{b,\allowbreak{} RNA variant-effect prediction}\par\smallskip
\textbf{User message (excerpt)}\par
{\ttfamily\fontsize{7}{7.5}\selectfont\raggedright\hyphenpenalty=10000
{\hangindent=0em\hangafter=1\noindent\hspace*{0em}\{\par}
{\hangindent=0.5em\hangafter=1\noindent\hspace*{0.5em}"task":\allowbreak{} \{"assay\_id":\allowbreak{} "Tome\_2014\_GFP\_aptamer",\allowbreak{}\par}
{\hangindent=1em\hangafter=1\noindent\hspace*{1em}"assay\_context":\allowbreak{} \{"RNA\_TYPE":\allowbreak{} "Aptamer"\},\allowbreak{}\par}
{\hangindent=1em\hangafter=1\noindent\hspace*{1em}"readout\_definition":\allowbreak{} \{"assay\_description":\allowbreak{} "Deep mutational scanning assay measuring the binding affinity of RNA aptamer variants to their target proteins using in vitro transcription"\},\allowbreak{}\par}
{\hangindent=1em\hangafter=1\noindent\hspace*{1em}"score\_target":\allowbreak{} \{"higher\_score\_means":\allowbreak{} "Higher processed RNAGym DMS\_score; keep the supplied direction without additional sign inversion."\}\},\allowbreak{}\par}
{\hangindent=0.5em\hangafter=1\noindent\hspace*{0.5em}"reference":\allowbreak{} \{"kind":\allowbreak{} "single\_sequence",\allowbreak{} "molecule\_type":\allowbreak{} "rna"\},\allowbreak{}\par}
{\hangindent=0.5em\hangafter=1\noindent\hspace*{0.5em}"candidates":\allowbreak{} [\{"variant\_id":\allowbreak{} "M001",\allowbreak{} "sites":\allowbreak{} [\par}
{\hangindent=1em\hangafter=1\noindent\hspace*{1em}\{"sequence\_index\_1based":\allowbreak{} 10,\allowbreak{} "wt":\allowbreak{} "C",\allowbreak{} "mutant":\allowbreak{} "U"\},\allowbreak{}\par}
{\hangindent=1em\hangafter=1\noindent\hspace*{1em}\{"sequence\_index\_1based":\allowbreak{} 73,\allowbreak{} "wt":\allowbreak{} "C",\allowbreak{} "mutant":\allowbreak{} "U"\}]\}],\allowbreak{}\par}
{\hangindent=0.5em\hangafter=1\noindent\hspace*{0.5em}"evidence":\allowbreak{} \{\par}
{\hangindent=1em\hangafter=1\noindent\hspace*{1em}"msa":\allowbreak{} \{"status":\allowbreak{} "unavailable"\},\allowbreak{}\par}
{\hangindent=1em\hangafter=1\noindent\hspace*{1em}"structure":\allowbreak{} \{"variants":\allowbreak{} [\{"variant\_id":\allowbreak{} "M001",\allowbreak{} "sites":\allowbreak{} [\par}
{\hangindent=1.5em\hangafter=1\noindent\hspace*{1.5em}\{"sequence\_index\_1based":\allowbreak{} 10,\allowbreak{} "features":\allowbreak{} \{\par}
{\hangindent=2em\hangafter=1\noindent\hspace*{2em}"anchor\_atom":\allowbreak{} "C4'",\allowbreak{} "nonlocal\_neighbors\_8a":\allowbreak{} 0,\allowbreak{}\par}
{\hangindent=2em\hangafter=1\noindent\hspace*{2em}"plddt":\allowbreak{} 37.96\}\}]\}]\}\},\allowbreak{}\par}
{\hangindent=0.5em\hangafter=1\noindent\hspace*{0.5em}"output\_contract":\allowbreak{} \{"format":\allowbreak{} "json",\allowbreak{} "root\_key":\allowbreak{} "variants"\}\par}
{\hangindent=0em\hangafter=1\noindent\hspace*{0em}\}\par}
}
\smallskip\textbf{Assistant response (excerpt)}\par
{\ttfamily\fontsize{7}{7.5}\selectfont\raggedright\hyphenpenalty=10000
{\hangindent=0em\hangafter=1\noindent\hspace*{0em}\{"variants":\allowbreak{}[\{"variant\_id":\allowbreak{}"M001",\allowbreak{}"predicted\_score":\allowbreak{}-0.32\}]\}\par}
}
\end{minipage}
\par\medskip
\begin{minipage}[t]{0.48\textwidth}\raggedright\fontsize{7.5}{8.6}\selectfont
\textbf{c,\allowbreak{} ADMET classification}\par\smallskip
\textbf{User message (excerpt)}\par
{\ttfamily\fontsize{7}{7.5}\selectfont\raggedright\hyphenpenalty=10000
{\hangindent=0em\hangafter=1\noindent\hspace*{0em}\{\par}
{\hangindent=0.5em\hangafter=1\noindent\hspace*{0.5em}"task":\allowbreak{} \{"assay\_id":\allowbreak{} "ames",\allowbreak{} "kind":\allowbreak{} "classification",\allowbreak{} "metric":\allowbreak{} "auroc",\allowbreak{}\par}
{\hangindent=1em\hangafter=1\noindent\hspace*{1em}"assay\_description":\allowbreak{} "Ames bacterial mutagenicity; higher score means more likely mutagenic (positive Ames test).",\allowbreak{}\par}
{\hangindent=1em\hangafter=1\noindent\hspace*{1em}"score\_target":\allowbreak{} \{"higher\_score\_means":\allowbreak{} "Higher score means greater propensity for the positive class defined by the endpoint; this is not a calibrated probability."\}\},\allowbreak{}\par}
{\hangindent=0.5em\hangafter=1\noindent\hspace*{0.5em}"reference":\allowbreak{} \{"kind":\allowbreak{} "independent\_molecules"\},\allowbreak{}\par}
{\hangindent=0.5em\hangafter=1\noindent\hspace*{0.5em}"candidates":\allowbreak{} [\{"variant\_id":\allowbreak{} "M00903",\allowbreak{} "kind":\allowbreak{} "molecule",\allowbreak{}\par}
{\hangindent=1em\hangafter=1\noindent\hspace*{1em}"smiles":\allowbreak{} "OC1c2ccccc2-c2cc3ccc4ccccc4c3cc2C1O"\}],\allowbreak{}\par}
{\hangindent=0.5em\hangafter=1\noindent\hspace*{0.5em}"evidence":\allowbreak{} \{\par}
{\hangindent=1em\hangafter=1\noindent\hspace*{1em}"structure":\allowbreak{} \{"molecules":\allowbreak{} [\{"variant\_id":\allowbreak{} "M00903",\allowbreak{}\par}
{\hangindent=1.5em\hangafter=1\noindent\hspace*{1.5em}"shape":\allowbreak{} \{"NPR1":\allowbreak{} 0.1956,\allowbreak{} "NPR2":\allowbreak{} 0.8333,\allowbreak{}\par}
{\hangindent=2em\hangafter=1\noindent\hspace*{2em}"RadiusOfGyration":\allowbreak{} 3.8005\}\}]\}\},\allowbreak{}\par}
{\hangindent=0.5em\hangafter=1\noindent\hspace*{0.5em}"output\_contract":\allowbreak{} \{"format":\allowbreak{} "json",\allowbreak{} "root\_key":\allowbreak{} "variants"\}\par}
{\hangindent=0em\hangafter=1\noindent\hspace*{0em}\}\par}
}
\smallskip\textbf{Assistant response (excerpt)}\par
{\ttfamily\fontsize{7}{7.5}\selectfont\raggedright\hyphenpenalty=10000
{\hangindent=0em\hangafter=1\noindent\hspace*{0em}\{"variants":\allowbreak{}[\{"variant\_id":\allowbreak{}"M00903",\allowbreak{}"predicted\_score":\allowbreak{}0.35\}]\}\par}
}
\end{minipage}\hfill
\begin{minipage}[t]{0.48\textwidth}\raggedright\fontsize{7.5}{8.6}\selectfont
\textbf{d,\allowbreak{} ADMET regression}\par\smallskip
\textbf{User message (excerpt)}\par
{\ttfamily\fontsize{7}{7.5}\selectfont\raggedright\hyphenpenalty=10000
{\hangindent=0em\hangafter=1\noindent\hspace*{0em}\{\par}
{\hangindent=0.5em\hangafter=1\noindent\hspace*{0.5em}"task":\allowbreak{} \{"assay\_id":\allowbreak{} "lipophilicity\_astrazeneca",\allowbreak{}\par}
{\hangindent=1em\hangafter=1\noindent\hspace*{1em}"kind":\allowbreak{} "regression",\allowbreak{} "metric":\allowbreak{} "spearman",\allowbreak{}\par}
{\hangindent=1em\hangafter=1\noindent\hspace*{1em}"assay\_description":\allowbreak{} "Lipophilicity,\allowbreak{} experimental octanol/water logD at pH 7.4; higher means more lipophilic.",\allowbreak{}\par}
{\hangindent=1em\hangafter=1\noindent\hspace*{1em}"score\_target":\allowbreak{} \{"higher\_score\_means":\allowbreak{} "Higher score means a higher numerical endpoint readout in the supplied definition; this is an ordinal score,\allowbreak{} not a prediction in physical units."\}\},\allowbreak{}\par}
{\hangindent=0.5em\hangafter=1\noindent\hspace*{0.5em}"reference":\allowbreak{} \{"kind":\allowbreak{} "independent\_molecules"\},\allowbreak{}\par}
{\hangindent=0.5em\hangafter=1\noindent\hspace*{0.5em}"candidates":\allowbreak{} [\{"variant\_id":\allowbreak{} "M00661",\allowbreak{} "kind":\allowbreak{} "molecule"\}],\allowbreak{}\par}
{\hangindent=0.5em\hangafter=1\noindent\hspace*{0.5em}"evidence":\allowbreak{} \{\par}
{\hangindent=1em\hangafter=1\noindent\hspace*{1em}"structure":\allowbreak{} \{"molecules":\allowbreak{} [\{"variant\_id":\allowbreak{} "M00661",\allowbreak{}\par}
{\hangindent=1.5em\hangafter=1\noindent\hspace*{1.5em}"conformers":\allowbreak{} 3,\allowbreak{}\par}
{\hangindent=1.5em\hangafter=1\noindent\hspace*{1.5em}"shape":\allowbreak{} \{"NPR1":\allowbreak{} 0.3717,\allowbreak{} "NPR2":\allowbreak{} 0.8215,\allowbreak{}\par}
{\hangindent=2em\hangafter=1\noindent\hspace*{2em}"RadiusOfGyration":\allowbreak{} 4.7455\}\}]\}\},\allowbreak{}\par}
{\hangindent=0.5em\hangafter=1\noindent\hspace*{0.5em}"output\_contract":\allowbreak{} \{"format":\allowbreak{} "json",\allowbreak{} "root\_key":\allowbreak{} "variants"\}\par}
{\hangindent=0em\hangafter=1\noindent\hspace*{0em}\}\par}
}
\smallskip\textbf{Assistant response (excerpt)}\par
{\ttfamily\fontsize{7}{7.5}\selectfont\raggedright\hyphenpenalty=10000
{\hangindent=0em\hangafter=1\noindent\hspace*{0em}\{"variants":\allowbreak{}[\{"variant\_id":\allowbreak{}"M00661",\allowbreak{}"predicted\_score":\allowbreak{}0.8\}]\}\par}
}
\end{minipage}
\par\medskip
{\footnotesize
\noindent\textbf{Supplementary Fig. 1 | Zero-shot input and output examples for single molecules}\par\smallskip
\textbf{a--d,\allowbreak{}} Recorded Gemini 3.8 Flash requests at medium effort. Complete shared system messages and user excerpts with original hierarchy and wording are shown. Sequences,\allowbreak{} SMILES in d,\allowbreak{} other fields and remaining candidates are omitted. First-site evidence accompanies the two-substitution protein/RNA candidates. Responses contain one actual item. Full records:\allowbreak{} \path{data/zero_shot_eight_task_examples.json} (Supplementary Data~2).}\par
\end{minipage}
\endgroup
\clearpage
\begingroup\setlength{\parindent}{0pt}\setlength{\parskip}{0pt}
\noindent\begin{minipage}{\linewidth}
\begin{minipage}[t]{1\textwidth}\raggedright\fontsize{7.5}{8.7}\selectfont\textbf{System message (a--d)}\par\smallskip Predict the assay outcome specified in the user message for each supplied candidate. Use only the supplied task context,\allowbreak{} reference molecules,\allowbreak{} candidate descriptions,\allowbreak{} and optional evidence. This is a zero-shot task:\allowbreak{} no measured candidate outcomes or measured reference examples are supplied. Score each candidate independently according to the stated score target and output contract. Do not normalize scores or ranks within the candidate batch. Treat unavailable evidence as unknown,\allowbreak{} not as zero. Respect the stated coordinate mappings,\allowbreak{} feature definitions,\allowbreak{} units,\allowbreak{} and evidence limitations. Do not invent missing measurements or evidence. Return only the JSON required by the output contract,\allowbreak{} with exactly one finite score for each supplied variant ID.\par\end{minipage}
\par\medskip\hrule\medskip
\begin{minipage}[t]{0.48\textwidth}\raggedright\fontsize{7.5}{8.6}\selectfont
\textbf{a,\allowbreak{} Protein--protein binding}\par\smallskip
\textbf{User message (excerpt)}\par
{\ttfamily\fontsize{7}{7.5}\selectfont\raggedright\hyphenpenalty=10000
{\hangindent=0em\hangafter=1\noindent\hspace*{0em}\{\par}
{\hangindent=0.5em\hangafter=1\noindent\hspace*{0.5em}"task":\allowbreak{} \{"assay\_id":\allowbreak{} "abagym\_\_272ef615e4ded8191fc77b8e",\allowbreak{}\par}
{\hangindent=1em\hangafter=1\noindent\hspace*{1em}"score\_target":\allowbreak{} \{"higher\_score\_means":\allowbreak{} "stronger binding in the frozen benchmark direction"\}\},\allowbreak{}\par}
{\hangindent=0.5em\hangafter=1\noindent\hspace*{0.5em}"reference":\allowbreak{} \{"reference\_complex\_id":\allowbreak{} "D441\_1mlc",\allowbreak{}\par}
{\hangindent=1em\hangafter=1\noindent\hspace*{1em}"chains":\allowbreak{} [\{"chain\_id":\allowbreak{} "A"\},\allowbreak{} \{"chain\_id":\allowbreak{} "H"\},\allowbreak{} \{"chain\_id":\allowbreak{} "L"\}]\},\allowbreak{}\par}
{\hangindent=0.5em\hangafter=1\noindent\hspace*{0.5em}"candidates":\allowbreak{} [\{"variant\_id":\allowbreak{} "v\_7a23126ba7e1cb07bdb5",\allowbreak{}\par}
{\hangindent=1em\hangafter=1\noindent\hspace*{1em}"sites":\allowbreak{} [\{"chain\_id":\allowbreak{} "L",\allowbreak{} "sequence\_index\_1based":\allowbreak{} 86,\allowbreak{}\par}
{\hangindent=1.5em\hangafter=1\noindent\hspace*{1.5em}"pdb\_residue\_number":\allowbreak{} 86,\allowbreak{} "wt":\allowbreak{} "Y",\allowbreak{} "mutant":\allowbreak{} "G"\}]\}],\allowbreak{}\par}
{\hangindent=0.5em\hangafter=1\noindent\hspace*{0.5em}"evidence":\allowbreak{} \{\par}
{\hangindent=1em\hangafter=1\noindent\hspace*{1em}"msa":\allowbreak{} \{"definition":\allowbreak{} \{"common":\allowbreak{} \{"task":\allowbreak{} "Predict only the stated assay readout and its declared direction. Higher is not automatically healthier or biologically preferable."\}\},\allowbreak{}\par}
{\hangindent=1.5em\hangafter=1\noindent\hspace*{1.5em}"variants":\allowbreak{} [\{"variant\_id":\allowbreak{} "v\_7a23126ba7e1cb07bdb5",\allowbreak{}\par}
{\hangindent=2em\hangafter=1\noindent\hspace*{2em}"sites":\allowbreak{} [\{"chain\_id":\allowbreak{} "L",\allowbreak{} "sequence\_index\_1based":\allowbreak{} 86,\allowbreak{}\par}
{\hangindent=2.5em\hangafter=1\noindent\hspace*{2.5em}"features":\allowbreak{} \{"p\_wt":\allowbreak{} 0.93458997,\allowbreak{}\par}
{\hangindent=3em\hangafter=1\noindent\hspace*{3em}"p\_mutant":\allowbreak{} 0.000077099\}\}]\}]\},\allowbreak{}\par}
{\hangindent=1em\hangafter=1\noindent\hspace*{1em}"structure":\allowbreak{} \{"variants":\allowbreak{} [\{"variant\_id":\allowbreak{} "v\_7a23126ba7e1cb07bdb5",\allowbreak{}\par}
{\hangindent=1.5em\hangafter=1\noindent\hspace*{1.5em}"sites":\allowbreak{} [\{"chain\_id":\allowbreak{} "L",\allowbreak{} "sequence\_index\_1based":\allowbreak{} 86,\allowbreak{}\par}
{\hangindent=2em\hangafter=1\noindent\hspace*{2em}"features":\allowbreak{} \{"partner\_chain\_ids":\allowbreak{} ["A"],\allowbreak{}\par}
{\hangindent=2.5em\hangafter=1\noindent\hspace*{2.5em}"partner\_contact\_count\_5A":\allowbreak{} 0,\allowbreak{}\par}
{\hangindent=2.5em\hangafter=1\noindent\hspace*{2.5em}"min\_partner\_heavy\_distance\_A":\allowbreak{} 20.81065856\}\}]\}]\}\},\allowbreak{}\par}
{\hangindent=0.5em\hangafter=1\noindent\hspace*{0.5em}"output\_contract":\allowbreak{} \{"format":\allowbreak{} "json",\allowbreak{} "root\_key":\allowbreak{} "variants"\}\par}
{\hangindent=0em\hangafter=1\noindent\hspace*{0em}\}\par}
}
\smallskip\textbf{Assistant response (excerpt)}\par
{\ttfamily\fontsize{7}{7.5}\selectfont\raggedright\hyphenpenalty=10000
{\hangindent=0em\hangafter=1\noindent\hspace*{0em}\{"variants":\allowbreak{}[\{"variant\_id":\allowbreak{}"v\_7a23126ba7e1cb07bdb5",\allowbreak{}"predicted\_score":\allowbreak{}-0.65\}]\}\par}
}
\end{minipage}\hfill
\begin{minipage}[t]{0.48\textwidth}\raggedright\fontsize{7.5}{8.6}\selectfont
\textbf{b,\allowbreak{} Protein--RNA binding}\par\smallskip
\textbf{User message (excerpt)}\par
{\ttfamily\fontsize{7}{7.5}\selectfont\raggedright\hyphenpenalty=10000
{\hangindent=0em\hangafter=1\noindent\hspace*{0em}\{\par}
{\hangindent=0.5em\hangafter=1\noindent\hspace*{0.5em}"task":\allowbreak{} \{"assay\_id":\allowbreak{} "nabe\_\_78421dccc0ef5fe75dbbc934",\allowbreak{}\par}
{\hangindent=1em\hangafter=1\noindent\hspace*{1em}"score\_target":\allowbreak{} \{"higher\_score\_means":\allowbreak{} "stronger binding in the frozen benchmark direction"\}\},\allowbreak{}\par}
{\hangindent=0.5em\hangafter=1\noindent\hspace*{0.5em}"reference":\allowbreak{} \{"reference\_complex\_id":\allowbreak{} "4BS2",\allowbreak{}\par}
{\hangindent=1em\hangafter=1\noindent\hspace*{1em}"chains":\allowbreak{} [\{"chain\_id":\allowbreak{} "A"\},\allowbreak{}\par}
{\hangindent=1.5em\hangafter=1\noindent\hspace*{1.5em}\{"chain\_id":\allowbreak{} "B",\allowbreak{} "sequence":\allowbreak{} "GUGUGAAUGAAU"\}]\},\allowbreak{}\par}
{\hangindent=0.5em\hangafter=1\noindent\hspace*{0.5em}"candidates":\allowbreak{} [\{"variant\_id":\allowbreak{} "v\_7aaece825da45ea86ed9",\allowbreak{}\par}
{\hangindent=1em\hangafter=1\noindent\hspace*{1em}"sites":\allowbreak{} [\{"chain\_id":\allowbreak{} "A",\allowbreak{} "sequence\_index\_1based":\allowbreak{} 10,\allowbreak{}\par}
{\hangindent=1.5em\hangafter=1\noindent\hspace*{1.5em}"pdb\_residue\_number":\allowbreak{} 105,\allowbreak{} "wt":\allowbreak{} "D",\allowbreak{} "mutant":\allowbreak{} "A"\}]\}],\allowbreak{}\par}
{\hangindent=0.5em\hangafter=1\noindent\hspace*{0.5em}"evidence":\allowbreak{} \{\par}
{\hangindent=1em\hangafter=1\noindent\hspace*{1em}"msa":\allowbreak{} \{"definition":\allowbreak{} \{"common":\allowbreak{} \{"task":\allowbreak{} "Predict only the stated assay readout and its declared direction. Higher is not automatically healthier or biologically preferable."\}\},\allowbreak{}\par}
{\hangindent=1.5em\hangafter=1\noindent\hspace*{1.5em}"variants":\allowbreak{} [\{"variant\_id":\allowbreak{} "v\_7aaece825da45ea86ed9",\allowbreak{}\par}
{\hangindent=2em\hangafter=1\noindent\hspace*{2em}"sites":\allowbreak{} [\{"chain\_id":\allowbreak{} "A",\allowbreak{} "sequence\_index\_1based":\allowbreak{} 10,\allowbreak{}\par}
{\hangindent=2.5em\hangafter=1\noindent\hspace*{2.5em}"features":\allowbreak{} \{"status":\allowbreak{} "no\_valid\_homolog\_at\_column",\allowbreak{}\par}
{\hangindent=3em\hangafter=1\noindent\hspace*{3em}"p\_wt":\allowbreak{} null,\allowbreak{} "p\_mutant":\allowbreak{} null\}\}]\}]\},\allowbreak{}\par}
{\hangindent=1em\hangafter=1\noindent\hspace*{1em}"structure":\allowbreak{} \{"variants":\allowbreak{} [\{"variant\_id":\allowbreak{} "v\_7aaece825da45ea86ed9",\allowbreak{}\par}
{\hangindent=1.5em\hangafter=1\noindent\hspace*{1.5em}"sites":\allowbreak{} [\{"chain\_id":\allowbreak{} "A",\allowbreak{} "sequence\_index\_1based":\allowbreak{} 10,\allowbreak{}\par}
{\hangindent=2em\hangafter=1\noindent\hspace*{2em}"features":\allowbreak{} \{"direct\_rna\_contact":\allowbreak{} true,\allowbreak{}\par}
{\hangindent=2.5em\hangafter=1\noindent\hspace*{2.5em}"rna\_contact\_moieties":\allowbreak{} ["base"]\}\}]\}]\}\},\allowbreak{}\par}
{\hangindent=0.5em\hangafter=1\noindent\hspace*{0.5em}"output\_contract":\allowbreak{} \{"format":\allowbreak{} "json",\allowbreak{} "root\_key":\allowbreak{} "variants"\}\par}
{\hangindent=0em\hangafter=1\noindent\hspace*{0em}\}\par}
}
\smallskip\textbf{Assistant response (excerpt)}\par
{\ttfamily\fontsize{7}{7.5}\selectfont\raggedright\hyphenpenalty=10000
{\hangindent=0em\hangafter=1\noindent\hspace*{0em}\{"variants":\allowbreak{}[\{"variant\_id":\allowbreak{}"v\_7aaece825da45ea86ed9",\allowbreak{}"predicted\_score":\allowbreak{}-0.25\}]\}\par}
}
\end{minipage}
\par\medskip
\begin{minipage}[t]{0.48\textwidth}\raggedright\fontsize{7.5}{8.6}\selectfont
\textbf{c,\allowbreak{} Protein--DNA binding}\par\smallskip
\textbf{User message (excerpt)}\par
{\ttfamily\fontsize{7}{7.5}\selectfont\raggedright\hyphenpenalty=10000
{\hangindent=0em\hangafter=1\noindent\hspace*{0em}\{\par}
{\hangindent=0.5em\hangafter=1\noindent\hspace*{0.5em}"task":\allowbreak{} \{"assay\_id":\allowbreak{} "ee5e0dcd307d25d6066bdac0",\allowbreak{}\par}
{\hangindent=1em\hangafter=1\noindent\hspace*{1em}"assay\_description":\allowbreak{} "Relative effect of the supplied substitutions on binding affinity to the specified partner",\allowbreak{}\par}
{\hangindent=1em\hangafter=1\noindent\hspace*{1em}"score\_target":\allowbreak{} \{"higher\_score\_means":\allowbreak{} "stronger binding affinity"\}\},\allowbreak{}\par}
{\hangindent=0.5em\hangafter=1\noindent\hspace*{0.5em}"reference":\allowbreak{} \{"reference\_complex\_id":\allowbreak{} "1J5N",\allowbreak{}\par}
{\hangindent=1em\hangafter=1\noindent\hspace*{1em}"chains":\allowbreak{} [\{"chain\_id":\allowbreak{} "A"\},\allowbreak{}\par}
{\hangindent=1.5em\hangafter=1\noindent\hspace*{1.5em}\{"chain\_id":\allowbreak{} "B",\allowbreak{} "sequence":\allowbreak{} "GGGGTGATTGTTCAG"\},\allowbreak{}\par}
{\hangindent=1.5em\hangafter=1\noindent\hspace*{1.5em}\{"chain\_id":\allowbreak{} "C",\allowbreak{} "sequence":\allowbreak{} "CTGAACAATCACCCC"\}]\},\allowbreak{}\par}
{\hangindent=0.5em\hangafter=1\noindent\hspace*{0.5em}"candidates":\allowbreak{} [\{"variant\_id":\allowbreak{} "M001",\allowbreak{} "sites":\allowbreak{} [\par}
{\hangindent=1em\hangafter=1\noindent\hspace*{1em}\{"chain\_id":\allowbreak{} "A",\allowbreak{} "sequence\_index\_1based":\allowbreak{} 54,\allowbreak{}\par}
{\hangindent=1.5em\hangafter=1\noindent\hspace*{1.5em}"pdb\_residue\_number":\allowbreak{} 54,\allowbreak{} "wt":\allowbreak{} "K",\allowbreak{} "mutant":\allowbreak{} "A"\}]\}],\allowbreak{}\par}
{\hangindent=0.5em\hangafter=1\noindent\hspace*{0.5em}"evidence":\allowbreak{} \{\par}
{\hangindent=1em\hangafter=1\noindent\hspace*{1em}"msa":\allowbreak{} \{"variants":\allowbreak{} [\{"variant\_id":\allowbreak{} "M001",\allowbreak{} "sites":\allowbreak{} [\par}
{\hangindent=1.5em\hangafter=1\noindent\hspace*{1.5em}\{"chain\_id":\allowbreak{} "A",\allowbreak{} "sequence\_index\_1based":\allowbreak{} 54,\allowbreak{}\par}
{\hangindent=2em\hangafter=1\noindent\hspace*{2em}"features":\allowbreak{} \{"p\_wt":\allowbreak{} 0.17107876,\allowbreak{} "p\_mutant":\allowbreak{} 0.09594582\}\}]\}]\},\allowbreak{}\par}
{\hangindent=1em\hangafter=1\noindent\hspace*{1em}"structure":\allowbreak{} \{"variants":\allowbreak{} [\{"variant\_id":\allowbreak{} "M001",\allowbreak{} "sites":\allowbreak{} [\par}
{\hangindent=1.5em\hangafter=1\noindent\hspace*{1.5em}\{"chain\_id":\allowbreak{} "A",\allowbreak{} "sequence\_index\_1based":\allowbreak{} 54,\allowbreak{}\par}
{\hangindent=2em\hangafter=1\noindent\hspace*{2em}"features":\allowbreak{} \{"partner\_chain\_ids":\allowbreak{} ["B",\allowbreak{} "C"],\allowbreak{}\par}
{\hangindent=2.5em\hangafter=1\noindent\hspace*{2.5em}"partner\_contact\_count\_5A":\allowbreak{} 0,\allowbreak{}\par}
{\hangindent=2.5em\hangafter=1\noindent\hspace*{2.5em}"min\_partner\_heavy\_distance\_A":\allowbreak{} 5.72124411\}\}]\}]\}\},\allowbreak{}\par}
{\hangindent=0.5em\hangafter=1\noindent\hspace*{0.5em}"output\_contract":\allowbreak{} \{"format":\allowbreak{} "json",\allowbreak{} "root\_key":\allowbreak{} "variants"\}\par}
{\hangindent=0em\hangafter=1\noindent\hspace*{0em}\}\par}
}
\smallskip\textbf{Assistant response (excerpt)}\par
{\ttfamily\fontsize{7}{7.5}\selectfont\raggedright\hyphenpenalty=10000
{\hangindent=0em\hangafter=1\noindent\hspace*{0em}\{"variants":\allowbreak{}[\{"variant\_id":\allowbreak{}"M001",\allowbreak{}"predicted\_score":\allowbreak{}-0.05\}]\}\par}
}
\end{minipage}\hfill
\begin{minipage}[t]{0.48\textwidth}\raggedright\fontsize{7.5}{8.6}\selectfont
\textbf{d,\allowbreak{} Protein--ligand binding}\par\smallskip
\textbf{User message (excerpt)}\par
{\ttfamily\fontsize{7}{7.5}\selectfont\raggedright\hyphenpenalty=10000
{\hangindent=0em\hangafter=1\noindent\hspace*{0em}\{\par}
{\hangindent=0.5em\hangafter=1\noindent\hspace*{0.5em}"task":\allowbreak{} \{"assay\_id":\allowbreak{} "5c04bc7ab59e3f6cbb77f7b1",\allowbreak{}\par}
{\hangindent=1em\hangafter=1\noindent\hspace*{1em}"assay\_description":\allowbreak{} "Relative effect of the supplied substitutions on binding affinity to the specified partner",\allowbreak{}\par}
{\hangindent=1em\hangafter=1\noindent\hspace*{1em}"score\_target":\allowbreak{} \{"higher\_score\_means":\allowbreak{} "stronger binding affinity"\}\},\allowbreak{}\par}
{\hangindent=0.5em\hangafter=1\noindent\hspace*{0.5em}"reference":\allowbreak{} \{"reference\_complex\_id":\allowbreak{} "1A4H",\allowbreak{}\par}
{\hangindent=1em\hangafter=1\noindent\hspace*{1em}"partners":\allowbreak{} \{"pdb\_ligand\_id":\allowbreak{} "GDM"\}\},\allowbreak{}\par}
{\hangindent=0.5em\hangafter=1\noindent\hspace*{0.5em}"candidates":\allowbreak{} [\{"variant\_id":\allowbreak{} "M001",\allowbreak{} "sites":\allowbreak{} [\par}
{\hangindent=1em\hangafter=1\noindent\hspace*{1em}\{"chain\_id":\allowbreak{} "A",\allowbreak{} "sequence\_index\_1based":\allowbreak{} 88,\allowbreak{}\par}
{\hangindent=1.5em\hangafter=1\noindent\hspace*{1.5em}"pdb\_residue\_number":\allowbreak{} 88,\allowbreak{} "wt":\allowbreak{} "E",\allowbreak{} "mutant":\allowbreak{} "G"\},\allowbreak{}\par}
{\hangindent=1em\hangafter=1\noindent\hspace*{1em}\{"chain\_id":\allowbreak{} "A",\allowbreak{} "sequence\_index\_1based":\allowbreak{} 92,\allowbreak{}\par}
{\hangindent=1.5em\hangafter=1\noindent\hspace*{1.5em}"pdb\_residue\_number":\allowbreak{} 92,\allowbreak{} "wt":\allowbreak{} "N",\allowbreak{} "mutant":\allowbreak{} "L"\}]\}],\allowbreak{}\par}
{\hangindent=0.5em\hangafter=1\noindent\hspace*{0.5em}"evidence":\allowbreak{} \{\par}
{\hangindent=1em\hangafter=1\noindent\hspace*{1em}"msa":\allowbreak{} \{"variants":\allowbreak{} [\{"variant\_id":\allowbreak{} "M001",\allowbreak{} "sites":\allowbreak{} [\par}
{\hangindent=1.5em\hangafter=1\noindent\hspace*{1.5em}\{"chain\_id":\allowbreak{} "A",\allowbreak{} "sequence\_index\_1based":\allowbreak{} 88,\allowbreak{}\par}
{\hangindent=2em\hangafter=1\noindent\hspace*{2em}"features":\allowbreak{} \{"p\_wt":\allowbreak{} 0.65961600,\allowbreak{} "p\_mutant":\allowbreak{} 0.00242304\}\}]\}]\},\allowbreak{}\par}
{\hangindent=1em\hangafter=1\noindent\hspace*{1em}"structure":\allowbreak{} \{"variants":\allowbreak{} [\{"variant\_id":\allowbreak{} "M001",\allowbreak{} "sites":\allowbreak{} [\par}
{\hangindent=1.5em\hangafter=1\noindent\hspace*{1.5em}\{"chain\_id":\allowbreak{} "A",\allowbreak{} "sequence\_index\_1based":\allowbreak{} 88,\allowbreak{}\par}
{\hangindent=2em\hangafter=1\noindent\hspace*{2em}"features":\allowbreak{} \{"partner\_contact\_count\_5A":\allowbreak{} 2,\allowbreak{}\par}
{\hangindent=2.5em\hangafter=1\noindent\hspace*{2.5em}"min\_partner\_heavy\_distance\_A":\allowbreak{} 3.97469549,\allowbreak{}\par}
{\hangindent=2.5em\hangafter=1\noindent\hspace*{2.5em}"delta\_sasa\_partner\_A2":\allowbreak{} 11.25926701\}\}]\}]\}\},\allowbreak{}\par}
{\hangindent=0.5em\hangafter=1\noindent\hspace*{0.5em}"output\_contract":\allowbreak{} \{"format":\allowbreak{} "json",\allowbreak{} "root\_key":\allowbreak{} "variants"\}\par}
{\hangindent=0em\hangafter=1\noindent\hspace*{0em}\}\par}
}
\smallskip\textbf{Assistant response (excerpt)}\par
{\ttfamily\fontsize{7}{7.5}\selectfont\raggedright\hyphenpenalty=10000
{\hangindent=0em\hangafter=1\noindent\hspace*{0em}\{"variants":\allowbreak{}[\{"variant\_id":\allowbreak{}"M001",\allowbreak{}"predicted\_score":\allowbreak{}-0.85\}]\}\par}
}
\end{minipage}
\par\medskip
{\footnotesize
\noindent\textbf{Supplementary Fig. 2 | Zero-shot input and output examples for molecular interactions}\par\smallskip
\textbf{a--d,\allowbreak{}} Actual joint-input Gemini 3.8 Flash requests at medium reasoning effort. The shared system message is reproduced in full. User excerpts preserve the original JSON hierarchy and natural-language strings; numerical evidence is rounded for display. Protein sequences,\allowbreak{} ligand SMILES,\allowbreak{} other fields and remaining candidates are omitted. There are 25 candidates in a and 10 in b--d. The ligand-binding candidate has two substitutions,\allowbreak{} with first-site evidence shown. Responses retain one actual returned item. Complete messages and replies are in \path{data/zero_shot_eight_task_examples.json} (Supplementary Data~2).}\par
\end{minipage}
\endgroup
\fi
\clearpage
\par\Needspace{12\baselineskip}\noindent\textbf{Supplementary Table 8. Dataset coverage in few-shot prediction and iterative selection}\quad 
Assay counts describe the comparison cohorts and historical inventories. Static prediction, strict higher-order prediction and iterative selection use distinct cohorts; their counts are reported separately.\par
\begingroup\small\setlength{\tabcolsep}{3pt}\renewcommand{\arraystretch}{1.15}
\begin{longtable}{@{}>{\raggedright\arraybackslash}p{32mm}>{\raggedright\arraybackslash}p{27mm}r>{\raggedright\arraybackslash}p{35mm}>{\raggedright\arraybackslash}p{37mm}@{}}
\toprule Evaluation & Task & Assays & Measured support & Query or candidate set\\\midrule
Static few-shot & Protein & 64 & 32 single; up to 64 single + double & 250 mixed-order queries/assay\\
Static few-shot & RNA & 27 & 14--32 single; 46--64 cumulative & 250 mixed-order queries/assay\\
Static few-shot & Protein--protein & 14 & 24--32 single; 56--64 cumulative & 250 mixed-order queries/assay\\
Strict higher-order & Protein & 11 & 32/64/96, increasing maximum mutation order & 250 exact-order queries/stratum\\
Strict higher-order & RNA & 13 & $K/2K/3K$, $K=14$--32 & 250 exact-order queries/stratum\\
Iterative selection & Protein & 47 & 32 initially; add 32/round & Five disjoint pools of 1,000\\
Iterative selection & RNA & 18 & 32 initially; add 32/round & Five disjoint pools of 1,000\\
Iterative selection & Protein--protein & 36 & 32 initially; add 32/round & Five disjoint pools of 1,000\\
\bottomrule
\end{longtable}\endgroup
{\footnotesize Strict higher-order queries contain more mutations than every support example. The Protein inventory lists 11 assays; the four-mutation column in Fig.~2b uses 10, with eligibility varying by test order. The iterative PPI inventory contains 37 registered assays; the final paired comparison uses 36 after excluding an archived Argon GB1 unit-test fixture. Few-shot and iterative cohorts are independent of the zero-shot 206-assay cohort.}\par
\clearpage
\noindent\textbf{Supplementary Table 9. Prompt template for few-shot prediction}\quad


\begingroup\small\setlength{\tabcolsep}{4pt}\renewcommand{\arraystretch}{1.12}
\noindent\makebox[\linewidth][c]{%
\begin{tabular}{@{}>{\raggedright\arraybackslash}p{29mm}>{\raggedright\arraybackslash}p{51mm}>{\raggedright\arraybackslash}p{67mm}@{}}
\toprule
Component & Recorded user-message content & Meaning\\\midrule
Assay and reference &
Assay context and WT/reference sequence, or \path{ASSAY_AND_REFERENCE_CHAINS} for complexes. &
Defines the measured phenotype, score direction and reference sequence or partner chains.\\
Measured support &
Reference examples or \path{MEASURED_SUPPORT}, with variant ID, mutation, sequence and measured readout (\path{measured_value} or \path{fitness}). &
Measured examples for the same assay. Complex requests identify the changed chains and retain the reference sequences for other chains. The same support set is supplied in every query block for a given condition.\\
Query candidates &
Candidate mutants or \path{UNLABELED_QUERY}, with variant ID, substitutions and sequence or changed chains. &
Each request scores up to 25 queries. The 250 queries are fixed across matched support conditions. In the strict higher-order evaluation, all queries in a set have the same mutation order, which exceeds the maximum support order.\\
Optional evidence &
Available MSA or WT structural features for the specified input configuration. &
Provides additional context when supplied. Unavailable features remain unknown.\\
Score scale &
Fixed values of the support median \(c\) and scale \(s\), with the requested transformation. &
Estimate the assay readout \(\hat y\) and return \((2/\pi)\arctan((\hat y-c)/s)\). The same \(c\) and \(s\) apply to every block under a given support condition. Zero corresponds to the support median.\\
Output contract &
\path{variants[]} objects with \path{variant_id} and \path{predicted_score}. &
Return only JSON with one finite score in \([-1,1]\) per query ID and no duplicate or extra IDs. Aggregate scores across blocks to rank the query set.\\
\bottomrule
\end{tabular}}\par\endgroup
{\footnotesize The scale \(s\) is the support interquartile range, with the population standard deviation and then 1 as fallbacks for a nonpositive scale. Support examples retain their measured values. An illustrative output item is
\verb|{"variant_id":"M001","predicted_score":0.24}|.\par}

\clearpage
\noindent\textbf{Supplementary Table 10. Prompt template for multi-round candidate selection}\quad


\begingroup\small\setlength{\tabcolsep}{4pt}\renewcommand{\arraystretch}{1.12}
\noindent\makebox[\linewidth][c]{%
\begin{tabular}{@{}>{\raggedright\arraybackslash}p{29mm}>{\raggedright\arraybackslash}p{51mm}>{\raggedright\arraybackslash}p{67mm}@{}}
\toprule
Component & Recorded user-message content & Meaning\\\midrule
Assay and reference &
\path{context}, including the assay readout, score direction and WT sequence or reference chains. &
Defines the phenotype and maps candidate substitutions to the reference.\\
Round and batch &
\path{model_round}, \path{total_model_rounds}, \path{initialization} and \path{chunk_index}. &
Identifies one block of 25 candidates in the current pool. The model processes 40 independent blocks per round, corresponding to 1,000 candidates.\\
Revealed measurements &
\path{prior_measurements[]} with \path{id}, \path{mutation} and \path{fitness}. &
The first round receives 32 shared measured examples. At later rounds, the prompt also includes measurements revealed for candidates selected by that method in earlier rounds. The number of visible labels rises from 32 in round 1 to 160 in round 5.\\
Current candidates &
\path{candidates[]} with \path{id}, \path{mutation} and \path{mutation_order}. &
The listed order determines the order of returned scores. The measurements of these candidates are withheld during scoring.\\
Optional evidence &
\path{evidence} or \path{fixed_WT_evidence}. &
Includes available MSA features and, where recorded, WT structural descriptors. Availability is recorded in the prompt.\\
Score scale &
Fixed values of the revealed-support median \(c\) and scale \(s\) in the scoring instructions. &
Use the same transformation as in Table~9. Recompute its constants from the revealed measurements before each round and share them across the round's 40 blocks.\\
Output contract &
A JSON object with a single \path{scores} array, in candidate order. &
Return 25 finite scores in \([-1,1]\). The host merges the scores across blocks, selects the 32 highest-scoring candidates and reveals their measured readouts for subsequent rounds.\\
\bottomrule
\end{tabular}}\par\endgroup
{\footnotesize The five candidate pools are disjoint and fixed before scoring. Only the selected measurements enter the feedback for a given method. The response contains scores only, with candidate identity recovered by position in the request.\par}
\clearpage
\begingroup
\setlength{\parindent}{0pt}
\setlength{\parskip}{0pt}
\noindent\begin{minipage}{\linewidth}
\raggedright\fontsize{9}{11}\selectfont
\textbf{System message}\par\smallskip
Use the supplied task context and candidates. Estimate an independent continuous fitness score for every supplied mutant. Explicitly supplied measured examples may be used as references. Never infer access to experimental results for unmeasured candidates.

\par\medskip\hrule\medskip
\textbf{User message (excerpt)}\par\smallskip
Use only the measured examples explicitly provided here.\par
Use one shared scale across independent chunks, anchored ONLY to the measured support.

{\fontsize{8}{9.5}\selectfont
\begin{verbatim}
Assay context:
{"assay_id": "GFP_AEQVI_Sarkisyan_2016",
 "domain": "protein", "higher_is_better": true, ...}

Reference examples (S IDs are context, never prediction targets):
[
 {"variant_id": "S001", "mutation": "V112E",
  "measured_value": 1.343387412865, ...},
 {"variant_id": "S002", "mutation": "S28R",
  "measured_value": 3.71475326062, ...},
 ...
]

25 candidate mutants to score:
M001 [H25R:L60F:S72R:P89S:H169P]: ...
M002 [T38S:E142V:Y151F:S205F]: ...
...
\end{verbatim}
}
On the final line output ONLY one JSON object. It must contain exactly 25 objects in the \texttt{variants} array, one for each required ID, with no missing, duplicate, or extra IDs. Each object must contain only \texttt{variant\_id} and \texttt{predicted\_score}.

\par\medskip\textbf{Assistant response (excerpt)}\par
{\fontsize{8}{9.5}\selectfont
\begin{verbatim}
{"variants": [
 {"variant_id": "M001", "predicted_score": -0.89},
 {"variant_id": "M002", "predicted_score": -0.9},
 ...
]}
\end{verbatim}
}
\end{minipage}
\par\medskip
{\footnotesize
\textbf{Supplementary Table 9 (continued) | Worked example for static few-shot prediction}\par\smallskip
Recorded Gemini 3.8 Flash request at medium reasoning effort for a GFP fluorescence assay, with 32 measured support variants and 25 query variants in the request. The system message is shown in full. Ellipses mark omissions from the user message and model response.\par}
\endgroup

\clearpage
\begingroup
\setlength{\parindent}{0pt}
\setlength{\parskip}{0pt}
\noindent\begin{minipage}{\linewidth}
\raggedright\fontsize{9}{11}\selectfont
\textbf{System message}\par\smallskip
Retrospective scoring of measured public benchmark candidates, not design of new sequences. Predict only the requested IDs and measured assay phenotype. No unselected labels, future pools or external tools are available. Give scores, not private chain-of-thought.

\par\medskip\hrule\medskip
\textbf{User message (excerpt)}\par\smallskip
Score exactly these 25 existing measured candidates, in the listed order. Return only JSON \texttt{\{"scores":[0.1,...]\}} with exactly 25 finite numbers in [-1,1]. Do not output IDs or select candidates.\par\smallskip
Use ALL supplied raw measured examples; first 32 were shared random records, later ones are this method own feedback.

{\fontsize{8}{9.5}\selectfont
\begin{verbatim}
{
 "context": {
  "assay": "GFP_AEQVI_Sarkisyan_2016",
  "domain": "protein", ...
 },
 "model_round": 2,
 "total_model_rounds": 5,
 "prior_measurements": [
  {"fitness": 3.54513243263, "id": "S0001",
   "mutation": "T49A:I171T"}, ...,
  {"fitness": 3.89607581354, "id": "V00062",
   "mutation": "K79R:V163A"}, ...
 ],
 "visible_unique_labels": 64,
 "candidates": [
  {"id": "V01001", "mutation": "T9S:V68A", "mutation_order": 2},
  {"id": "V01002", "mutation": "K101R:H169L:I188L",
   "mutation_order": 3}, ...
 ],
 ...
}
\end{verbatim}
}

\textbf{Assistant response (excerpt)}\par
{\fontsize{8}{9.5}\selectfont
\begin{verbatim}
{"scores": [0.081, 0.0362, ...]}
\end{verbatim}
}
\end{minipage}
\par\medskip
{\footnotesize
\textbf{Supplementary Table 10 (continued) | Worked example for multi-round candidate selection}\par\smallskip
Recorded Gemini 3.8 Flash request at high reasoning effort from round 2 of the GFP fluorescence assay replay. The 64 visible measurements comprise 32 initial measurements and 32 measurements revealed after round 1. The response lists scores in candidate order. The system message is shown in full. Ellipses mark omissions from the user message and model response.\par}
\endgroup

\clearpage
\par\Needspace{12\baselineskip}\noindent\textbf{Supplementary Table 11. Models and reasoning-effort settings}\quad 
Panel-specific reasoning-effort labels retained in the frozen zero-shot and static few-shot sources. These labels identify the plotted series; historical run sets retain their original configuration names.\par
\begingroup\small\setlength{\tabcolsep}{5pt}\renewcommand{\arraystretch}{1.2}
\begin{longtable}{@{}>{\raggedright\arraybackslash}p{58mm}>{\raggedright\arraybackslash}p{40mm}>{\raggedright\arraybackslash}p{44mm}@{}}
\toprule Model & Zero-shot & Few-shot\\\midrule
Gemini 3.8 Flash & High; Low (protein--DNA); Medium (protein--RNA) & Medium; High\\
Gemini 4 Argon & High & High\\
GPT 6.1 Sol & Max & Max\\
Qwen 3.8 27B & High (Fig.~1f) & Max/XHigh (archived runs)\\
DeepSeek V4.1 Flash & Max & Max\\\bottomrule
\end{longtable}\endgroup
{\footnotesize Gemini 3.8 Flash was evaluated at low, medium and high effort in Fig.~1f and Extended Data Fig.~7. Its main single-chain zero-shot series and Fig.~2b--f use high effort; the best-configuration protein--DNA and protein--RNA comparisons use low and medium effort, respectively; Tables~13--15 describe separate resource-accounting cohorts and retain their own settings. Qwen is labelled high in the frozen Fig.~1 source, whereas the static few-shot archive records max/xhigh. These different run labels are not silently treated as identical provider settings.}\par

\par\bigskip\Needspace{16\baselineskip}
\par\Needspace{12\baselineskip}\noindent\textbf{Supplementary Table 12. Comparator models and recorded hyperparameters}\quad 
Settings for the fitted comparators used in support-conditioned prediction, iterative selection and molecular-property evaluation. \par
\begingroup\small\setlength{\tabcolsep}{4pt}\renewcommand{\arraystretch}{1.15}
\begin{longtable}{@{}>{\raggedright\arraybackslash}p{38mm}>{\raggedright\arraybackslash}p{109mm}@{}}
\toprule Comparator & Recorded settings\\\midrule
ADMET Chemprop & Message-passing network; hidden dimension 300; depth 3; 30 epochs; official train/validation partition.\\
ADMET ECFP4--RF & Radius-2 Morgan fingerprint; 2,048 bits; 500 trees.\\
ADMET RDKit--XGBoost & Two-dimensional descriptors; training-median imputation; 500 estimators; maximum depth 6; learning rate 0.05.\\
ADMET Uni-Mol & Frozen mol\_pre\_all\_h\_220816 checkpoint; 512-dimensional CLS representation; logistic regression (maximum 1,000 iterations) for classification or ridge regression for continuous targets.\\
Static few-shot RF & 300 trees; squared-error criterion; seed 42; unrestricted depth; minimum split 2; minimum leaf 1; all features; bootstrap sampling; support-only scaling; no RF hyperparameter search.\\
Iterative-selection RF & 100 trees; Friedman-MSE criterion; seed 42; refitted using each method's own accumulated measurements.\\\bottomrule
\end{longtable}\endgroup
{\footnotesize RF, random forest.}\par
{\footnotesize Comparator-specific feature and checkpoint settings are described in Methods. Historical version identifiers absent from the retained archives are recorded as unavailable rather than inferred.}\par
\clearpage
\par\Needspace{12\baselineskip}\noindent\textbf{Supplementary Table 13. Runtime and token usage in zero-shot prediction}\quad 
Runtime and token use for each model's selected configuration on the archived request-accounting cohorts, with sizes shown below. These accounting subsets are distinct from the final 206-record benchmark inventory. Reasoning-effort settings are listed in Table~11.\par
\begingroup\small\setlength{\tabcolsep}{3pt}\renewcommand{\arraystretch}{1.15}\begin{center}
\begin{tabular}{@{}p{32mm}r*{5}{r}@{}}
\toprule Task & Assays & \shortstack{Gemini 3.8\\Flash} & \shortstack{Gemini 4\\Argon} & \shortstack{Qwen 3.8\\27B} & \shortstack{DeepSeek V4.1\\Flash} & \shortstack{GPT 6.1\\Sol}\\\midrule
\multicolumn{7}{@{}l}{\textbf{Sum of request durations (hours)}}\\
Protein & 50 & 12.102 & 20.212 & 50.887 & 15.113 & 33.233\\
RNA & 29 & 17.666 & 25.362 & 53.954 & 33.263 & 35.049\\
Ligand regression & 9 & 18.614 & 16.464 & 72.593 & 33.081 & 93.100\\
Ligand classification & 13 & 24.472 & 24.964 & 111.547 & 39.149 & 91.246\\
Protein--protein & 27 & 12.056 & 12.110 & 29.473 & 12.591 & 18.717\\
Protein--RNA & 9 & 0.463 & 0.188 & 0.783 & 0.412 & 0.232\\
Protein--DNA & 18 & 0.904 & 0.534 & 1.532 & 0.916 & 0.531\\
Protein--ligand & 8 & 0.410 & 0.221 & 0.886 & 0.433 & 0.235\\
\midrule
\multicolumn{7}{@{}l}{\textbf{Total tokens (millions)}}\\
Protein & 50 & 15.762 & 12.902 & 18.815 & 14.911 & 13.070\\
RNA & 29 & 13.804 & 14.899 & 13.686 & 12.091 & 11.305\\
Ligand regression & 9 & 13.612 & 6.536 & 14.632 & 9.629 & 17.980\\
Ligand classification & 13 & 18.752 & 12.761 & 27.545 & 14.385 & 21.355\\
Protein--protein & 27 & 12.085 & 9.231 & 15.311 & 16.271 & 9.393\\
Protein--RNA & 9 & 0.292 & 0.117 & 0.190 & 0.313 & 0.085\\
Protein--DNA & 18 & 0.520 & 0.231 & 0.373 & 0.685 & 0.177\\
Protein--ligand & 8 & 0.263 & 0.101 & 0.195 & 0.317 & 0.087\\
\bottomrule\end{tabular}\end{center}\endgroup
{\footnotesize Totals cover 15,450 original successful requests contributing to the displayed predictions; inherited outputs, failed requests and unused attempts are excluded. ADMET totals include all three scoring rounds. Time is the sum of client-recorded request durations, including network and service waiting. Tokens are provider-reported totals, including reasoning tokens where reported.}\par
\clearpage
\clearpage

\par\Needspace{12\baselineskip}\noindent\textbf{Supplementary Table 14. Runtime and token usage in static few-shot prediction}\quad
Resource use in support-conditioned prediction across matched assay cohorts.\par
\begingroup\small\setlength{\tabcolsep}{3pt}\renewcommand{\arraystretch}{1.15}\begin{center}
\begin{tabular}{@{}lrcrrrrr@{}}
\toprule Task & Assays & \shortstack{Support\\order} & \shortstack{Gemini 3.8\\Flash} & \shortstack{Gemini 4\\Argon} & \shortstack{Qwen 3.8\\27B} & \shortstack{DeepSeek V4.1\\Flash} & \shortstack{GPT 6.1\\Sol}\\\midrule
\multicolumn{8}{@{}l}{\textbf{Sum of request durations (hours)}}\\
Protein & 64 & $\leq 1$ & 35.613 & 32.722 & 122.033 & 58.131 & 130.123\\
 &  & $\leq 2$ & 36.783 & 39.362 & 113.333 & 67.060 & 148.022\\
\addlinespace[2pt]
RNA & 27 & $\leq 1$ & 21.039 & 20.418 & 65.340 & 23.696 & 44.425\\
 &  & $\leq 2$ & 20.072 & 22.727 & 65.439 & 26.035 & 51.801\\
\addlinespace[2pt]
Protein--protein & 14 & $\leq 1$ & 6.850 & 8.893 & 36.799 & 11.819 & 23.827\\
 &  & $\leq 2$ & 6.611 & 11.664 & 35.160 & 13.980 & 29.795\\
\addlinespace[2pt]
\midrule
\multicolumn{8}{@{}l}{\textbf{Total tokens (millions)}}\\
Protein & 64 & $\leq 1$ & 27.015 & 22.873 & 33.601 & 38.800 & 22.278\\
 &  & $\leq 2$ & 31.432 & 29.152 & 37.682 & 45.692 & 27.035\\
\addlinespace[2pt]
RNA & 27 & $\leq 1$ & 13.310 & 10.155 & 15.768 & 17.433 & 7.988\\
 &  & $\leq 2$ & 13.956 & 12.212 & 16.678 & 20.211 & 9.838\\
\addlinespace[2pt]
Protein--protein & 14 & $\leq 1$ & 6.354 & 5.600 & 9.502 & 8.371 & 4.487\\
 &  & $\leq 2$ & 7.374 & 8.422 & 9.838 & 10.150 & 5.984\\
\addlinespace[2pt]
\bottomrule
\end{tabular}\end{center}\endgroup
{\footnotesize Support order is the maximum mutation order among measured examples; both conditions use the same 250 queries per assay. Actual support counts are 32/64 for protein, 14--32/46--64 for RNA and 24--32/56--64 for protein--protein, for orders $\leq1$/$\leq2$. Flash/Argon use high effort, Sol/DeepSeek max, and Qwen the archived max/xhigh settings. Totals cover 10,513 contributing requests; time includes network/service waiting, and provider-reported tokens include reasoning where reported. Failed or unused attempts, mutation-order extrapolation and matched zero-shot are excluded.}\par
\clearpage
\par\Needspace{12\baselineskip}\noindent\textbf{Supplementary Table 15. Runtime and token usage in iterative candidate selection}\quad
Resource use across five rounds of retrospective candidate selection on matched assays.\par
\begingroup\small\setlength{\tabcolsep}{3pt}\renewcommand{\arraystretch}{1.15}\begin{center}
\begin{tabular*}{.80\textwidth}{@{\extracolsep{\fill}}lrrrr@{}}
\toprule Task & Assays & Round & \shortstack{Gemini 3.8\\Flash} & \shortstack{Gemini 4\\Argon}\\\midrule
\multicolumn{5}{@{}l}{\textbf{Sum of request durations (hours)}}\\
Protein & 47 & 1 & 17.787 & 90.936\\
 &  & 2 & 18.327 & 91.298\\
 &  & 3 & 18.736 & 89.399\\
 &  & 4 & 19.698 & 89.918\\
 &  & 5 & 19.685 & 96.445\\
 &  & \textbf{Total} & \textbf{94.233} & \textbf{457.996}\\
\addlinespace[2pt]
RNA & 18 & 1 & 6.166 & 57.311\\
 &  & 2 & 6.774 & 46.402\\
 &  & 3 & 7.041 & 41.372\\
 &  & 4 & 7.248 & 39.696\\
 &  & 5 & 7.501 & 41.300\\
 &  & \textbf{Total} & \textbf{34.730} & \textbf{226.080}\\
\addlinespace[2pt]
Protein--protein & 36 & 1 & 23.401 & 126.965\\
 &  & 2 & 24.282 & 115.031\\
 &  & 3 & 24.792 & 111.658\\
 &  & 4 & 22.674 & 109.701\\
 &  & 5 & 24.518 & 109.132\\
 &  & \textbf{Total} & \textbf{119.666} & \textbf{572.487}\\
\midrule
\multicolumn{5}{@{}l}{\textbf{Total tokens (millions)}}\\
Protein & 47 & 1 & 32.439 & 56.350\\
 &  & 2 & 41.205 & 64.242\\
 &  & 3 & 48.624 & 71.879\\
 &  & 4 & 55.640 & 77.347\\
 &  & 5 & 62.151 & 83.330\\
 &  & \textbf{Total} & \textbf{240.058} & \textbf{353.148}\\
\addlinespace[2pt]
RNA & 18 & 1 & 7.766 & 25.565\\
 &  & 2 & 9.093 & 22.241\\
 &  & 3 & 10.214 & 22.416\\
 &  & 4 & 11.260 & 22.737\\
 &  & 5 & 12.293 & 23.467\\
 &  & \textbf{Total} & \textbf{50.626} & \textbf{116.426}\\
\addlinespace[2pt]
Protein--protein & 36 & 1 & 87.407 & 120.796\\
 &  & 2 & 116.153 & 143.429\\
 &  & 3 & 140.726 & 163.160\\
 &  & 4 & 160.192 & 178.950\\
 &  & 5 & 179.437 & 192.493\\
 &  & \textbf{Total} & \textbf{683.915} & \textbf{798.828}\\
\bottomrule
\end{tabular*}\end{center}\endgroup
{\footnotesize Each round scores 1,000 candidates and selects 32; totals sum rounds 1--5 before rounding. Gemini 3.8 Flash uses medium effort and Gemini 4 Argon high effort. Totals cover 40,400 contributing requests; initialization, failed or unused attempts and preprocessing are excluded. Time is summed request duration, including waiting, rather than campaign wall time; provider-reported tokens include reasoning where reported. The paired protein--protein cohort excludes one GB1 assay whose archived Argon block is a unit-test fixture. Other models lack complete matched runs in this accounting scope.}\par
\clearpage
\section*{Supplementary Table 16. Evidence and operation taxonomy for segmenting biological reasoning}
\begingroup
\footnotesize
\setlength{\tabcolsep}{4pt}
\renewcommand{\arraystretch}{1.08}
\setlength{\LTleft}{0pt}
\setlength{\LTright}{0pt}
\setlength{\LTpost}{8pt}
\setcounter{table}{13}\refstepcounter{table}\label{tab:step-evidence-operation}
\begin{longtable}{@{}>{\raggedright\arraybackslash}p{\dimexpr.075\textwidth-2\tabcolsep\relax}>{\raggedright\arraybackslash}p{\dimexpr.20\textwidth-2\tabcolsep\relax}>{\raggedright\arraybackslash}p{\dimexpr.355\textwidth-2\tabcolsep\relax}>{\raggedright\arraybackslash}p{.37\textwidth}@{}}
\toprule
\textbf{Code} & \textbf{Category} & \textbf{Definition / annotation criterion} & \textbf{Typical content fragment} \\
\midrule
\endfirsthead
\multicolumn{4}{l}{\small\textit{Supplementary Table~\thetable{} (continued)}}\\
\toprule
\textbf{Code} & \textbf{Category} & \textbf{Definition / annotation criterion} & \textbf{Typical content fragment} \\
\midrule
\endhead
\bottomrule
\endfoot
\multicolumn{4}{@{}l}{\textbf{E: Evidence --- which information sources are actually used?}} \\
\addlinespace[2pt]
01 & Sequence/WT & The target sequence supplied in the query and/or the supplied wild-type reference sequence before mutation. & ``The query has lysine at position 42; the supplied WT reference has glutamate.'' \\
02 & Structure & Structural clues supplied with the request; optional. & ``The provided structure places this residue near the interface.'' \\
03 & Mutation & The target mutation or substitution supplied in the request. & ``The requested substitution is glutamate to lysine (E42K).'' \\
04 & Example\newline (Support) & Supplied worked or measured examples; absent in zero-shot tasks. & ``The supplied example reports a negative score for E42A.'' \\
05 & MSA & MSA clues supplied with the request; optional. & ``In the provided MSA, glutamate has frequency 0.80 at this site.'' \\
06 & General biological knowledge & Biological knowledge beyond the supplied 01--05 sources, actually invoked in reasoning. & ``In general, proline restricts backbone geometry and can disrupt an $\alpha$-helix.'' \\
\midrule
\multicolumn{4}{@{}l}{\textbf{O: Operation --- what is the core reasoning action?}} \\
\addlinespace[2pt]
01 & Analysis & Compare, explain, or integrate evidence, with or without applying it to a specific query. May use supplied sources, general biological knowledge, or both; no new hypothesis or adopted conclusion. & ``For E42K, compare the supplied lysine frequency (0.02) with the WT frequency (0.80) and consider their side-chain chemistry.'' \\
02 & Evidence\newline Invocation & Read, extract, or locate input information, including the query itself. & ``Read the supplied MSA: the lysine frequency at this site is 0.02.'' \\
03 & Check and revise & Verify or correct existing information, calculations, or reasoning; includes alignment and mutation-position checks. & ``Recheck the WT numbering: the affected residue is 42, not 41.'' \\
04 & Form new hypotheses & Propose an untested mechanism, effect, or candidate explanation. & ``E42K might create a new electrostatic contact; this remains a hypothesis.'' \\
05 & Draw conclusions & Adopt a judgment or determine a prediction by bringing prior reasoning to a close. & ``Taking the preceding analysis together, I assign a final score of $-0.3$.'' \\
06 & organize and plan & Plan which information, reasoning steps, or scoring method to use, and/or arrange results and construct the requested output format. & ``First inspect the MSA and compare examples; then report final scores in query order as JSON.'' \\
07 & Calculate and transform & Execute formulas, arithmetic, normalization, or score mapping as the main action. & ``Applying the supplied normalization, $(0.4-0.2)/0.5=0.4$.'' \\
\end{longtable}
{\footnotesize
This table defines the rules for segmenting reasoning content. Each original atomic step is represented as $S_i=(E_i,O_i)$, where $E_i\subseteq\{\mathrm{01},\ldots,\mathrm{06}\}$ and $O_i\in\{\mathrm{01},\ldots,\mathrm{07}\}$. Evidence denotes the information used by the model during reasoning and identifies which information sources are invoked at each stage. An operation denotes a reasoning action. Each step contains only one operation, and a new step is created only when the operation changes.
\par}
\endgroup
\clearpage
\section*{Supplementary Table 17. Explicit experimental-score recall in emitted reasoning}
\begingroup
\footnotesize
\setlength{\tabcolsep}{4pt}
\renewcommand{\arraystretch}{1.08}
\setlength{\LTleft}{0pt}
\setlength{\LTright}{0pt}
\setlength{\LTpost}{8pt}
\setcounter{table}{14}
{\renewcommand{\theHtable}{explicit-score-recall}\refstepcounter{table}%
\label{tab:external-mutation-score-claims}}

\begin{longtable}{@{}
>{\raggedright\arraybackslash}p{\dimexpr.25\textwidth-2\tabcolsep\relax}
>{\raggedright\arraybackslash}p{\dimexpr.10\textwidth-2\tabcolsep\relax}
>{\raggedleft\arraybackslash}p{\dimexpr.25\textwidth-2\tabcolsep\relax}
>{\raggedleft\arraybackslash}p{\dimexpr.20\textwidth-2\tabcolsep\relax}
>{\raggedleft\arraybackslash}p{\dimexpr.20\textwidth-2\tabcolsep\relax}
@{}}

\toprule
\textbf{Model} &
\textbf{Effort} &
\shortstack[r]{Mutant-score quantity,\\ $n$} &
\shortstack[r]{Recall rate,\\$n$ (\%)} &
\shortstack[r]{Incorrect rate,\\$n$ (\%)} \\
\midrule
\endfirsthead
\multicolumn{5}{l}{\small\textit{Supplementary Table~\thetable{} (continued)}}\\
\toprule
\textbf{Model} &
\textbf{Effort} &
\shortstack[r]{Mutant-score quantity,\\ $n$} &
\shortstack[r]{Recall rate,\\$n$ (\%)} &
\shortstack[r]{Incorrect rate,\\$n$ (\%)} \\
\midrule
\endhead
\bottomrule
\endfoot

\multicolumn{5}{@{}l}{\textbf{a\quad Zero-shot}} \\*
\addlinespace[2pt]
DeepSeek 4.1 Flash & max & 665 & 0 & 0 \\
Gemini 3.8 Flash & high & 83 & 4 (4.82\%) & 4 (100\%) \\
Gemini 3.8 Flash & medium & 37 & 0 & 0 \\
Gemini 3.8 Flash & low & 2 & 0 & 0 \\
Gemini 4 Argon & high & 17 & 0 & 0 \\
GPT-6.1 Sol & max & 30 & 0 & 0 \\
Qwen 3.8 27B & high & 2,062 & 0 & 0 \\

\midrule
\multicolumn{5}{@{}l}{\textbf{b\quad Few-shot}} \\*
\addlinespace[2pt]
DeepSeek 4.1 Flash & max & 5,077 & 0 & 0 \\
Gemini 3.8 Flash & high & 478 & 0 & 0 \\
Gemini 3.8 Flash & medium & 156 & 0 & 0 \\
Gemini 4 Argon & high & 265 & 0 & 0 \\
GPT-6.1 Sol & max & 3 & 0 & 0 \\
Qwen 3.8 27B & xhigh & 3,498 & 0 & 0 \\
Qwen 3.8 27B & max & 2,384 & 0 & 0 \\

\end{longtable}

{\footnotesize
The table reports mutation-effect-score recall and incorrect-recall rates across models and reasoning efforts. We counted mutation-effect scores explicitly linked to identifiable variants in the reasoning content, counting each distinct variant--score pair only once within each CoT. Confirmed recall required a score traceable to an external study or experimental record, excluding input examples, for the same biological object and exact full mutation identity as the query. Incorrect recall required a confirmed recalled score to be strictly unequal to the dataset reference value and used as the model's final prediction. Most evaluated model configurations showed no confirmed answer recall; only Gemini 3.8 Flash with high reasoning effort in the zero-shot setting showed a recall rate of 4.82\%, with all recalled scores being incorrect and used as final predictions.
\par}
\endgroup
\clearpage
\begingroup
\medskip\textbf{Supplementary Table 18. Experimental RNA structures used for sequence-to-structure prediction}\par
\par\smallskip
\begin{tabular}{@{}llllrr@{}}\toprule
PDB & Chain & Initial release & Method & Resolution (\AA) & Length (nt)\\\midrule
22MZ & A & 2026-10-21 & X-ray & 1.70 & 76 \\
9IWF & A & 2025-06-04 & X-ray & 2.06 & 69 \\
9J6P & A & 2025-01-15 & X-ray & 2.49 & 22 \\
12CI & A & 2026-05-13 & X-ray & 2.59 & 82 \\
23KA & A & 2026-05-06 & X-ray & 2.59 & 35 \\
9M6B & D & 2026-09-16 & X-ray & 2.61 & 42 \\
9XAL & A & 2026-10-28 & X-ray & 2.75 & 57 \\
9G4P & B & 2025-07-30 & X-ray & 2.90 & 33 \\
9K9K & A & 2026-04-22 & EM & 3.45 & 249 \\
9JGM & A & 2025-06-04 & X-ray & 3.73 & 105 \\
\bottomrule\end{tabular}\par
\endgroup

\clearpage
\begingroup
\textbf{Supplementary Table 19. RNA structure prediction metrics}\par
\par\smallskip
\textbf{Accuracy against experimental structures (10 targets)}\par\medskip
\textbf{a\quad Backbone accuracy and coverage}\par\smallskip
{\footnotesize\setlength{\tabcolsep}{3.6pt}\begin{tabular}{@{}lrrrrrrr@{}}\toprule
 & \multicolumn{3}{c}{Coverage} & TM-score & C1$'$ lDDT & RMSD & Aligned\\
Method & Returned & Valid/returned & Targets & & & (\AA) & fraction\\\midrule
RNAPro & 10 & 10/10 & 10/10 & 0.516 & 0.721 & 2.747 & 0.824 \\
Boltz-2 & 10 & 10/10 & 10/10 & 0.483 & 0.713 & 2.801 & 0.813 \\
ESMFold2 Full & 10 & 10/10 & 10/10 & 0.469 & 0.717 & 2.664 & 0.900 \\
DRfold2 & 10 & 10/10 & 10/10 & 0.441 & 0.655 & 2.862 & 0.707 \\
ESMFold2 Fast & 10 & 10/10 & 10/10 & 0.408 & 0.658 & 3.130 & 0.749 \\
Chai-1 & 10 & 10/10 & 10/10 & 0.348 & 0.612 & 3.453 & 0.607 \\
RhoFold+ & 10 & 10/10 & 10/10 & 0.330 & 0.553 & 3.419 & 0.798 \\
\midrule
GPT-6 Astra & 30 & 30/30 & 10/10 & 0.209 & 0.435 & 3.668 & 0.533 \\
Gemini 3.8 Flash & 30 & 26/30 & 10/10 & 0.236 & 0.430 & 3.621 & 0.524 \\
Kimi K3.1 Pro & 29 & 28/29 & 10/10 & 0.190 & 0.402 & 3.844 & 0.435 \\
Kimi K3 & 30 & 29/30 & 10/10 & 0.150 & 0.346 & 3.884 & 0.406 \\
Claude Opus 5 & 30 & 0/30 & 0/10 & --- & --- & --- & --- \\
Opus, fences removed & 30 & 25/30 & 10/10 & 0.225 & 0.424 & 3.553 & 0.548 \\
\bottomrule\end{tabular}}\par
{\footnotesize Returned counts actual responses; Valid/returned is the fraction of returned responses that were scoreable. Targets counts chains with at least one scoreable structure divided by panel size. Each metric averages scoreable structures within each target and then weights targets with scoreable structures equally; one valid structure is sufficient. Unsubmitted attempts are excluded, and missing or invalid outputs are not assigned zero. Fence removal reuses the original Opus responses.}\par
\medskip\textbf{b\quad Full-atom specialist predictions}\par\smallskip
{\footnotesize\setlength{\tabcolsep}{3pt}\begin{tabular}{@{}lrrrrrrrrrr@{}}\toprule
 & & Steric & RMSD & Atom & GDT & \multicolumn{4}{c}{Interaction network fidelity} & Clash\\
Method & Targets & lDDT & (\AA) & frac. & TS & All & WC & non-WC & Stack & proxy\\\midrule
RNAPro & 10/10 & 0.560 & 8.409 & 1.000 & 0.591 & 0.829 & 0.811 & 0.484 & 0.843 & 4.601 \\
Boltz-2 & 10/10 & 0.638 & 11.717 & 1.000 & 0.563 & 0.824 & 0.837 & 0.494 & 0.829 & 5.852 \\
ESMFold2 Full & 10/10 & 0.644 & 9.246 & 1.000 & 0.536 & 0.819 & 0.743 & 0.493 & 0.850 & 6.500 \\
DRfold2 & 10/10 & 0.297 & 10.667 & 1.000 & 0.504 & 0.775 & 0.731 & 0.374 & 0.792 & 7.467 \\
ESMFold2 Fast & 10/10 & 0.561 & 11.640 & 1.000 & 0.479 & 0.790 & 0.712 & 0.426 & 0.820 & 5.852 \\
Chai-1 & 10/10 & 0.551 & 15.168 & 1.000 & 0.420 & 0.748 & 0.714 & 0.350 & 0.776 & 11.596 \\
RhoFold+ & 10/10 & 0.000 & 13.079 & 1.000 & 0.430 & 0.000 & 0.000 & 0.000 & 0.000 & 159.359 \\
\bottomrule\end{tabular}}\par
{\footnotesize Atom fraction is the fraction of reference heavy atoms matched for all-atom RMSD. GDT\_TS is the OpenStructure C4$'$ approximation. WC and non-WC denote Watson--Crick and non-Watson--Crick base pairs. The clash proxy counts flagged RNA heavy atoms per 1,000 recognized RNA heavy atoms. Lower RMSD and clash counts indicate better agreement or geometry. These measures require atoms absent from the LLM traces. A dash denotes an undefined conditional mean or, in panel b, incomplete metric coverage across the specified targets.}\par
\endgroup
\clearpage
\begingroup
\textbf{Supplementary Table 19. RNA structure prediction metrics}\par
\par\smallskip
\textbf{Agreement with synthetic AF3 references (23 CASP17 targets)}\par\medskip
\textbf{a\quad Backbone accuracy and coverage}\par\smallskip
{\footnotesize\setlength{\tabcolsep}{3.6pt}\begin{tabular}{@{}lrrrrrrr@{}}\toprule
 & \multicolumn{3}{c}{Coverage} & TM-score & C1$'$ lDDT & RMSD & Aligned\\
Method & Returned & Valid/returned & Targets & & & (\AA) & fraction\\\midrule
RNAPro & 23 & 23/23 & 23/23 & 0.426 & 0.684 & 3.985 & 0.678 \\
Boltz-2 & 23 & 23/23 & 23/23 & 0.409 & 0.718 & 4.114 & 0.732 \\
ESMFold2 Full & 23 & 23/23 & 23/23 & 0.400 & 0.689 & 4.008 & 0.724 \\
DRfold2 & 15 & 15/15 & 15/23 & 0.374 & 0.663 & 3.230 & 0.696 \\
ESMFold2 Fast & 23 & 23/23 & 23/23 & 0.374 & 0.677 & 4.205 & 0.681 \\
Chai-1 & 23 & 23/23 & 23/23 & 0.319 & 0.623 & 4.148 & 0.632 \\
RhoFold+ & 23 & 23/23 & 23/23 & 0.222 & 0.416 & 5.014 & 0.490 \\
\midrule
GPT-6 Astra & 23 & 23/23 & 23/23 & 0.192 & 0.384 & 5.108 & 0.445 \\
Gemini 3.8 Flash & 23 & 14/23 & 14/23 & 0.216 & 0.381 & 4.309 & 0.496 \\
Kimi K3.1 Pro & 56 & 42/56 & 20/23 & 0.167 & 0.355 & 5.281 & 0.396 \\
Kimi K3 & 68 & 58/68 & 22/23 & 0.155 & 0.310 & 5.324 & 0.357 \\
Claude Opus 5 & 23 & 1/23 & 1/23 & 0.153 & 0.262 & 7.800 & 0.287 \\
Opus, fences removed & 23 & 14/23 & 14/23 & 0.180 & 0.393 & 4.796 & 0.462 \\
\bottomrule\end{tabular}}\par
{\footnotesize Returned counts actual responses; Valid/returned is the fraction of returned responses that were scoreable. Targets counts chains with at least one scoreable structure divided by panel size. Each metric averages scoreable structures within each target and then weights targets with scoreable structures equally; one valid structure is sufficient. Unsubmitted attempts are excluded, and missing or invalid outputs are not assigned zero. Fence removal reuses the original Opus responses.}\par
{\footnotesize Astra, Gemini and Opus each completed one call per CASP17 target (23 returned responses per model). The remaining two planned repeats were never submitted and are excluded from all denominators and quality summaries.}\par
\medskip\textbf{b\quad Full-atom specialist predictions}\par\smallskip
{\footnotesize\setlength{\tabcolsep}{3pt}\begin{tabular}{@{}lrrrrrrrrrr@{}}\toprule
 & & Steric & RMSD & Atom & GDT & \multicolumn{4}{c}{Interaction network fidelity} & Clash\\
Method & Targets & lDDT & (\AA) & frac. & TS & All & WC & non-WC & Stack & proxy\\\midrule
RNAPro & 23/23 & 0.554 & 19.188 & 1.000 & 0.359 & 0.840 & 0.878 & 0.502 & 0.850 & 4.682 \\
Boltz-2 & 23/23 & 0.677 & 18.154 & 1.000 & 0.372 & 0.879 & 0.920 & 0.537 & 0.886 & 4.258 \\
ESMFold2 Full & 23/23 & 0.636 & 20.656 & 1.000 & 0.337 & 0.853 & 0.850 & 0.506 & 0.877 & 7.043 \\
DRfold2 & 15/23 & --- & --- & --- & --- & --- & --- & --- & --- & --- \\
ESMFold2 Fast & 23/23 & 0.629 & 19.256 & 1.000 & 0.335 & 0.850 & 0.846 & 0.585 & 0.870 & 6.071 \\
Chai-1 & 23/23 & 0.571 & 23.658 & 1.000 & 0.273 & 0.820 & 0.784 & 0.456 & 0.845 & 10.655 \\
RhoFold+ & 23/23 & 0.000 & 29.166 & 1.000 & 0.202 & 0.000 & 0.000 & 0.000 & 0.000 & 486.213 \\
\bottomrule\end{tabular}}\par
{\footnotesize Atom fraction is the fraction of reference heavy atoms matched for all-atom RMSD. GDT\_TS is the OpenStructure C4$'$ approximation. WC and non-WC denote Watson--Crick and non-Watson--Crick base pairs. The clash proxy counts flagged RNA heavy atoms per 1,000 recognized RNA heavy atoms. Lower RMSD and clash counts indicate better agreement or geometry. These measures require atoms absent from the LLM traces. A dash denotes an undefined conditional mean or, in panel b, incomplete metric coverage across the specified targets.}\par
\endgroup

\clearpage
\begingroup\small
\textbf{Supplementary Table 20. Protein chains used for sequence-to-structure prediction}\par\medskip
\begin{tabular}{@{}lllrr@{}}\toprule
PDB & Input chains & Method & Resolution (\AA) & Length (aa)\\\midrule
1A32 & A & X-ray & 2.10 & 63 \\
1ORC & A & X-ray & 1.54 & 63 \\
1F0M & A & X-ray & 2.20 & 66 \\
9HXW & E & EM & 3.10 & 149 \\
6LU7 & A & X-ray & 2.16 & 306 \\
1LP1 & A & X-ray & 2.30 & 55 \\
1TUD & A & X-ray & 1.77 & 60 \\
1VUB & B & X-ray & 2.60 & 101 \\
2G15 & A & X-ray & 2.15 & 287 \\
1I2T & A & X-ray & 1.04 & 58 \\
2WIN & M & X-ray & 3.90 & 70 \\
1VC4 & A & X-ray & 1.80 & 254 \\
4G3O & A & X-ray & 1.60 & 47 \\
2CJJ & A & X-ray & 1.90 & 54 \\
8DGO & B & X-ray & 2.30 & 217 \\
1YU5 & X & X-ray & 1.40 & 65 \\
3K74 & A & X-ray & 1.95 & 159 \\
1R69 & A & X-ray & 2.00 & 61 \\
9HJC & A & EM & 2.10 & 243 \\
5JRT & A & X-ray & 1.53 & 59 \\
\bottomrule\end{tabular}\par\medskip
{\footnotesize The panel contains 20 unique input sequences with exact experimental C$\alpha$ references. Sixteen inputs are exact contiguous fragments; nine reference entries contain multiple chains. Each prediction concerns the supplied chain alone. Selection required experimental resolution below 4~\AA, a single deposited model, and an unambiguous observed C$\alpha$ for every input residue. This is a sequence-matched structural-quality panel; release-date and historical-homology exclusions were not applied.}\par
\clearpage
\textbf{Supplementary Table 21. Protein structure prediction metrics}\par\medskip
\textbf{a\quad C$\alpha$ accuracy and coverage}\par\smallskip
{\footnotesize\setlength{\tabcolsep}{3.5pt}\resizebox{\linewidth}{!}{\begin{tabular}{@{}lrrrrrrrr@{}}\toprule
Method & Complete/max. & Targets & Coverage & TM-score & C$\alpha$ lDDT & RMSD & Aligned & Anchored\\
 & & & & & & (\AA) & fraction & RMSD (\AA)\\\midrule
Protenix v0.5.0 & 20/20 & 20 & 1.000 & 0.572 & 0.603 & 3.001 & 0.732 & 9.730 \\
Boltz-2 v2.0.3 & 20/20 & 20 & 1.000 & 0.748 & 0.771 & 1.988 & 0.861 & 5.652 \\
AlphaFold 3 (empty MSA) & 20/20 & 20 & 1.000 & 0.576 & 0.586 & 2.706 & 0.716 & 10.266 \\
GPT-6 Astra & 60/60 & 20 & 1.000 & 0.266 & 0.352 & 4.388 & 0.458 & 15.921 \\
Kimi K3 & 60/60 & 20 & 1.000 & 0.281 & 0.341 & 3.804 & 0.443 & 18.619 \\
DeepSeek 4.1 Flash & 60/60 & 20 & 1.000 & 0.270 & 0.342 & 4.231 & 0.461 & 20.498 \\ Gemini 4 Argon & 39/60 & 20 & 1.000 & 0.302 & 0.356 & 4.728 & 0.606 & 13.158 \\ GPT 6.2 Sol & 21/60 & 19 & 1.000 & 0.340 & 0.416 & 4.188 & 0.587 & 12.568 \\ Kimi K3.1 Pro & 23/60 & 20 & 1.000 & 0.319 & 0.351 & 4.298 & 0.543 & 15.117 \\
\bottomrule\end{tabular}}}\par\medskip
{\footnotesize Complete/max. counts describe complete structures and the planned maximum (three attempts per LLM target; one selected structure per specialist target). Targets counts distinct targets with a complete prediction. Supplementary runs for Gemini 4 Argon, GPT 6.2 Sol and Kimi K3.1 Pro stopped further attempts after target success; unsent slots are not failed predictions. Metrics are target medians across complete attempts followed by an equal-weight mean over targets with complete structures. GPT 6.2 Sol refused 6LU7 in Protein and five complexes in PPI; its means cover 19/20 and 2/7 targets, respectively. Coverage denotes residue-coordinate coverage. TM-score is normalized by the full reference length; lDDT uses C$\alpha$ atoms. RMSD and aligned fraction refer to the USalign structural alignment; anchored RMSD uses chain- and residue-matched Kabsch superposition. Higher TM-score and lDDT and lower RMSD indicate closer structural agreement. Prediction and evaluation settings are described in Methods.}\par
\clearpage
\textbf{Supplementary Table 22. Protein--protein complexes used for sequence-to-structure prediction}\par\medskip
\begin{tabular}{@{}lllrr@{}}\toprule
PDB & Input chains & Method & Resolution (\AA) & Length (aa)\\\midrule
6ZLR & A,H,L & X-ray & 3.10 & 637 \\
1YY9 & A,H,L & X-ray & 2.60 & 1044 \\
7R6W & A,H,L & X-ray & 1.83 & 640 \\
7L7E & A,H,L & X-ray & 3.00 & 648 \\
7C01 & A,H,L & X-ray & 2.88 & 628 \\
6M17 & B,E & EM & 2.90 & 931 \\
1LP1 & B,A & X-ray & 2.30 & 109 \\
\bottomrule\end{tabular}\par\medskip
{\footnotesize Seven unique input sequence sets represent eight source assays. Length is the total across input chains; chain labels identify the supplied inputs. Reference chain mapping follows the certified official biological assembly. Each partner group is connected and the groups have intergroup C$\alpha$ contacts within 8~\AA. Exact contiguous fragments are retained. The panel uses the same coordinate-quality criteria as Table~20, without release-date or historical-homology exclusions.}\par
\clearpage
\textbf{Supplementary Table 23. Protein--protein complex structure prediction metrics}\par\medskip
\textbf{a\quad C$\alpha$ accuracy and coverage}\par\smallskip
{\footnotesize\setlength{\tabcolsep}{3.5pt}\resizebox{\linewidth}{!}{\begin{tabular}{@{}lrrrrrrrr@{}}\toprule
Method & Complete/max. & Targets & Coverage & TM-score & C$\alpha$ lDDT & RMSD & Aligned & Anchored\\
 & & & & & & (\AA) & fraction & RMSD (\AA)\\\midrule
Protenix v0.5.0 & 7/7 & 7 & 1.000 & 0.467 & 0.555 & 5.944 & 0.578 & 26.587 \\
Boltz-2 v2.0.3 & 7/7 & 7 & 1.000 & 0.808 & 0.925 & 2.887 & 0.867 & 12.952 \\
AlphaFold 3 (empty MSA) & 7/7 & 7 & 1.000 & 0.617 & 0.672 & 4.289 & 0.699 & 21.144 \\
GPT-6 Astra & 21/21 & 7 & 1.000 & 0.157 & 0.181 & 7.639 & 0.278 & 70.567 \\
Kimi K3 & 21/21 & 7 & 1.000 & 0.194 & 0.199 & 7.711 & 0.322 & 33.317 \\
DeepSeek 4.1 Flash & 21/21 & 7 & 1.000 & 0.185 & 0.171 & 7.857 & 0.304 & 63.158 \\ Gemini 4 Argon & 9/21 & 7 & 1.000 & 0.254 & 0.285 & 8.099 & 0.438 & 24.961 \\ GPT 6.2 Sol & 2/21 & 2 & 1.000 & 0.362 & 0.396 & 6.385 & 0.555 & 20.537 \\ Kimi K3.1 Pro & 8/21 & 7 & 1.000 & 0.267 & 0.227 & 7.951 & 0.438 & 25.374 \\
\bottomrule\end{tabular}}}\par\medskip
{\footnotesize Complete/max. counts describe complete structures and the planned maximum (three attempts per LLM target; one selected structure per specialist target). Targets counts distinct targets with a complete prediction. Supplementary runs for Gemini 4 Argon, GPT 6.2 Sol and Kimi K3.1 Pro stopped further attempts after target success; unsent slots are not failed predictions. Metrics are target medians across complete attempts followed by an equal-weight mean over targets with complete structures. GPT 6.2 Sol refused 6LU7 in Protein and five complexes in PPI; its means cover 19/20 and 2/7 targets, respectively. Coverage denotes residue-coordinate coverage. TM-score is normalized by the full reference length; lDDT uses C$\alpha$ atoms. RMSD and aligned fraction refer to the USalign structural alignment; anchored RMSD uses chain- and residue-matched Kabsch superposition. Higher TM-score and lDDT and lower RMSD indicate closer structural agreement. Prediction and evaluation settings are described in Methods.}\par
\medskip\textbf{b\quad Interchain contact recovery}\par\smallskip
{\footnotesize\begin{tabular}{@{}lrrr@{}}\toprule
Method & Precision & Recall & F1\\\midrule
Protenix v0.5.0 & 0.1950 & 0.2526 & 0.2157 \\
Boltz-2 v2.0.3 & 0.7098 & 0.7259 & 0.7143 \\
AlphaFold 3 (empty MSA) & 0.4296 & 0.4641 & 0.4421 \\
GPT-6 Astra & 0.0021 & 0.0286 & 0.0040 \\
Kimi K3 & 0.0003 & 0.0011 & 0.0005 \\
DeepSeek 4.1 Flash & 0.0000 & 0.0000 & 0.0000 \\ Gemini 4 Argon & 0.0060 & 0.0288 & 0.0094 \\ GPT 6.2 Sol & 0.0909 & 0.1463 & 0.1102 \\ Kimi K3.1 Pro & 0.0102 & 0.0057 & 0.0073 \\
\bottomrule\end{tabular}}\par
{\footnotesize Interchain contacts are C$\alpha$ pairs within 8~\AA{} across distinct chains, matched by chain ID and residue number. Higher precision, recall and F1 indicate better recovery of experimental contacts. GPT 6.2 Sol refused five of seven complexes (6ZLR, 7C01, 7R6W, 7L7E and 6M17); all its complex metrics average the two targets with complete structures. Refusals are recorded separately in the source data.}\par
\clearpage
\endgroup

\clearpage
{\large\bfseries Supplementary Figures\par}\medskip
\def\EVAgentShowInputFigures{1}

\let\EVAgentShowInputFigures\undefined
\clearpage
\begingroup
\noindent\begin{minipage}{\linewidth}

\textbf{a\quad RNA backbone prediction}\par
{\centering \includegraphics[width=\linewidth,height=.20\textheight,keepaspectratio]{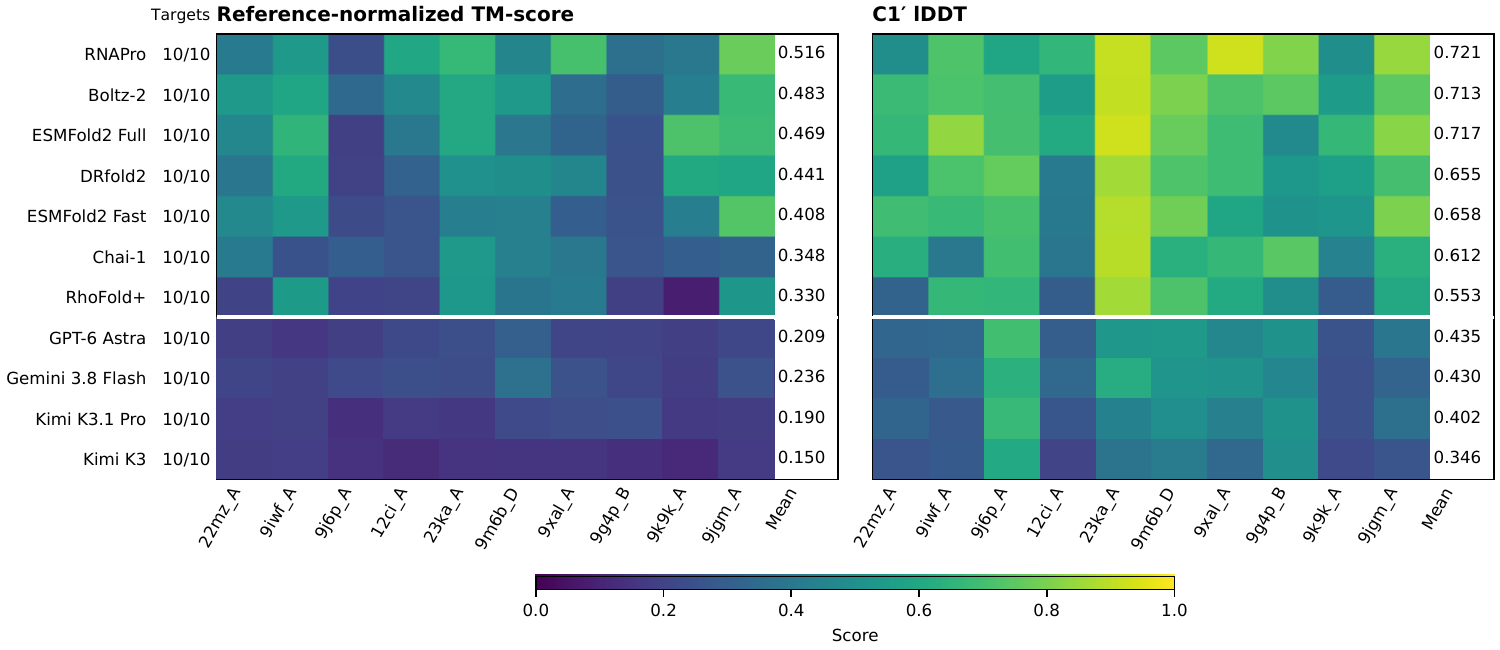}\par}
\def\EVAgentFoldRNACaption{Each column is an experimental PDB chain (Supplementary Table~18). Rows identify models; Targets gives the number of chains with at least one scoreable structure divided by the ten-target panel size. The upper seven rows show specialist configurations and the lower four show LLMs. Cell colour indicates the mean over scoreable structures for one target, using all available valid repeats; one valid structure is sufficient. The final column in each heatmap weights targets equally. Unsubmitted, missing and invalid outputs contribute no structural-quality score. The left heatmap measures global fold agreement and the right measures local C1$'$ geometry. Claude Opus~5 is omitted because all 30 returned responses were invalid under the strict output specification; its output-validity results remain in Supplementary Table~19. Removing standalone Markdown fences from the same responses recovered 25/30 scoreable traces, giving mean TM-score 0.225 and C1$'$ lDDT 0.424 when averaged over scoreable structures within each target and then equally across the ten targets.\par}
\medskip\textbf{b\quad Protein backbone prediction}\par\smallskip
{\centering \includegraphics[width=\linewidth,height=.20\textheight,keepaspectratio]{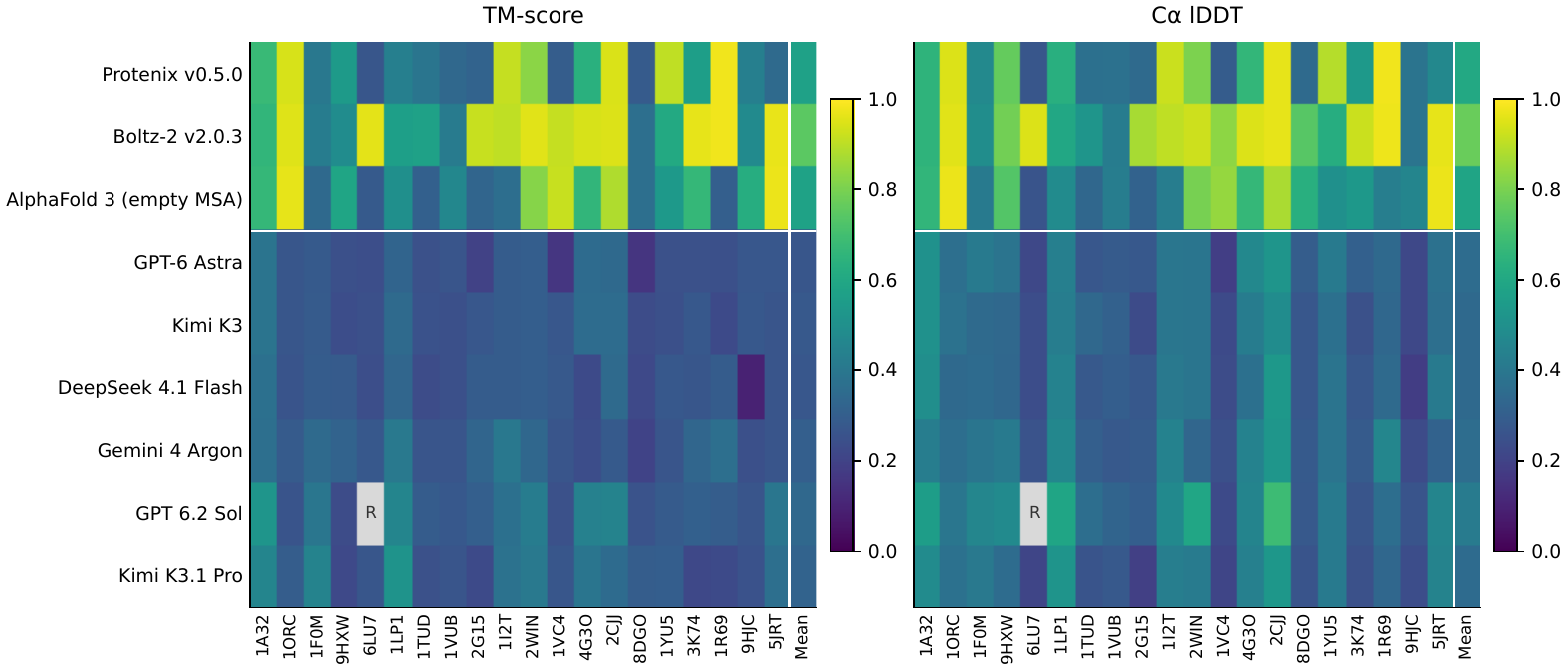}\par}
\def\EVAgentFoldProteinCaption{C$\alpha$ backbone agreement with experimental structures, measured by TM-score and lDDT. Rows compare specialist models and LLMs; columns identify targets by PDB ID, with the overall mean in the final column. Higher values indicate better agreement. Numerical results are reported in Supplementary Table~21. Values are medians across complete attempts within each target; the final column averages targets with a complete structure. Grey cells marked R indicate model refusals. GPT 6.2 Sol contributed 19 of 20 targets.}\par\medskip
\medskip\textbf{c\quad Protein--protein complex assembly}\par\smallskip
{\centering \includegraphics[width=\linewidth,height=.20\textheight,keepaspectratio]{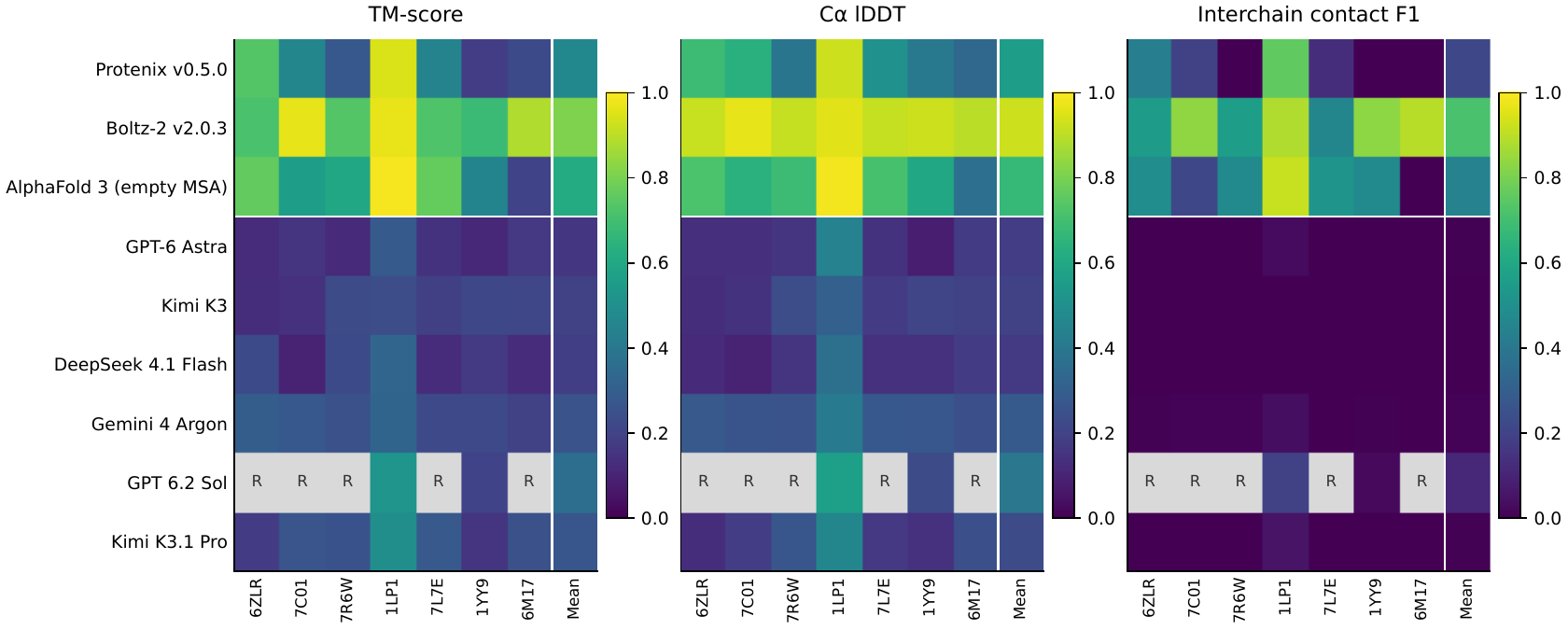}\par}
\def\EVAgentFoldComplexCaption{Agreement with experimental complexes, measured by joint multichain TM-score, C$\alpha$ lDDT and interchain contact F1. Rows compare specialist models and LLMs; columns identify targets by PDB ID, with the overall mean in the final column. Higher values indicate better agreement. Numerical results are reported in Supplementary Table~23. Values are medians across complete attempts within each target; the final column averages targets with a complete structure. Grey cells marked R indicate model refusals. GPT 6.2 Sol contributed two of seven targets.}\par\medskip

\par\medskip
{\footnotesize
\noindent\textbf{Supplementary Fig. 3 | Structure prediction from sequence}\par\smallskip
\noindent\textbf{a,} \EVAgentFoldRNACaption\par
\noindent\textbf{b,} \EVAgentFoldProteinCaption\par
\noindent\textbf{c,} \EVAgentFoldComplexCaption\par}
\end{minipage}
\endgroup

\clearpage
\begingroup
\noindent\begin{minipage}{\linewidth}
{\centering
\includegraphics[width=\linewidth,height=.65\textheight,keepaspectratio]{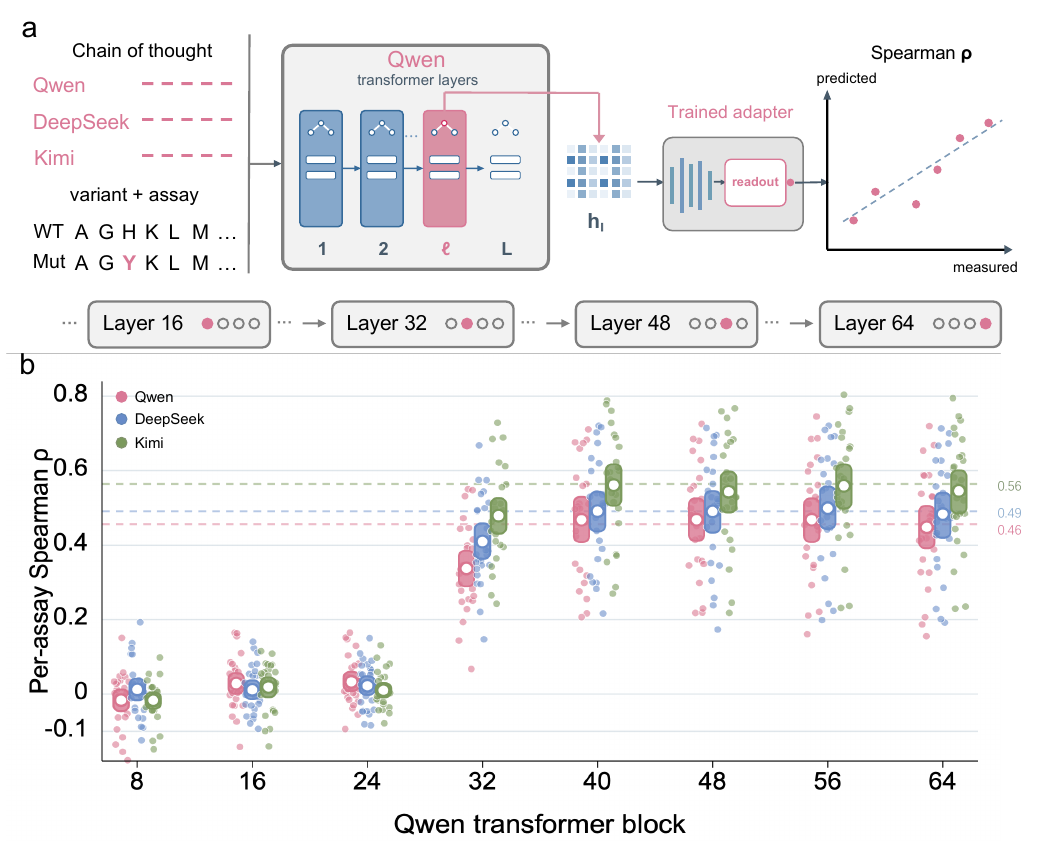}\par}
\par\medskip
{\footnotesize\raggedright
\noindent\textbf{Supplementary Fig. 4 | Layer-wise probing of CoT transfer}\par\smallskip
\noindent\textbf{a,} A trained readout predicts variant effects from Qwen hidden states. Inputs specify the variant and assay context and include a reasoning trace from Qwen, DeepSeek or Kimi.\par
\noindent\textbf{b,} Signed Spearman correlations between predicted and measured variant effects at eight Qwen transformer blocks across 25 ProteinGym assays (250 variants per assay). Small points represent individual assays, open circles show means and rounded boxes show 95\% bootstrap confidence intervals across assays. Dashed lines show mean correlations from direct predictions by the corresponding models.\par}
\end{minipage}\par
\endgroup

\clearpage
\section*{Supplementary Data: file index}
Index of the supplied audit archive, evaluation source files and related supplementary tables.\par
\subsection*{Supplementary Data 1. Complex-data curation}
The archive \path{data/SupplementaryData1_curation_audits.json} supplies the retained 27 September 2026 exclusion, duplicate-measurement and missing-partner audits: three removed NaBE records, nine exact-duplicate SKEMPI2 removals, 244 retained repeated-measurement groups (227 with distinct measured values), and 118 retained NaBE records from 20 complexes lacking a nucleic-acid partner in the supplied structure. It includes source-level counts, original fact identifiers, field documentation and SHA256 checksums. These audit counts describe source curation; final evaluation membership is reported separately. Dataset curation and exclusion rules are described in Methods. The current common-cohort and classification tables are \path{data/SupplementaryTable1_final_cohorts.csv} and \path{data/SupplementaryTable3_assay_categories.csv}. The broader source inventory is retained separately as \path{data/SupplementaryTable1_zero_shot_inventory.csv}. These tables define the current evaluation membership.\par
\subsection*{Supplementary Data 2. Evaluation membership and results}
Current panel membership, frozen configuration labels and assay-level statistical results are indexed below. Detail tables retain query hashes where supplied by the historical archives; summary tables report the assay-level means, SEM and sample sizes used for the stated comparisons. These statistical sources are distinct from raw per-candidate requests and responses.\par
The current figure-to-file index is \path{data/README.md}. Figure~1c uses \path{data/SourceData_Fig1c.csv}; Extended Data Fig.~1 uses \path{data/SourceData_ED1.csv}. The Protein component contains 930 saved model--assay scores on the same 93-assay cohort; \path{data/SourceData_Fig1_protein_per_assay.csv} and \path{data/SourceData_Fig1_provenance.json} provide the component and its frozen provenance.\par
Figure~2 source data are in \path{data/SourceData_Fig2/}. The paired detail/summary files have prefixes \path{Fig2bc}, \path{Fig2def}, \path{Fig2hij}, \path{Fig2k} and \path{Fig2l}; \path{data/SourceData_Fig2/README.md} lists all ten CSVs, their fields, units, cohort sizes and aggregation rules. Panels a and g are schematic. The historical panel-l snapshot retains assay IDs and all arm--effort scores but no query hashes. Auxiliary round controls in h--j are distinguished from plotted trajectories and fixed horizontal references.\par
Superseded 48-assay exports and the older generic figure-layout table are preserved under \path{data/versions/} and are not current figure data.\par

Protein and protein--protein source data for Supplementary Tables~21 and~23, Supplementary Fig.~6b,c and Extended Data Figs.~9--10 are in \path{data/}:\par \path{SourceData_structure_attempt_metrics.csv} (attempt outcomes);\par \path{SourceData_structure_target_metrics.csv} (target medians);\par \path{SourceData_structure_summary.json} (target-balanced means).\par \path{data/SourceData_structure_README.md} records aggregation, stopping rules, refusal handling and provenance.\par RNA source data for Supplementary Table~19, Supplementary Fig.~6a and Extended Data Fig.~8 are in \path{data/}: \path{SourceData_RNA_attempt_metrics.csv} (recorded experimental attempts), \path{SourceData_RNA_target_metrics.csv} (experimental target means), \path{SourceData_RNA_model_metrics.csv} (model summaries for both RNA panels), and \path{SourceData_RNA_summary.json} (aggregation and provenance).\par Evaluation membership files:\par
\begin{itemize}
\item \path{data/SupplementaryTable1_zero_shot_inventory.csv}
\item \path{data/SupplementaryTable1_fewshot_assays.csv}
\item \path{data/SupplementaryTable1_strict_extrapolation.csv}
\item \path{data/SupplementaryTable1_feedback_assays.csv}
\end{itemize}

The complete eight-task zero-shot example record is retained in \path{data/zero_shot_eight_task_examples.json}. It contains original system/user messages, complete final replies, selected input objects, source request/unit paths, request identifiers, model settings and message hashes for Supplementary Figures~1--2.\par
The public dated supplement and file manifest are available at \href{https://github.com/kevinhyj/MutaBench/tree/fc15cc2e8dc9f2124ef6f2e770defb134d20a07a/results/manuscript_20261130}{manuscript source tables (revision \texttt{fc15cc2})}. The accompanying \path{verify_source_tables.py} reproduces the 70 Protein category means and all 476 Figure~2 summary groups. The broader access-controlled dataset has a separate pinned version and download procedure documented in the repository.\par
\section*{Reasoning-analysis cross-references}
The displayed reasoning cases are identified in Figure~1d,e and Extended Data Figures~2--6. Supplementary Table~16 defines the annotation taxonomy and Table~17 reports explicit-score recall counts; Methods specifies the annotation corpus, retrospective case selection and recovery protocol. The taxonomy, counts and displayed case analyses are supplied in these tables and figures.\par